\documentclass[10pt,twocolumn,letterpaper]{article}

\usepackage[pagenumbers]{wacv} 

\usepackage{colortbl} 
\usepackage{xcolor}   
\usepackage{multirow} 
\usepackage{ragged2e}
\usepackage{float}

\usepackage{hyperref}
\hypersetup{
    colorlinks=true,
    linkcolor=blue,
    urlcolor=blue
}
\definecolor{wacvblue}{rgb}{0.21,0.49,0.74}
\newcommand\revision[1]{#1}

\def\wacvPaperID{202} 
\def\confName{WACV}
\def\confYear{2027}

\title{Adapting Foundation Models for Lesion-Aware Retrieval in 3D Neuroimaging}

\author{\textbf{Simon L\'ecluse}$^{1,2,3}$\hspace{1.5em}
\textbf{Matthis Maillard}$^{1}$\hspace{1.5em}
\textbf{Th\'eo Estienne}$^{1}$\hspace{1.5em}
\textbf{Pietro Gori}$^{2}$\hspace{1.5em}
\textbf{Isabelle Bloch}$^{3}$\\[1ex]
{\small $^{1}$Deemea\quad
$^{2}$T\'el\'ecom Paris\quad
$^{3}$Sorbonne Universit\'e}\\
{\tt\footnotesize simon.lecluse@lip6.fr}
}
\begin{document}
\maketitle

\begin{abstract}
Content-based image retrieval (CBIR) holds immense potential as a tool for clinical decision support and as a core component of modern medical AI workflows. However, retrieving localized lesions remains a significant challenge: generalist foundation models struggle to isolate subtle pathological signals from surrounding healthy tissue, and existing evaluation standards lack the capacity to assess lesion-specific retrieval for localized abnormalities. To bridge this gap, we first introduce a challenging lesion-aware retrieval benchmark of 3D brain MRIs alongside a suite of multi-criteria and fine-grained metrics designed to precisely quantify spatial and clinical similarity. We then propose an adaptation framework that includes a targeted attention mechanism to focus the retrieval process on pathologies, a multi-modal fusion scheme to integrate complementary clinical information across distinct MRI sequences, and a novel patch-based retrieval method. We extensively validate our approach across state-of-the-art 2D and 3D foundation models, providing a comprehensive comparative study of modern CBIR models and methods. \revision{Our code is available at \url{https://github.com/Deemea/3D_lesion_retrieval}.}

\end{abstract}

\begin{figure*}[t]
  \centering
  \includegraphics[width=0.95 \textwidth]{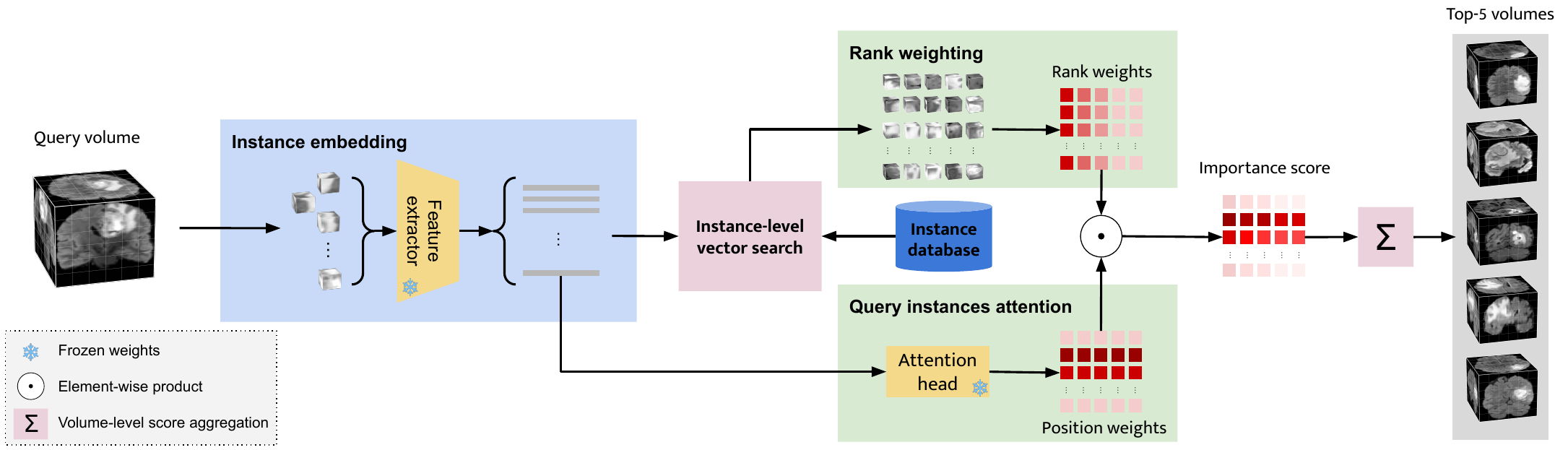}
    \caption{Overview of our patch-based image retrieval framework with our attention module. Patch features are extracted using a 3D ViT. A vector similarity search is then performed at the patch level to identify the most similar candidate intances within the database. Instance-specific attention weights are derived directly from the feature embeddings via the attention module, which are then combined with vector search rank weights, leading to importance scores defining how much a volume contributed to the retrieved object. These scores are then aggregated across corresponding patches' volumes to compute final volume-level similarity rankings.}
    \label{fig:pipeline}
\end{figure*}

\section{Introduction}
\label{sec:intro}

Content-based Image Retrieval (CBIR) is the task of finding similar images to a given query image based on their visual content. In clinical settings, this capability addresses a critical bottleneck: unlocking the knowledge buried within medical archives. Every day, hospitals generate vast quantities of imaging studies, which are then archived in Picture Archiving and Communication Systems (PACS) databases. These large databases represent a rich repository of clinical knowledge, yet they remain largely underutilized due to their unstructured nature. CBIR systems enable leveraging these archives by allowing clinicians to retrieve similar historical cases, and have demonstrated significant potential in reducing diagnostic errors and providing evidence-based decision support~\cite{choeContentbasedImageRetrieval2022}. Such systems can also be used to find cohorts of patients having similar pathologies for clinical imaging studies. Beyond direct clinical use, retrieval systems may also serve as a backbone for modern methods requiring support samples. They can provide relevant examples for in-context learning methods~\cite{zhangWhatMakesGood2023}, priors for image reconstruction~\cite{liuReBrainBrainMRI2026}, and enable retrieval-augmented generation for automated report synthesis~\cite{panLightweightAutomatedMedical2026, salmeConceptEnhancedMultimodalRAG2026}.

Despite this expanding utility across medical AI workflows, evaluation protocols for medical CBIR can be further refined to match specific clinical demands. While existing benchmarks~\cite{abachaBenchmarksMethods3D2026, khunjushContentBasedImageRetrieval2025a} provide valuable global categorization using image-level labels, targeted workflows often demand a more granular assessment of lesion similarity. Preparing a surgical intervention or a targeted treatment relies heavily on highly specific lesion characteristics, in particular spatial localization or 
volume~\cite{roux_mri_2019,zanelloAutomatedNeurosurgicalStereotactic2021}. To support these precise requirements, we propose a novel benchmark alongside a suite of fine-grained spatial and clinical metrics, establishing a rigorous evaluation standard for CBIR algorithms. 

Succeeding under such an evaluation standard heavily depends on the ability of an algorithm to extract highly expressive visual features. Structurally, modern CBIR frameworks achieve this by relying on deep learning encoders to project images into a lower-dimensional latent space. A typical optimization strategy is to learn this space by clustering similar abnormalities, while separating dissimilar cases~\cite{ozturkContentbasedMedicalImage2023, nanRevisitingMedicalImage2025}. Concurrently, the rise of large-scale datasets and scalable architectures has led to the emergence of Foundation Models (FMs), offering robust and generalizable feature extraction capabilities that may even outperform task-specific models~\cite{simeoniDINOv32025, dancetteCuriaMultiModalFoundation2025, shiGeneralistVisionFoundation2023}. 

However, adapting FMs to 3D lesion-aware CBIR reveals a critical gap in current literature: conventional methods treat all regions uniformly, failing to prioritize localized pathologies. For instance-level embedding extraction paradigms, this lack of spatial filtering is highly problematic. Since abnormalities occupy only a fraction of a 3D scan, task-irrelevant healthy anatomy dominates the volume and dilutes the target pathological signal. To address this, we introduce an attention mechanism to dynamically filter and prioritize localized lesions, alongside a fine-grained patch-based framework for volumetric matching (Fig. \ref{fig:pipeline}). Finally, we incorporate a targeted multi-modal fusion scheme to combine complementary information from distinct MRI sequences.

While this work focuses  on brain glioma tumors using multi-modal MRI, the proposed evaluation and adaptation methodology remains highly transferable to diverse anatomical regions, localized pathologies and imaging modalities. Our main contributions are:
\begin{itemize}
    \item \textbf{Lesion-specific retrieval benchmark}: We define a novel retrieval task focused on localized lesions in brain MRIs, with fine-grained evaluation metrics. 
    \item \textbf{Lesion-Aware Adaptation Framework}: We propose a novel adaptation scheme of existing models and methods for lesion-specific retrieval, including fine-tuning on a related domain task, an attention weighting on lesions and a multi-modal fusion approach.
    \item \textbf{Patch-based retrieval}: We introduce a novel 3D CBIR framework by performing the retrieval on volumetric patch instances.
    \item \textbf{State-of-the-art retrieval methods comparison}: We provide a comparative study of 2D and 3D FMs and CBIR methods for 3D medical image retrieval.
\end{itemize}


\section{Related work}

\vspace{0.5em} \noindent \textbf{CBIR methods}
Early CBIR frameworks relied heavily on hand-crafted descriptors such as SIFT \cite{loweDistinctiveImageFeatures2004, chauvinNeuroimageSignatureSalient2020, puglisiDeepBrainPrintNovelContrastive2024}, HOG~\cite{dalalHistogramsOrientedGradients2005}, SURF \cite{baySURFSpeededRobust2006}, or filters to capture local textures and edges. However, these methods often struggled with the ``semantic gap", between low-level pixel intensities and high-level clinical concepts. To some extent, Deep Learning (DL) bridged this gap \cite{wanDeepLearningContentBased2014} by training neural networks on task-specific labels, allowing models to learn a structured latent space where distance correlates with semantic similarity. These learned embeddings have become the standard for modern retrieval systems \cite{choiPatchwiseRetrievalBag2026}, enabling the extraction of highly discriminative features. 
Extending CBIR to 3D volumetric data (e.g., CT or MRI) introduces significant challenges. Training native 3D architectures is often constrained not only by the computational overhead, but also by the relative scarcity of large-scale and annotated 3D datasets. To mitigate these issues, some work leveraged pre-trained 2D encoders to process 3D volumes slice by slice~\cite{abachaBenchmarksMethods3D2026, khunjushContentBasedImageRetrieval2025a, jushMedicalImageRetrieval2024, khunjushContentBased3DImage2026}. However, a major limitation of slice-wise processing is the potential loss of inter-slice spatial context, creating a need for more sophisticated aggregation. 

Radiomics also show promising performance in quantitative tumor phenotyping, however its heavy dependence on ROI segmentation severely restricts deployment on unannotated clinical databases. Additionally, the sensitivity of features to acquisition, preprocessing, and segmentation variability may reduce cross-center reproducibility~\cite{nehaRadiomicsMedicalImaging2026}.

\vspace{0.5em} \noindent \textbf{CBIR evaluation}
A fundamental limitation in CBIR benchmarking is that image relevance is an ill-posed problem with multiple valid interpretations. Most existing works rely on image-level labels as categorical proxies for relevance~\cite{abachaBenchmarksMethods3D2026, swatiContentBasedBrainTumor2019, mahbodEvaluatingPretrainedConvolutional2025, jushMedicalImageRetrieval2024, kruthikaCBIRSystemUsing2019, khunjushContentBasedImageRetrieval2025a}. However, these coarse global tags completely decouple the evaluation from the underlying lesion structure, failing to account for its precise geometry, localization, or scale. While some studies attempt to bridge this gap using Dice coefficients, they remain strictly limited to spatial overlap~\cite{kobayashiDecomposingNormalAbnormal2021, choiPatchwiseRetrievalBag2026} to the best of our knowledge. To reconcile this divergence between categorical labels and localized lesion properties, we introduce a comprehensive suite of metrics designed to quantify the retrieval quality on distinct clinical and spatial criteria. By decomposing methods performance, this framework enables a granular analysis that traditional metrics fail to capture.

\vspace{0.5em} \noindent \textbf{Foundation Models}
The current landscape of computer vision is dominated by 2D FMs trained on internet-scale datasets \cite{simeoniDINOv32025, dancetteCuriaMultiModalFoundation2025, caoTIPSv2AdvancingVisionLanguage2026a, zhangBiomedCLIPMultimodalBiomedical2023}. These models are developed using self-supervised learning or weakly supervised methods, eliminating the need for expensive human-made annotations. By leveraging such massive and diverse data, these models learn ``universal" visual representations that serve as highly effective, general-purpose feature extractors. Their capacity to capture complex spatial hierarchies and semantic structures allows them to be used as backbone for several downstream tasks~\cite{simeoniDINOv32025, dancetteCuriaMultiModalFoundation2025}.

While open-source volumetric datasets are expanding, their scale remains orders of magnitude smaller than 2D image databases. For this reason, recent work explored adaptations of 2D FMs for 3D imaging by aggregating features across slices, attempting to combine 2D rich visual representations with 3D spatial context. This approach sometimes shows better performances in volumetric classification tasks than 3D architectures \cite{liuRevisiting2DFoundation2026a}. Yet, the landscape is shifting: native 3D medical FMs are scaling up rapidly
\cite{blankemeierMerlinVisionLanguage2024, kondepudiHealthSystemLearning2026, takGeneralizableFoundationModel2026, xuGeneralizable3DFramework2025,miralles_unsupervised_2026}. This motivates our work to benchmark both adapted 2D generalist models and native 3D medical models, offering a direct comparison of their efficacy in volumetric retrieval.

\section{Methods}
In this section, we introduce our adaptation framework designed to ground the retrieval process on localized lesions. This framework is applicable to established baselines, volume- and slice-based retrieval, as well as to our novel patch-based paradigm.

\subsection{Volumetric image retrieval}

\textbf{Volume-based retrieval} This paradigm involves mapping an entire 3D MRI or CT scan volume to a single, global feature vector $e_q \in \mathbb{R}^d$ via an encoder network. The similarity between images is determined by their distance in this latent space. For 2D network architectures, $e_q$ is generated via a weighted aggregation of axial slice embeddings $e_q^i$, where $\alpha_i$ denotes the weight of the embedding for slice $i$:
\begin{equation}
    e_{q} = \sum _{i} \alpha_i e_{q}^{i}
    \label{eq_slice_emb_agg}
\end{equation}
Concurrently, for native 3D encoders, this global representation $e_q$ can be obtained either directly from the class token embedding or via an analogous average pooling of volumetric patch tokens, following the same aggregation as in Eq.~\ref{eq_slice_emb_agg}, where $e_q^i$ denotes the $i$-th token embedding.

\vspace{0.5em} \noindent \textbf{Instance-based retrieval} 
Alternately, the retrieval can be conducted at the sub-volume level, as illustrated in Fig.~\ref{fig:pipeline}. In this paradigm, 3D volumes are split into a sequence of $N$ localized visual instances $\{x_q^i\}_{i=1}^N$, each mapped by an encoder to an embedding $e_q^i \in \mathbb{R}^d$. 

A vector search is performed for each individual query instance to retrieve the most similar matches from the database. 
Existing aggregation methods for scoring a candidate database volume $V_r$ with respect to a query can be unified under a common framework based on two distinct weighting factors:

1. \textbf{Position Weighting ($\alpha_i$)}
modulates the influence of certain query instances, as certain regions contain more critical information than others depending on the retrieval task (e.g. a localized Gaussian prior centered on middle structural regions of an MRI volume~\cite{jushMedicalImageRetrieval2024}). 

2. \textbf{Normalized Rank Weighting ($\tilde{\rho}$)} ensures that highly ranked retrieved instances exert a stronger influence on the volume's final score than low-rank matches~\cite{abachaBenchmarksMethods3D2026}. The rank weight $\rho$ is inversely proportional to the Euclidean distance between the query instance embedding $e_q^i$ and the retrieved database instance embedding $\hat{e}_r^i$, with a numerical stability factor $\epsilon=10^{-8}$:
\begin{equation}
    \rho(e_q^i, \hat{e}_r^i) = \frac{1}{\|e_q^i - \hat{e}_r^i\|_2 + \epsilon}
    \label{eq_rank_dist}
\end{equation}
To ensure that the importance of each query instance $x_q^i$ is independently balanced by the position weight $\alpha_i$, these weights are normalized over the top-$k$ retrieved matches:
\begin{equation}
    \tilde{\rho}(e_q^i, \hat{e}_r^i) = \frac{\rho(e_q^i, \hat{e}_r^i)}{\sum_{j=1}^k \rho(e_q^i, \hat{e}_j^i)}
    \label{eq_rank_dist_norm}
\end{equation}

The importance weight $w(i, r)$ assigned to a volume $V_r$ relative to a retrieved instance $\hat x_{r}^i$ is defined as the product between the position weight $\alpha_i$ and the rank weight $\tilde{\rho}(e_q^i, \hat{e}_r^i)$. Finally, the global retrieval score for a candidate volume $V_r$ is computed as the sum of these importance weights across all retrieved instances belonging to the candidate volume.

\vspace{0.5em} \noindent \textbf{Slice-based retrieval}
Slice-based methods~\cite{jushMedicalImageRetrieval2024, khunjushContentBasedImageRetrieval2025a, abachaBenchmarksMethods3D2026, khunjushContentBased3DImage2026} decompose 3D volumes into a sequence of individual 2D slices, which are subsequently processed and embedded using an encoder network. This formulation offers the practical advantage of leveraging pre-trained 2D vision FMs to extract robust visual features. However, since tumors are inherently volumetric objects, analyzing them via isolated 2D planes discards the out-of-plane spatial context required to fully capture three-dimensional characteristics. Additionally, because a pathology is often small relative to the overall dimensions of a full slice, the critical lesion signal can easily be diluted by a large amount of surrounding healthy anatomy.

\vspace{0.5em} \noindent \textbf{Patch-based retrieval}
Motivated by the inherently volumetric aspect of lesions, we propose exploring a methology based on volumetric patches for instance-level retrieval. By leveraging 3D patch embeddings natively extracted by 3D Vision Transformers (ViTs), this framework preserves crucial spatial context. Under this paradigm, the retrieval search operates on 3D sub-volumes, allowing the system to better match the volumetric geometry of localized pathologies more directly than slice-based methods.

\subsection{Multi-modal representation fusion}
To exploit the complementary contrasts provided by standard clinical protocols (e.g. T1, T2, FLAIR), we propose a simple but effective multi-modal fusion strategy. For an MRI study with $M$ co-registered modalities, instance embeddings from each modality are extracted, then combined using a standard average pooling. This ensures that the instance features contain a better representation of the different parts of the tumor.

\subsection{Lesion-aware attention optimization}
A critical challenge in volumetric image retrieval is that pathologies typically occupy only a minor fraction of the overall scan. This spatial sparsity dilutes the relevant signal during retrieval, as the global feature representation becomes heavily dominated by healthy anatomy. To mitigate this issue, we introduce a localized attention mechanism designed to filter out background anatomy and highlight pathologically relevant features. Depending on the dimensionality and pre-training domain of the underlying backbone, we employ two distinct optimization strategies.

\vspace{0.5em} \noindent \textbf{2D FMs}
Because 2D computer vision FMs are typically designed as general-purpose models, they require targeted domain adaptation to bridge the distribution gap and specialize in the distinct morphology of brain lesions. To this end, we optimize these networks on a proxy brain lesion classification task using parameter-efficient fine-tuning (PEFT) by assembling a multi-pathology dataset spanning ischemic strokes and a diverse array of brain tumors. This multi-class target forces the networks to learn highly discriminative feature representations that capture subtle lesion morphologies. More details are provided in Section~\ref{sec:datasets}.

Rather than relying on a single strategy, we evaluate both Visual Prompt Tuning (VPT~\cite{jiaVisualPromptTuning2022}) and Low-Rank Adaptation (LoRA~\cite{huLoRALowRankAdaptation2021}), as our empirical findings in 
Section F of the supplementary material indicate that the superiority of either framework is model-dependent. We fine-tune the network using a lightweight two-layers MLP classification head optimized with a cross-entropy loss function.

During inference, this classification head is repurposed as a spatial attention module. The predicted lesion probability for each individual slice serves as its native attention weight $\alpha_i$. This weight modulates the feature aggregation for volume-based methods, while scaling the volume importance score on slice-based methods. This process guarantees that the retrieval method assigns more importance to lesion signatures than to healthy anatomical structures.

\vspace{0.5em} \noindent \textbf{3D FMs}
Unlike the 2D models, we keep the 3D backbones frozen. Since they were already pre-trained on extensive brain MRI datasets, they already yield exceptional baseline performance, with 3Dino exceeding 97\% accuracy on our proxy task test set. Fine-tuning 
them would probably be redundant with their pre-training, significantly increase the computational footprint and introduce overfitting risks.

\begin{figure}[htbp]
    \centering
    \includegraphics[width=1.\linewidth]{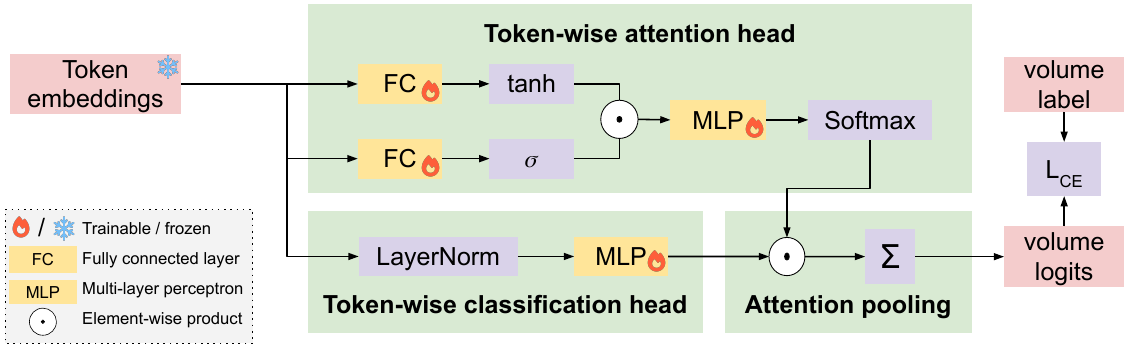}
    \caption{Classify-then-aggregate classification head. Token embeddings are extracted via the frozen backbone, then processed in separated classification and attention heads. The attention pooling module finally computes volume logits. During inference we only keep the attention head.}
    \label{fig:mil_head}
\end{figure}

Given that we target small, localized lesions using only weak volume-level labels (e.g., tumor/no tumor) with only a few pathologically relevant volumetric patches, we adopt an Attention-Based Multiple Instance Learning (AB-MIL) framework \cite{ilseAttentionbasedDeepMultiple2018}. This formulation is consistent with practical clinical environments, where 3D volumes within PACS databases are usually associated with volume-level and not voxel-level labels. Under this paradigm, each 3D MRI volume acts as a ``bag'' and their 3D patches composing it are ``instances''. Training is based on the ``classify-then-aggregate'' (CTA) paradigm defined in \cite{kondepudiHealthSystemLearning2026}, which inverts the conventional pooling sequence by performing token-wise patch classification, followed by the attention pooling to obtain volume-level logits, as illustrated in Fig.~\ref{fig:mil_head}. Just like the 2D optimization paradigm, the CTA head is optimized using the cross-entropy loss function against the global bag labels.

\subsection{Evaluation metrics}

\label{sec:methods_metrics}

To quantify the image similarity, we derive clinical biomarkers from segmentation masks $\mathcal{M}$, including lesion volume $|\mathcal{M}|$, maximal axial diameter $D$, and center of mass~$C$. We normalize these quantities into relevance scores $rel \in [0,1]$ to facilitate the ranking evaluation. For the scalar features $D$ and $|\mathcal{M}|$, we employ a relative ratio to symmetrically penalize size deviations. The morphological overlap relevance is measured directly via the Dice Similarity Coefficient (DSC), while the spatial distance is determined by the Euclidean distance between centers of mass, scaled with a constant hyper-parameter $\sigma=30 ~\text{mm}$, which corresponds to the smallest average ROI distance of high resolution cortical atlases ($\sim 1000$ ROIs) commonly observed in empirical connectome studies \cite{schaeferLocalGlobalParcellationHuman2018, hagmannMappingStructuralCore2008}:
\begin{equation}
rel_{dist}(q, r) = \exp \left( -\frac{||C_q - C_r||^2}{\sigma^2} \right)
\end{equation}

Each relevance score $rel$ is then integrated into a Normalized Discounted Cumulative Gain (NDCG) score, commonly used in information retrieval~\cite{weiSemanticallyAwareRelevanceMeasure2026, zhangRadIRScalableFramework2026}:
\begin{equation}
    DCG@K(q, \{r_k\}_{k=1}^K) = \sum_{k=1}^{K} \frac {rel(q, r_k)}{\log_2(1+k)}
    \label{eq_dcg@k}
\end{equation}
where $q$ and $\{r_k\}_{k=1}^K$ denote the query and the top-K retrieved images. $NDCG@K$ score is obtained by normalizing Eq.~\eqref{eq_dcg@k} with the highest $DCG@K$ achievable for the given query $q$. This metric is particularly relevant for CBIR evaluation as it assumes early ranking errors are more critical than those at lower ranks, heavily penalizing mistakes at the very top of the retrieved list.

\section{Experiments}

In this section, we present a comprehensive empirical evaluation of our lesion-aware retrieval framework. To ensure full reproducibility, more implementation details are provided in 
the Supplementary Material.

\begin{figure*}[htbp]
    \centering
    \includegraphics[width=0.9 \textwidth]{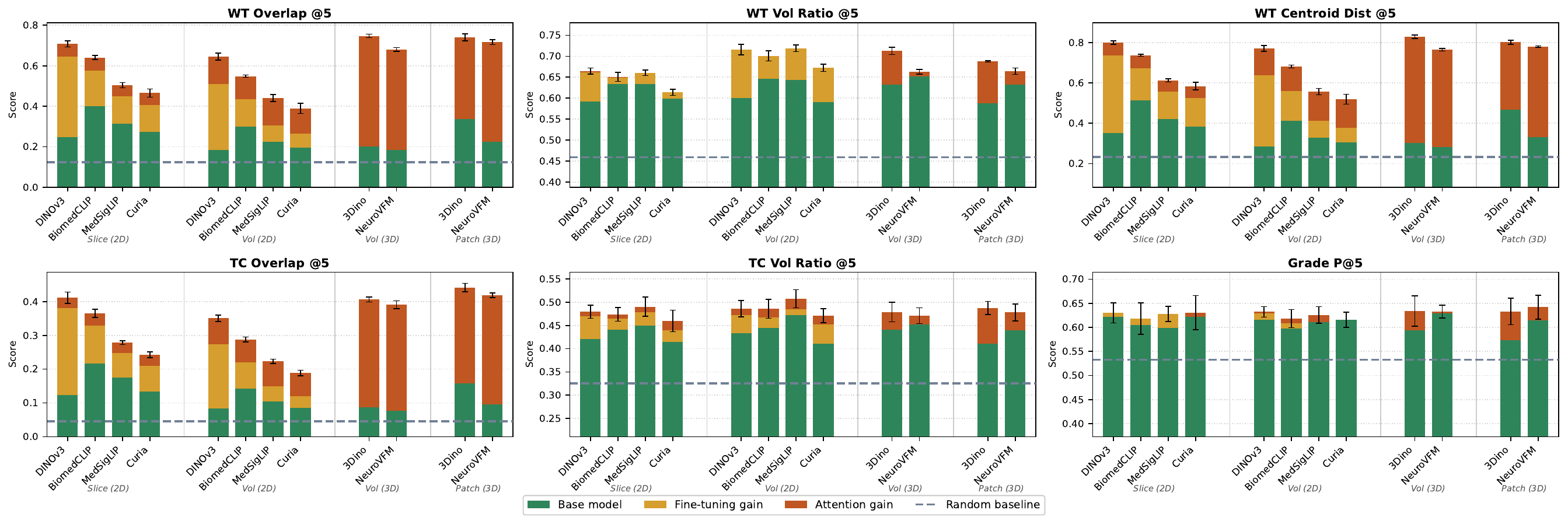}
    \caption{Retrieval performance across FMs and adaptation strategies, stratified by input configuration (2D/3D). Stacked bars represent the baseline performance and the cumulative additional gains obtained by fine-tuning (yellow) and our attention module (red). Error bars show the standard deviation across a 5-fold cross-validation. Reported values leverage the fusion of T1w, T2w, and T2-FLAIR sequences.}    
    \label{fig:method_gains}
\end{figure*}

\subsection{Evaluated Foundation Models}
To evaluate our framework, we compared several FMs spanning different training modalities and training objectives.

\vspace{0.5em} \noindent \textbf{2D FMs} 
We evaluate four publicly available state-of-the-art backbones to assess the transferability of large-scale 2D representations to 3D clinical retrieval. From the natural image domain, we employ \textbf{DINOv3} \cite{simeoniDINOv32025} (ViT-L). From the biomedical domain, we choose models reflecting different training paradigms: \textbf{Curia} \cite{dancetteCuriaMultiModalFoundation2025} (ViT-B), which applies the DINOv2 \cite{oquabDINOv2LearningRobust2023} training objective to a large-scale dataset of 2D MR and CT slices, as well as two vision-language FMs trained on paired image-text data: \textbf{MedSigLIP} \cite{sellergrenMedGemmaTechnicalReport2025a} and \textbf{BiomedCLIP} \cite{zhangBiomedCLIPMultimodalBiomedical2023}.

\vspace{0.5em} \noindent \textbf{3D FMs} 
To capture native volumetric context, we select two state-of-the-art 3D FMs explicitly pre-trained on brain MRI volumes: \textbf{3Dino} \cite{xuGeneralizable3DFramework2025} and \textbf{NeuroVFM} \cite{kondepudiHealthSystemLearning2026}. While both baselines are 3D ViTs, they have been trained with different objectives. Specifically, 3Dino is an adaptation of the self-supervised DINOv2 \cite{oquabDINOv2LearningRobust2023} framework to 3D volumetric inputs, whereas NeuroVFM utilizes a feature-prediction approach based on the Volumetric Joint Embedding Predictive Architecture (Vol-JEPA).

\subsection{Datasets}
\label{sec:datasets}

Dataset DUA compliance, licensing details, and code/split release information are provided in Section B of the supplementary materials.

\vspace{0.5em} \noindent \textbf{Fine-tuning dataset}
We aggregated several publicly available MRI datasets containing healthy controls (IXI~\cite{zotero-item-548}) and patients with various brain pathologies, including metastasis (BraTS MET \cite{malekiAnalysisMICCAIBrain2025}), glioma (BraTS GLI \cite{baidRSNAASNRMICCAIBraTS20212021} and BraTS SSA \cite{adewoleBrainTumorSegmentation2023}), meningioma (BraTS MEN \cite{labellaASNRMICCAIBrainTumor2023}), and stroke (ISLES2022 \cite{hernandezpetzscheISLES2022Multicenter2022} and Atlas2.0 \cite{liewLargeCuratedOpensource2022}). This aggregated repository contains four standard MR sequences: T1-weighted (T1w), T2-weighted (T2w), T2-FLAIR (T2f), and post-contrast T1-weighted (T1c).

\begin{figure}[htbp]
    \centering
    \includegraphics[width=1.\linewidth]{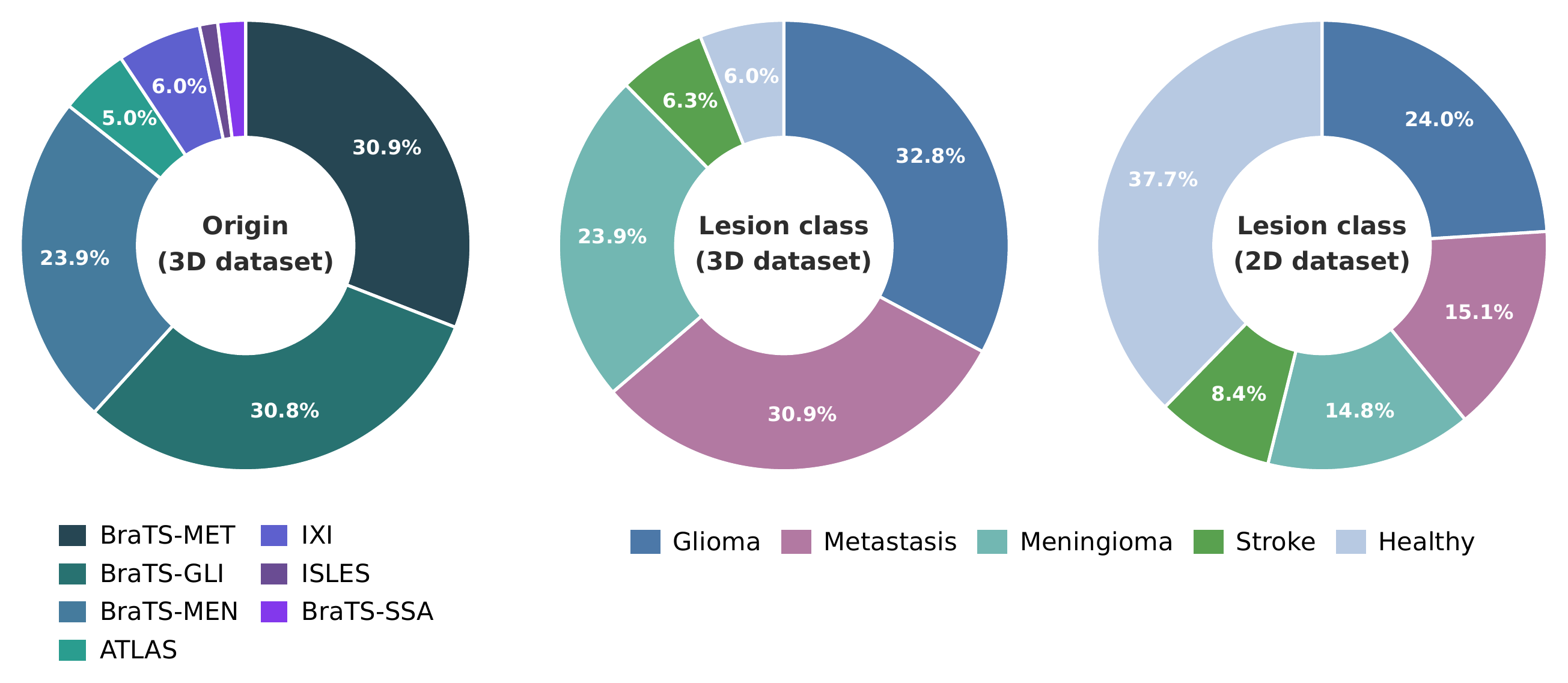}
    \caption{Fine-tuning datasets and classes distributions for the 3D dataset and the resulting 2D fine-tuning dataset.}
    \label{fig:data_distrib}
\end{figure}

For the 2D fine-tuning paradigm, we constructed a slice-level dataset from these 3D volumes. Leveraging the ground-truth segmentation masks provided in the datasets, we 
randomly sampled a fixed number of slices containing lesions or tumors and healthy slices from the same volumes. Each image is then categorized into five distinct classes based on the lesion presence (see Fig.~\ref{fig:data_distrib}).

\vspace{0.5em} \noindent \textbf{Evaluation dataset}
Evaluations are conducted on the EGD dataset \cite{vandervoortErasmusGliomaDatabase2021}, containing preoperative MRIs with all four sequences (T1w, T2w, T2f, T1c) for 774 patients affected by glioma. Notably, this cohort is not included in the BraTS datasets. The confirmed tumor grade labels following the WHO2016 classification system are available for 716 subjects. We generated detailed segmentation masks of the tumors using the BraTS 2023 glioma winner's solution \cite{ferreiraHowWeWon2024}, with three regions: edema, necrosis and enhancing tumor. As demonstrated in Section C of the supplementary materials, our retrieval benchmark exhibits strong resilience to potential segmentation noise introduced by automated pipelines, maintaining consistent methods rankings and minimal metric drift.

From these regions, we define two primary regions of interest: the Whole Tumor (WT), encompassing all three zones, and the Tumor Core (TC), combining the necrotic and enhancing regions. The TC region holds particular clinical significance as the primary target for surgical resection.

\subsection{Evaluation measures}

To comprehensively evaluate the retrieval results, fine-grained ranking metrics (Sec.~\ref{sec:methods_metrics}) are computed over the top-5 retrieved volumes (\textbf{@5}) for \textbf{TC} and \textbf{WT} regions. We report Normalized Discounted Cumulative Gain ($NDCG@5$) across four clinical criteria: \textit{volume ratio} and \textit{maximum diameter} (aligning with RANO~\cite{wen2010updated} and RECIST~\cite{eisenhauerNewResponseEvaluation2009} tumor burden guidelines), \textit{distance between centers} (anatomical localization), and \textit{overlap} (a composite metric unifying scale and location). To assess the semantic alignment, the grade precision (\textit{Grade P@5}) measures the percentage of retrieved cases that match the clinical tumor grade of the query volume. We employ a 5-fold cross-validation scheme, allocating four folds as the retrieval database and one as the query set, and report metrics mean and standard deviation across the five folds.
\begin{figure*}[t!]
    \centering
    \includegraphics[width=0.9 \textwidth]{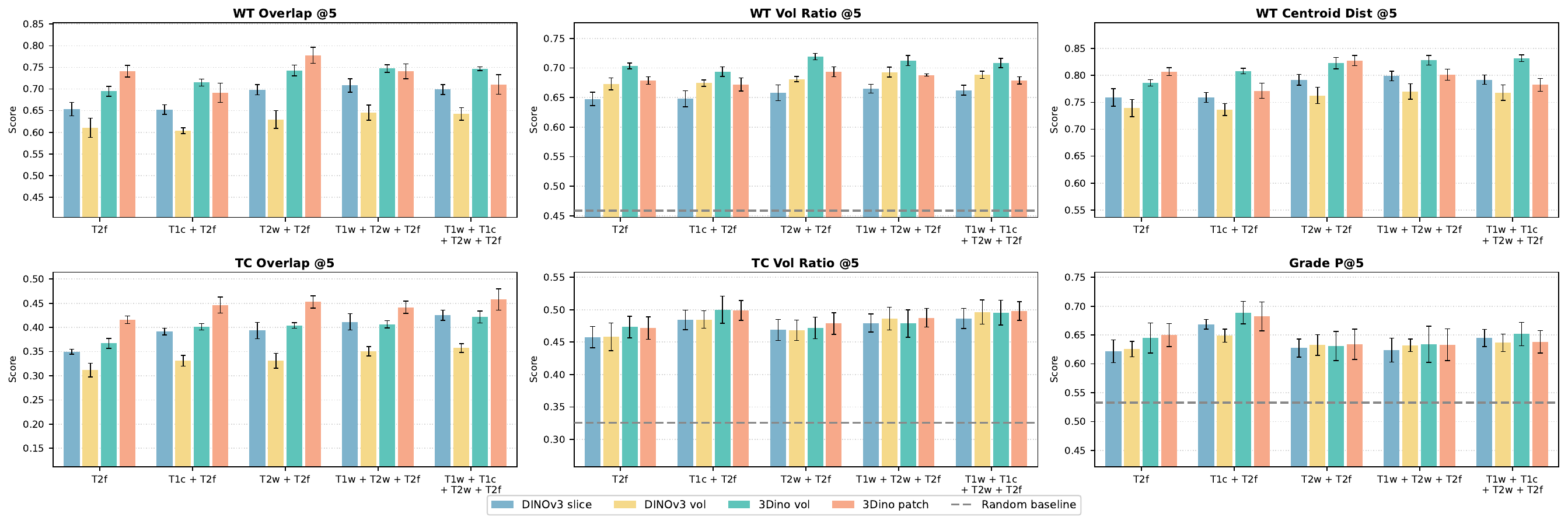}
    \caption{Multi-modal MRI fusion ablation evaluating different combinations of T1w, T1c, T2w, and T2f sequences. Performance is measured for the top-performing 2D and 3D backbones across the three retrieval paradigms, integrating our attention module, reported as mean $\pm$ standard deviation across a 5-fold cross-validation against the random baseline (dashed line).}
    \label{fig:mm_ablation}
\end{figure*}

\subsection{Results}
In this section, we compare the retrieval performance of FMs with distinct retrieval paradigms, validating the efficacy of our attention module and multi-modal fusion framework against established baselines. 

\vspace{0.5em} \noindent \textbf{Comparison of retrieval methods} 
Quantitative results evaluating the various retrieval methods and FM backbones are summarized in Fig.~\ref{fig:method_gains}. All deep-learning-based configurations substantially outperform the random baseline, consisting of randomly sampling candidates from the database for each query, across all metrics, validating the quality of the extracted latent representations.

When comparing retrieval paradigms, we observe a trade-off between global volume characterization and localized spatial precision. Volume-based approaches are generally better in metrics that require a holistic characterization of the lesion geometry, such as volume ratio and maximum diameter. Conversely, instance-level methods (slice-based and our patch-based framework) excel at capturing lesion positioning, yielding superior results in morphological overlap and center-of-mass proximity. 

We hypothesize that this divergence may be attributed to the stage at which spatial features are aggregated. In volume-based architectures, fine-grained spatial localization information might be smoothed out during the instance embeddings pooling phase. Conversely, instance-based approaches could better preserve these localized coordinate representations throughout the initial retrieval process, as the attention mechanism is applied afterward to prioritize the most pathologically relevant sub-regions.

Our proposed patch-based framework successfully capitalizes on this localized precision, particularly within the challenging TC sub-region. When paired with the 3Dino backbone, our patch-based method achieves the absolute highest performance in \textit{TC overlap@5} ($44.2\%$), significantly outperforming the standard 3D volume-based approach ($40.6\%$). Furthermore, our patch-based framework paired with NeuroVFM yields the highest semantic diagnostic alignment across the entire benchmark: \textit{Grade P@5} score of $64.2\%$. These findings demonstrate that operating on fine-grained volumetric patches rather than global volumes effectively prevents the subtle lesion signal from being diluted by surrounding healthy anatomy. 

\vspace{0.5em} \noindent \textbf{Comparison of FMs} 
Among the 2D FMs, DINOv3 demonstrates exceptionally robust performance, outperforming models natively trained on medical data across nearly all spatial metrics, such as WT overlap ($70.8\%$). This indicates that despite its out-of-domain pre-training on natural images, DINOv3 possesses superior feature transferability and generalization when adapted via our proxy classification task compared to other medical-specialized FMs. 

Still, 3D architectures yield generally superior results without requiring backbone retraining. This outcome underscores that the 3D spatial context encoded by volumetric backbones remains a significant asset for volumetric retrieval tasks. Nevertheless, the integration of our proxy fine-tuning and attention framework allows 2D models to substantially narrow this dimensional gap, offering a competitive alternative despite lacking native cross-slice awareness. 
\revision{To show foundation model superiority against traditional feature engineering, we implemented and compared with a classical 3D SIFT-Rank baseline~\cite{chauvinNeuroimageSignatureSalient2020} in Section~D of the Supplementary Material.}

\subsection{Ablation study}

\vspace{0.5em} \noindent \textbf{Proxy fine-tuning}
We analyze the incremental impact of our framework components following the ablation layout illustrated in Fig.~\ref{fig:method_gains}. We first evaluate the direct effect of adapting the 2D FMs via our proxy brain lesion classification task. As shown by the transition from base models to fine-tuned models, this domain-specific fine-tuning significantly enhances raw representation capacity across nearly all spatial metrics. A relatively marginal gain is observed for the tumor grade metric (\textit{Grade P@5}), which is expected given that the proxy optimization target was not explicitly tailored for semantic grade categorization.

\vspace{0.5em} \noindent \textbf{Attention module versus other baselines}
Next, we examine how these enhanced features are aggregated during retrieval, comparing our lesion-aware attention module against standard aggregation baselines running on top of the same fine-tuned backbones. Specifically, for slice-based retrieval, the standard baseline relies on applying rank weighting without position weighting~\cite{abachaBenchmarksMethods3D2026}, while for volume-based (2D) retrieval, the baseline performs standard average pooling embedding aggregation~\cite{jushMedicalImageRetrieval2024}. In Fig.~\ref{fig:method_gains}, these fine-tuned baseline configurations correspond precisely to the top of the yellow bars.

The integration of our attention module consistently boosts fine-tuned 2D architectures across nearly all criteria compared to existing baselines \cite{abachaBenchmarksMethods3D2026, jushMedicalImageRetrieval2024}. This consistent gain validates the principle of weighting instances of interest to improve the focus of the retrieval process specifically on target pathological regions. Interestingly, this attention-driven filtering mechanism yields only marginal improvements on the \textit{WT vol. ratio} and \textit{Grade P} metrics. This localized behavior underscores a fundamental representational bottleneck, demonstrating that evaluated 2D encoders inherently struggle to encode such characteristics.

Crucially, the performance gains are even more pronounced when applying our framework to 3D architectures. Without requiring any additional retraining of the backbone, the attention module drastically elevates 3Dino performance, especially on location-aware measures. This remarkable surge in zero-shot capability strongly validates our approach of leveraging patch-level attention to dynamically filter out uninformative healthy anatomy and ground the retrieval process on pathological features.

These findings demonstrate that our adaptation framework effectively prevents the pathological signal from being diluted by surrounding healthy anatomy (see qualitative raw vs. adapted comparisons in Fig.~\ref{fig:qualitative}). \revision{We further evaluate our attention mechanism in Section~F.3 of the Supplementary Material, confirming that it precisely targets lesion regions.}
\revision{Extended evaluations in Section~D of the Supplementary Material confirm that our attention framework outperforms literature baselines across most metrics, including ColBERT-style late interaction~\cite{khunjushContentBased3DImage2026}.}

\begin{figure*}[t!]
    \centering
    \includegraphics[width=0.9 \textwidth]{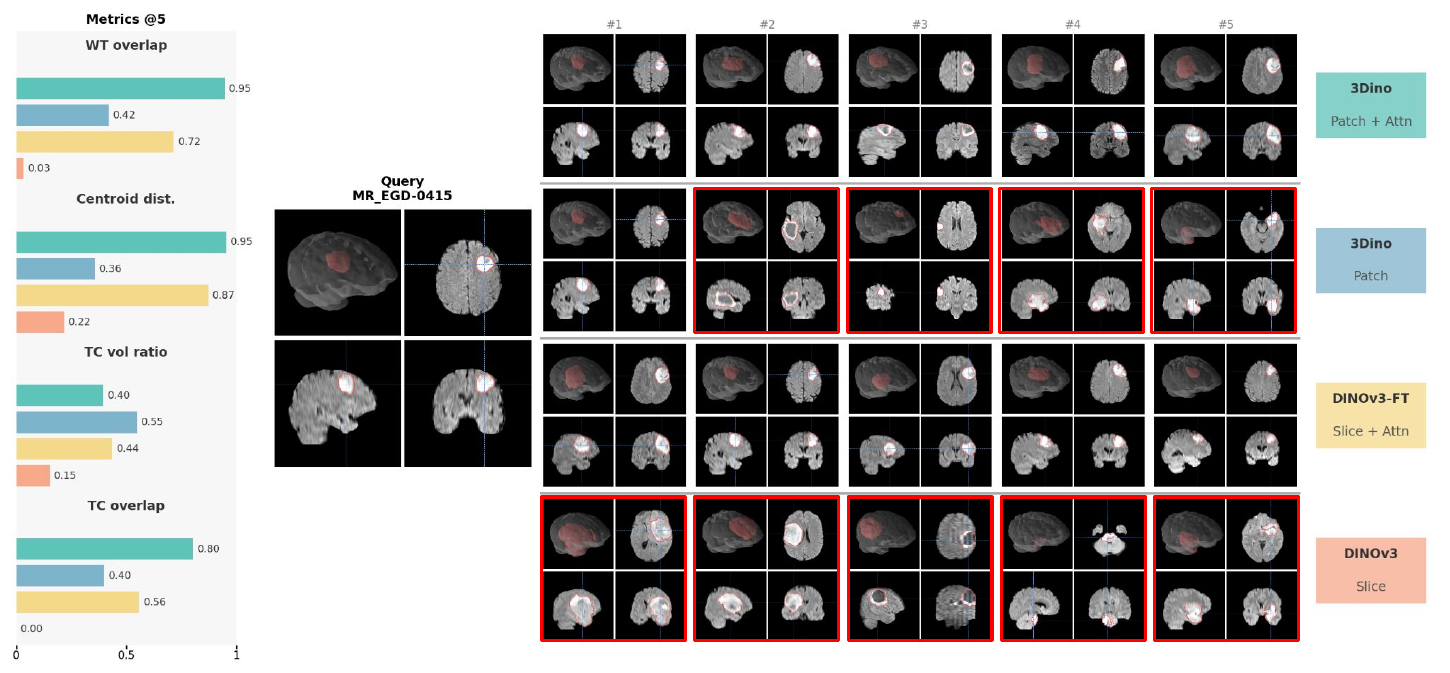}
    \caption{Representative query comparing raw methods against our adapted configurations (fine-tuning + attention for slice-based, attention for patch-based). Embeddings are extracted by leveraging our multi-modal framework with T1w, T2w and T2f modalities. Visually incorrect retrievals are highlighted in red. More examples are provided in the Supplementary Material.}    
    \label{fig:qualitative}
\end{figure*}

\vspace{0.5em} \noindent \textbf{Impact of multi-modal fusion}
To evaluate the robustness of integrating complementary MRI sequences, Fig.~\ref{fig:mm_ablation} reports an ablation study across diverse modality combinations using the top-performing backbones for each retrieval paradigm. We select T2-FLAIR (T2f) as our mono-modal baseline since this modality highlights tumor pathologies and delivers strong baseline performance.

The ablation results reveal a clear trend: multi-modal sequence fusion yields consistent performance improvements over the mono-modal baseline across nearly all architectural configurations and spatial metrics. While this performance edge is less pronounced for some modalities configurations on tumor grade retrieval measure (\textit{Grade P@5}), the absolute peak scores across the entire benchmark are achieved via multi-modal combinations. This result shows the importance of leveraging complementary sequences for robust volumetric lesion retrieval.

A granular analysis reveals that specific sequence combinations yield distinct, task-specific advantages. For instance, configurations incorporating contrast-enhanced T1-weighted (T1c) imaging exhibit a superior accuracy on \textit{TC volume ratio} and \textit{Grade P@5}. This performance aligns with the clinical intuition, as T1c sequences explicitly delineate active tumor margins, thereby facilitating the projection of these salient features into the latent space. However, maximizing the number of combined modalities does not necessarily improve the retrieval accuracy, especially on \textit{Grade P@5}. This performance drop suggests that incorporating sequences with lower task-relevance, such as T1w or T2w, into a grade classification objective injects task-irrelevant signal into the multi-modal embedding space. By diluting the discriminative clinical signatures, it diminishes the overall retrieval fidelity. A more comprehensive study on modality combinations is provided in 
Table~S6 of the Supplementary Material.

\section{Conclusion}
In this work, we addressed the lack of lesion-aware retrieval benchmarking by establishing a rigorous evaluation framework featuring fine-grained metrics that precisely quantify spatial and clinical retrieval accuracy. Our evaluation across diverse vision FMs reveals the inherent difficulty these architectures face when isolating subtle, localized pathological signals from healthy tissue. 

To address these limitations, we introduced an adaptation framework, applicable to both 2D and 3D FMs and existing retrieval methods, consisting of two distinct components: a lesion-aware attention module to focus the retrieval process on localized pathologies and a multi-modal fusion scheme to leverage diverse tissue contrasts across distinct MRI sequences. We validated our approach by comparing different architectures on the retrieval task. Our analysis shows that while 3D architectures yield better results than 2D architectures in a zero-shot setting, this performance gap is reduced by fine-tuning 2D models on a related domain task, although a notable performance disparity persists. Furthermore, we introduced a novel patch-based retrieval paradigm that demonstrates strong performance compared to traditional global volume-based methods. We believe that this instance-level methodology represents a promising direction for future 3D CBIR implementations.

The proposed benchmark and methodology provide a reproducible foundation for developing lesion-aware medical retrieval systems. Future research will 
aim at: (1) evaluating the generalization of our adaptation framework on other pathologies and anatomical regions; 
(2) designing dynamic cross-attention mechanisms for adaptive modality aggregation and missing-sequence resilience \cite{zengMissingMaskingArbitrary2024};
(3) addressing computational scaling for large-scale clinical deployment, \revision{by mitigating the latency tradeoffs of instance-level matching identified in Section E of the Supplementary Material.}

\newpage 
\section{Acknowledgements}

\revision{
This work was granted access to the HPC resources of IDRIS under the allocation 2026-AD011017618 made by GENCI. This work was also supported by the French National Research and Technology Agency (ANRT) under the CIFRE grant n° 2025/0110 in collaboration with Deemea.
}

{
    \small
    \bibliographystyle{ieeenat_truncatedv2}
    \bibliography{main,ref}

@String(CVPR= {IEEE Conf. Comput. Vis. Pattern Recog.})

@String(ECCV= {Eur. Conf. Comput. Vis.})

@String(ICLR = {Int. Conf. Learn. Represent.})

@String(CVPR  = {CVPR})

@String(ECCV  = {ECCV})

@String(ICLR  = {ICLR})

@article{wen2010updated,
  title={Updated response assessment criteria for high-grade gliomas: response assessment in neuro-oncology working group},
  author={Wen, Patrick Y and Macdonald, David R and Reardon, David A and Cloughesy, Timothy F and Sorensen, A Gregory and Galanis, Evanthia and DeGroot, John and Wick, Wolfgang and Weller, Michael and Xu, Rebecca and others},
  journal={Journal of Clinical Oncology},
  volume={28},
  number={11},
  pages={1963--1972},
  year={2010},
  publisher={American Society of Clinical Oncology}
}

@article{roux_mri_2019,
	title = {{MRI} {Atlas} of {IDH} {Wild}-{Type} {Supratentorial} {Glioblastoma}: {Probabilistic}                    {Maps} of {Phenotype}, {Management}, and {Outcomes}},
	volume = {293},
	shorttitle = {{MRI} {Atlas} of {IDH} {Wild}-{Type} {Supratentorial} {Glioblastoma}},
	doi = {10.1148/radiol.2019190491},
	number = {3},
	journal = {Radiology},
	author = {Roux, Alexandre and Roca, Pauline and Edjlali, Myriam and Sato, Kanako and Zanello, Marc and Dezamis, Edouard and Gori, Pietro and Lion, Stéphanie and Fleury, Ariane and Dhermain, Frédéric and Meder, Jean-François and Chrétien, Fabrice and Lechapt, Emmanuèle and Varlet, Pascale and Oppenheim, Catherine and Pallud, Johan},
	year = {2019},
	pages = {633--643}
}

@inproceedings{miralles_unsupervised_2026,
	title = {Unsupervised {Adaptation} of {3D} {CT} {Foundation} {Models} for {3D} {CBCT} {Segmentation}},
	booktitle = {{EMA4} {MICCAI}-{W}},
	author = {Miralles, Gauthier and Folgoc, Loic Le and Jugnon, Vincent and Gori, Pietro},
	year = {2026}
}

@article{abachaBenchmarksMethods3D2026,
  title = {Benchmarks and Methods for {{3D}} Medical Image Retrieval},
  author = {Abacha, Asma Ben and {Santamar{\'i}a-Pang}, Alberto and Lee, Ho Hin and Merkow, Jameson and Cai, Qin and Devarakonda, Surya Teja and Islam, Abdullah and Gong, Julia and Lungren, Matthew and Forghani, Reza and Jindal, Ankush and Lin, Thomas and Codella, Noel C. F. and Tarapov, Ivan},
  year = 2026,
  month = apr,
  journal = {Scientific Reports},
  publisher = {Nature Publishing Group},
  issn = {2045-2322},
  doi = {10.1038/s41598-026-38473-z},
  urldate = {2026-06-04},
  copyright = {2026 The Author(s)},
  langid = {english}
}

@article{adewoleBrainTumorSegmentation2023,
  title = {The {{Brain Tumor Segmentation}} ({{BraTS}}) {{Challenge}} 2023: {{Glioma Segmentation}} in {{Sub-Saharan Africa Patient Population}} ({{BraTS-Africa}})},
  shorttitle = {The {{Brain Tumor Segmentation}} ({{BraTS}}) {{Challenge}} 2023},
  author = {Adewole, Maruf and Rudie, Jeffrey D. and Gbadamosi, Anu and Toyobo, Oluyemisi and Raymond, Confidence and Zhang, Dong and Omidiji, Olubukola and Akinola, Rachel and Suwaid, Mohammad Abba and Emegoakor, Adaobi and Ojo, Nancy and Aguh, Kenneth and Kalaiwo, Chinasa and Babatunde, Gabriel and Ogunleye, Afolabi and Gbadamosi, Yewande and Iorpagher, Kator and Calabrese, Evan and Aboian, Mariam and Linguraru, Marius and Albrecht, Jake and Wiestler, Benedikt and Kofler, Florian and Janas, Anastasia and LaBella, Dominic and Kzerooni, Anahita Fathi and Li, Hongwei Bran and Iglesias, Juan Eugenio and Farahani, Keyvan and Eddy, James and Bergquist, Timothy and Chung, Verena and Shinohara, Russell Takeshi and Wiggins, Walter and Reitman, Zachary and Wang, Chunhao and Liu, Xinyang and Jiang, Zhifan and Familiar, Ariana and Van Leemput, Koen and Bukas, Christina and Piraud, Maire and Conte, Gian-Marco and Johansson, Elaine and Meier, Zeke and Menze, Bjoern H and Baid, Ujjwal and Bakas, Spyridon and Dako, Farouk and Fatade, Abiodun and Anazodo, Udunna C},
  year = 2023,
  journal = {arXiv preprint arXiv:2305.19369},
  eprint = {2305.19369},
  publisher = {arXiv},
  doi = {10.48550/ARXIV.2305.19369},
  urldate = {2026-06-08},
  archiveprefix = {arXiv},
  copyright = {Creative Commons Attribution 4.0 International}
}

@article{baidRSNAASNRMICCAIBraTS20212021,
  title = {The {{RSNA-ASNR-MICCAI BraTS}} 2021 {{Benchmark}} on {{Brain Tumor Segmentation}} and {{Radiogenomic Classification}}},
  author = {Baid, Ujjwal and Ghodasara, Satyam and Mohan, Suyash and Bilello, Michel and Calabrese, Evan and Colak, Errol and Farahani, Keyvan and {Kalpathy-Cramer}, Jayashree and Kitamura, Felipe C. and Pati, Sarthak and Prevedello, Luciano M. and Rudie, Jeffrey D. and Sako, Chiharu and Shinohara, Russell T. and Bergquist, Timothy and Chai, Rong and Eddy, James and Elliott, Julia and Reade, Walter and Schaffter, Thomas and Yu, Thomas and Zheng, Jiaxin and Moawad, Ahmed W. and Coelho, Luiz Otavio and McDonnell, Olivia and Miller, Elka and Moron, Fanny E. and Oswood, Mark C. and Shih, Robert Y. and Siakallis, Loizos and Bronstein, Yulia and Mason, James R. and Miller, Anthony F. and Choudhary, Gagandeep and Agarwal, Aanchal and Besada, Cristina H. and Derakhshan, Jamal J. and Diogo, Mariana C. and {Do-Dai}, Daniel D. and Farage, Luciano and Go, John L. and Hadi, Mohiuddin and Hill, Virginia B. and Iv, Michael and Joyner, David and Lincoln, Christie and Lotan, Eyal and Miyakoshi, Asako and {Sanchez-Montano}, Mariana and Nath, Jaya and Nguyen, Xuan V. and {Nicolas-Jilwan}, Manal and Jimenez, Johanna Ortiz and Ozturk, Kerem and Petrovic, Bojan D. and Shah, Chintan and Shah, Lubdha M. and Sharma, Manas and Simsek, Onur and Singh, Achint K. and Soman, Salil and Statsevych, Volodymyr and Weinberg, Brent D. and Young, Robert J. and Ikuta, Ichiro and Agarwal, Amit K. and Cambron, Sword C. and Silbergleit, Richard and Dusoi, Alexandru and Postma, Alida A. and {Letourneau-Guillon}, Laurent and {Perez-Carrillo}, Gloria J. Guzman and Saha, Atin and Soni, Neetu and Zaharchuk, Greg and Zohrabian, Vahe M. and Chen, Yingming and Cekic, Milos M. and Rahman, Akm and Small, Juan E. and Sethi, Varun and Davatzikos, Christos and Mongan, John and Hess, Christopher and Cha, Soonmee and {Villanueva-Meyer}, Javier and Freymann, John B. and Kirby, Justin S. and Wiestler, Benedikt and Crivellaro, Priscila and Colen, Rivka R. and Kotrotsou, Aikaterini and Marcus, Daniel and Milchenko, Mikhail and Nazeri, Arash and {Fathallah-Shaykh}, Hassan and Wiest, Roland and Jakab, Andras and Weber, Marc-Andre and Mahajan, Abhishek and Menze, Bjoern and Flanders, Adam E. and Bakas, Spyridon},
  year = 2021,
  month = sep,
  journal = {arXiv preprint arXiv:2107.02314},
  eprint = {2107.02314},
  primaryclass = {cs.CV},
  publisher = {arXiv},
  doi = {10.48550/arXiv.2107.02314},
  urldate = {2026-06-08},
  archiveprefix = {arXiv}
}

@inproceedings{baySURFSpeededRobust2006,
  title = {{{SURF}}: {{Speeded Up Robust Features}}},
  shorttitle = {{{SURF}}},
  booktitle = {{{ECCV}}},
  author = {Bay, Herbert and Tuytelaars, Tinne and Van Gool, Luc},
  editor = {Leonardis, Ale{\v s} and Bischof, Horst and Pinz, Axel},
  year = 2006,
  pages = {404--417},
  publisher = {Springer},
  address = {Berlin, Heidelberg},
  doi = {10.1007/11744023_32},
  isbn = {978-3-540-33833-8},
  langid = {english}
}

@article{blankemeierMerlinVisionLanguage2024,
  title = {Merlin: {{A Vision Language Foundation Model}} for {{3D Computed Tomography}}},
  shorttitle = {Merlin},
  author = {Blankemeier, Louis and Cohen, Joseph Paul and Kumar, Ashwin and Van Veen, Dave and Gardezi, Syed Jamal Safdar and Paschali, Magdalini and Chen, Zhihong and Delbrouck, Jean-Benoit and Reis, Eduardo and Truyts, Cesar and Bluethgen, Christian and Jensen, Malte Engmann Kjeldskov and Ostmeier, Sophie and Varma, Maya and Valanarasu, Jeya Maria Jose and Fang, Zhongnan and Huo, Zepeng and Nabulsi, Zaid and Ardila, Diego and Weng, Wei-Hung and Amaro, Edson and Ahuja, Neera and Fries, Jason and Shah, Nigam H. and Johnston, Andrew and Boutin, Robert D. and Wentland, Andrew and Langlotz, Curtis P. and Hom, Jason and Gatidis, Sergios and Chaudhari, Akshay S.},
  year = 2024,
  month = jun,
  journal = {Research Square},
  pages = {rs.3.rs-4546309},
  issn = {2693-5015},
  doi = {10.21203/rs.3.rs-4546309/v1},
  urldate = {2026-02-05},
  pmcid = {PMC11230513},
  pmid = {38978576}
}

@inproceedings{caoTIPSv2AdvancingVisionLanguage2026a,
  title = {{{TIPSv2}}: {{Advancing Vision-Language Pretraining}} with {{Enhanced Patch-Text Alignment}}},
  shorttitle = {{{TIPSv2}}},
  booktitle = {{{CVPR}}},
  author = {Cao, Bingyi and Chen, Koert and Maninis, Kevis-Kokitsi and Chen, Kaifeng and Karpur, Arjun and Xia, Ye and Dua, Sahil and Dabral, Tanmaya and Han, Guangxing and Han, Bohyung and Ainslie, Joshua and Bewley, Alex and Jacob, Mithun and Wagner, Ren{\'e} and Ramos, Washington and Choromanski, Krzysztof and Seyedhosseini, Mojtaba and Zhou, Howard and Araujo, Andre},
  year = 2026,
  pages = {29325--29335},
  urldate = {2026-06-04},
  langid = {english}
}

@article{chauvinNeuroimageSignatureSalient2020,
  title = {Neuroimage Signature from Salient Keypoints Is Highly Specific to Individuals and Shared by Close Relatives},
  author = {Chauvin, Laurent and Kumar, Kuldeep and Wachinger, Christian and Vangel, Marc and {de Guise}, Jacques and Desrosiers, Christian and Wells, William and Toews, Matthew and {Alzheimer's Disease Neuroimaging Initiative}},
  year = 2020,
  month = jan,
  journal = {NeuroImage},
  volume = {204},
  pages = {116208},
  issn = {1095-9572},
  doi = {10.1016/j.neuroimage.2019.116208},
  langid = {english},
  pmcid = {PMC6931906},
  pmid = {31546048}
}

@article{choeContentbasedImageRetrieval2022,
  title = {Content-Based {{Image Retrieval}} by {{Using Deep Learning}} for {{Interstitial}}                     {{Lung Disease Diagnosis}} with {{Chest CT}}},
  author = {Choe, Jooae and Hwang, Hye Jeon and Seo, Joon Beom and Lee, Sang Min and Yun, Jihye and Kim, Min-Ju and Jeong, Jewon and Lee, Youngsoo and Jin, Kiok and Park, Rohee and Kim, Jihoon and Jeon, Howook and Kim, Namkug and Yi, Jaeyoun and Yu, Donghoon and Kim, Byeongsoo},
  year = 2022,
  month = jan,
  journal = {Radiology},
  volume = {302},
  number = {1},
  pages = {187--197},
  publisher = {Radiological Society of North America},
  issn = {0033-8419},
  doi = {10.1148/radiol.2021204164},
  urldate = {2026-03-18}
}

@inproceedings{choiPatchwiseRetrievalBag2026,
  title = {Patch-Wise {{Retrieval}}: {{A Bag}} of {{Practical Techniques}} for {{Instance}}-Level {{Matching}}},
  shorttitle = {Patch-Wise {{Retrieval}}},
  booktitle = {{{WACV}}},
  author = {Choi, Wonseok and Lim, Sohwi and {Hyeon-Woo}, Nam and {Ye-Bin}, Moon and Jeong, Dong-Ju and Hwang, Jinyoung and Oh, Tae-Hyun},
  year = 2026,
  pages = {4922--4931},
  urldate = {2026-05-27},
  langid = {english}
}

@inproceedings{dalalHistogramsOrientedGradients2005,
  title = {Histograms of Oriented Gradients for Human Detection},
  booktitle = {{{CVPR}}},
  author = {Dalal, N. and Triggs, B.},
  year = 2005,
  month = jun,
  volume = {1},
  pages = {886-893 vol. 1},
  issn = {1063-6919},
  doi = {10.1109/CVPR.2005.177},
  urldate = {2026-06-05}
}

@article{dancetteCuriaMultiModalFoundation2025,
  title = {Curia: {{A Multi-Modal Foundation Model}} for {{Radiology}}},
  shorttitle = {Curia},
  author = {Dancette, Corentin and Khlaut, Julien and Saporta, Antoine and Philippe, Helene and Ferreres, Elodie and Callard, Baptiste and Danielou, Th{\'e}o and Alberge, L{\'e}o and Machado, L{\'e}o and Tordjman, Daniel and Dupuis, Julie and Floch, Korentin Le and Terrail, Jean Du and Moshiri, Mariam and Dercle, Laurent and Boeken, Tom and Gregory, Jules and Ronot, Maxime and Legou, Fran{\c c}ois and Roux, Pascal and Sapoval, Marc and Manceron, Pierre and H{\'e}rent, Paul},
  year = 2025,
  month = sep,
  journal = {arXiv preprint arXiv:2509.06830},
  eprint = {2509.06830},
  primaryclass = {cs},
  publisher = {arXiv},
  doi = {10.48550/arXiv.2509.06830},
  urldate = {2026-02-04},
  archiveprefix = {arXiv}
}

@article{douzeFaissLibrary2026,
  title = {The {{Faiss Library}}},
  author = {Douze, Matthijs and Guzhva, Alexandr and Deng, Chengqi and Johnson, Jeff and Szilvasy, Gergely and Mazar{\'e}, Pierre-Emmanuel and Lomeli, Maria and Hosseini, Lucas and J{\'e}gou, Herv{\'e}},
  year = 2026,
  month = apr,
  journal = {IEEE Transactions on Big Data},
  volume = {12},
  number = {2},
  pages = {346--361},
  issn = {2332-7790, 2372-2096},
  doi = {10.1109/TBDATA.2025.3618474},
  urldate = {2026-10-30},
  copyright = {https://creativecommons.org/licenses/by/4.0/legalcode}
}

@article{eisenhauerNewResponseEvaluation2009,
  title = {New Response Evaluation Criteria in Solid Tumours: {{Revised RECIST}} Guideline (Version 1.1)},
  shorttitle = {New Response Evaluation Criteria in Solid Tumours},
  author = {Eisenhauer, E. A. and Therasse, P. and Bogaerts, J. and Schwartz, L. H. and Sargent, D. and Ford, R. and Dancey, J. and Arbuck, S. and Gwyther, S. and Mooney, M. and Rubinstein, L. and Shankar, L. and Dodd, L. and Kaplan, R. and Lacombe, D. and Verweij, J.},
  year = 2009,
  month = jan,
  journal = {European Journal of Cancer},
  series = {Response Assessment in Solid Tumours ({{RECIST}}): {{Version}} 1.1 and Supporting Papers},
  volume = {45},
  number = {2},
  pages = {228--247},
  issn = {0959-8049},
  doi = {10.1016/j.ejca.2008.10.026},
  urldate = {2026-08-25}
}

@article{ferreiraHowWeWon2024,
  title = {How We Won {{BraTS}} 2023 {{Adult Glioma}} Challenge? {{Just}} Faking It! {{Enhanced Synthetic Data Augmentation}} and {{Model Ensemble}} for Brain Tumour Segmentation},
  shorttitle = {How We Won {{BraTS}} 2023 {{Adult Glioma}} Challenge?},
  author = {Ferreira, Andr{\'e} and Solak, Naida and Li, Jianning and Dammann, Philipp and Kleesiek, Jens and Alves, Victor and Egger, Jan},
  year = 2024,
  journal = {arXiv preprint arXiv:2402.17317},
  eprint = {2402.17317},
  publisher = {arXiv},
  doi = {10.48550/ARXIV.2402.17317},
  urldate = {2026-06-04},
  archiveprefix = {arXiv},
  copyright = {arXiv.org perpetual, non-exclusive license}
}

@article{hagmannMappingStructuralCore2008,
  title = {Mapping the {{Structural Core}} of {{Human Cerebral Cortex}}},
  author = {Hagmann, Patric and Cammoun, Leila and Gigandet, Xavier and Meuli, Reto and Honey, Christopher J. and Wedeen, Van J. and Sporns, Olaf},
  year = 2008,
  month = jul,
  journal = {PLOS Biology},
  volume = {6},
  number = {7},
  pages = {e159},
  publisher = {Public Library of Science},
  issn = {1545-7885},
  doi = {10.1371/journal.pbio.0060159},
  urldate = {2026-06-26},
  langid = {english}
}

@article{hernandezpetzscheISLES2022Multicenter2022,
  title = {{{ISLES}} 2022: {{A}} Multi-Center Magnetic Resonance Imaging Stroke Lesion Segmentation Dataset},
  shorttitle = {{{ISLES}} 2022},
  author = {Hernandez Petzsche, Moritz R. and De La Rosa, Ezequiel and Hanning, Uta and Wiest, Roland and Valenzuela, Waldo and Reyes, Mauricio and Meyer, Maria and Liew, Sook-Lei and Kofler, Florian and Ezhov, Ivan and Robben, David and Hutton, Alexandre and Friedrich, Tassilo and Zarth, Teresa and B{\"u}rkle, Johannes and Baran, The Anh and Menze, Bj{\"o}rn and Broocks, Gabriel and Meyer, Lukas and Zimmer, Claus and {Boeckh-Behrens}, Tobias and Berndt, Maria and Ikenberg, Benno and Wiestler, Benedikt and Kirschke, Jan S.},
  year = 2022,
  month = dec,
  journal = {Scientific Data},
  volume = {9},
  number = {1},
  pages = {762},
  issn = {2052-4463},
  doi = {10.1038/s41597-022-01875-5},
  urldate = {2026-10-30},
  langid = {english}
}

@inproceedings{huLoRALowRankAdaptation2021,
  title = {{{LoRA}}: {{Low-Rank Adaptation}} of {{Large Language Models}}},
  shorttitle = {{{LoRA}}},
  booktitle = {{{ICLR}}},
  author = {Hu, Edward J. and Shen, Yelong and Wallis, Phillip and {Allen-Zhu}, Zeyuan and Li, Yuanzhi and Wang, Shean and Wang, Lu and Chen, Weizhu},
  year = 2021,
  month = oct,
  urldate = {2026-06-03},
  langid = {english}
}

@inproceedings{ilseAttentionbasedDeepMultiple2018,
  title = {Attention-Based {{Deep Multiple Instance Learning}}},
  booktitle = {{{ICML}}},
  author = {Ilse, Maximilian and Tomczak, Jakub and Welling, Max},
  year = 2018,
  month = jul,
  pages = {2127--2136},
  publisher = {PMLR},
  issn = {2640-3498},
  urldate = {2026-06-08},
  langid = {english}
}

@article{isenseeAutomatedBrainExtraction2019,
  title = {Automated Brain Extraction of Multisequence {{MRI}} Using Artificial Neural Networks},
  author = {Isensee, Fabian and Schell, Marianne and Pflueger, Irada and Brugnara, Gianluca and Bonekamp, David and Neuberger, Ulf and Wick, Antje and Schlemmer, Heinz-Peter and Heiland, Sabine and Wick, Wolfgang and Bendszus, Martin and Maier-Hein, Klaus H. and Kickingereder, Philipp},
  year = 2019,
  month = dec,
  journal = {Human Brain Mapping},
  volume = {40},
  number = {17},
  pages = {4952--4964},
  issn = {1065-9471, 1097-0193},
  doi = {10.1002/hbm.24750},
  urldate = {2026-06-26},
  langid = {english}
}

@inproceedings{jiaVisualPromptTuning2022,
  title = {Visual {{Prompt Tuning}}},
  booktitle = {{{ECCV}}},
  author = {Jia, Menglin and Tang, Luming and Chen, Bor-Chun and Cardie, Claire and Belongie, Serge and Hariharan, Bharath and Lim, Ser-Nam},
  editor = {Avidan, Shai and Brostow, Gabriel and Ciss{\'e}, Moustapha and Farinella, Giovanni Maria and Hassner, Tal},
  year = 2022,
  pages = {709--727},
  publisher = {Springer Nature Switzerland},
  address = {Cham},
  doi = {10.1007/978-3-031-19827-4_41},
  isbn = {978-3-031-19827-4},
  langid = {english}
}

@inproceedings{jushMedicalImageRetrieval2024,
  title = {Medical {{Image Retrieval Using Pretrained Embeddings}}},
  booktitle = {{{ISBI}}},
  author = {Jush, Farnaz Khun and Truong, Tuan and Vogler, Steffen and Lenga, Matthias},
  year = 2024,
  month = may,
  pages = {1--5},
  issn = {1945-8452},
  doi = {10.1109/ISBI56570.2024.10635170},
  urldate = {2026-03-13}
}

@inproceedings{khattabColBERTEfficientEffective2020,
  title = {{{ColBERT}}: {{Efficient}} and {{Effective Passage Search}} via {{Contextualized Late Interaction}} over {{BERT}}},
  shorttitle = {{{ColBERT}}},
  booktitle = {{{SIGIR}}},
  author = {Khattab, Omar and Zaharia, Matei},
  year = 2020,
  month = jul,
  pages = {39--48},
  publisher = {ACM},
  address = {Virtual Event China},
  doi = {10.1145/3397271.3401075},
  urldate = {2026-08-14},
  isbn = {978-1-4503-8016-4},
  langid = {english}
}

@article{khunjushContentBased3DImage2026,
  title = {Content-{{Based 3D Image Retrieval}} and a {{ColBERT-Inspired Re}}-Ranking for {{Tumor Flagging}} and {{Staging}}},
  author = {Khun Jush, Farnaz and Vogler, Steffen and Lenga, Matthias},
  year = 2026,
  month = jun,
  journal = {Journal of Imaging Informatics in Medicine},
  volume = {39},
  number = {3},
  pages = {2072--2094},
  issn = {2948-2933},
  doi = {10.1007/s10278-025-01598-0}
}

@article{khunjushContentBasedImageRetrieval2025a,
  title = {Content-{{Based Image Retrieval}} for {{Multi-Class Volumetric Radiology Images}}: {{A Benchmark Study}}},
  shorttitle = {Content-{{Based Image Retrieval}} for {{Multi-Class Volumetric Radiology Images}}},
  author = {Khun Jush, Farnaz and Vogler, Steffen and Truong, Tuan and Lenga, Matthias},
  year = 2025,
  journal = {IEEE Access},
  volume = {13},
  pages = {68066--68083},
  issn = {2169-3536},
  doi = {10.1109/ACCESS.2025.3561594},
  urldate = {2026-06-04},
  copyright = {https://creativecommons.org/licenses/by-nc-nd/4.0/}
}

@article{kobayashiDecomposingNormalAbnormal2021,
  title = {Decomposing Normal and Abnormal Features of Medical Images for Content-Based Image Retrieval of Glioma Imaging},
  author = {Kobayashi, Kazuma and Hataya, Ryuichiro and Kurose, Yusuke and Miyake, Mototaka and Takahashi, Masamichi and Nakagawa, Akiko and Harada, Tatsuya and Hamamoto, Ryuji},
  year = 2021,
  month = dec,
  journal = {Medical Image Analysis},
  volume = {74},
  pages = {102227},
  issn = {13618415},
  doi = {10.1016/j.media.2021.102227},
  urldate = {2026-02-20},
  langid = {english}
}

@article{kondepudiHealthSystemLearning2026,
  title = {Health System Learning Enables Generalist Neuroimaging Models},
  author = {Kondepudi, Akhil and Rao, Akshay and Zhao, Chenhui and Lyu, Yiwei and Harake, Samir and Banerjee, Soumyanil and Ogle, Jacob and Joshi, Rushikesh and Meissner, Anna-Katharina and Hou, Xinhai and Jiang, Cheng and Chowdury, Asadur and Srinivasan, Ashok and Athey, Brian and Gulani, Vikas and Pandey, Aditya and Lee, Honglak and Hollon, Todd},
  year = 2026,
  month = aug,
  journal = {Nature Medicine},
  volume = {32},
  number = {8},
  pages = {2831--2837},
  issn = {1078-8956, 1546-170X},
  doi = {10.1038/s41591-026-04497-1},
  urldate = {2026-10-14},
  langid = {english}
}

@article{kruthikaCBIRSystemUsing2019,
  title = {{{CBIR}} System Using {{Capsule Networks}} and {{3D CNN}} for {{Alzheimer}}'s Disease Diagnosis},
  author = {Kruthika, K.R. and Rajeswari and Maheshappa, H.D.},
  year = 2019,
  journal = {Informatics in Medicine Unlocked},
  volume = {14},
  pages = {59--68},
  issn = {23529148},
  doi = {10.1016/j.imu.2018.12.001},
  urldate = {2026-03-24},
  langid = {english}
}

@article{labellaASNRMICCAIBrainTumor2023,
  title = {The {{ASNR-MICCAI Brain Tumor Segmentation}} ({{BraTS}}) {{Challenge}} 2023: {{Intracranial Meningioma}}},
  shorttitle = {The {{ASNR-MICCAI Brain Tumor Segmentation}} ({{BraTS}}) {{Challenge}} 2023},
  author = {LaBella, Dominic and Adewole, Maruf and {Alonso-Basanta}, Michelle and Altes, Talissa and Anwar, Syed Muhammad and Baid, Ujjwal and Bergquist, Timothy and Bhalerao, Radhika and Chen, Sully and Chung, Verena and Conte, Gian-Marco and Dako, Farouk and Eddy, James and Ezhov, Ivan and Godfrey, Devon and Hilal, Fathi and Familiar, Ariana and Farahani, Keyvan and Iglesias, Juan Eugenio and Jiang, Zhifan and Johanson, Elaine and Kazerooni, Anahita Fathi and Kent, Collin and Kirkpatrick, John and Kofler, Florian and Leemput, Koen Van and Li, Hongwei Bran and Liu, Xinyang and Mahtabfar, Aria and {McBurney-Lin}, Shan and McLean, Ryan and Meier, Zeke and Moawad, Ahmed W. and Mongan, John and Nedelec, Pierre and Pajot, Maxence and Piraud, Marie and Rashid, Arif and Reitman, Zachary and Shinohara, Russell Takeshi and Velichko, Yury and Wang, Chunhao and Warman, Pranav and Wiggins, Walter and Aboian, Mariam and Albrecht, Jake and Anazodo, Udunna and Bakas, Spyridon and Flanders, Adam and Janas, Anastasia and Khanna, Goldey and Linguraru, Marius George and Menze, Bjoern and Nada, Ayman and Rauschecker, Andreas M. and Rudie, Jeff and Tahon, Nourel Hoda and {Villanueva-Meyer}, Javier and Wiestler, Benedikt and Calabrese, Evan},
  year = 2023,
  month = may,
  journal = {arXiv preprint arXiv:2305.07642},
  eprint = {2305.07642},
  primaryclass = {cs.CV},
  publisher = {arXiv},
  doi = {10.48550/arXiv.2305.07642},
  urldate = {2026-06-08},
  archiveprefix = {arXiv}
}

@article{liewLargeCuratedOpensource2022,
  title = {A Large, Curated, Open-Source Stroke Neuroimaging Dataset to Improve Lesion Segmentation Algorithms},
  author = {Liew, Sook-Lei and Lo, Bethany P. and Donnelly, Miranda R. and {Zavaliangos-Petropulu}, Artemis and Jeong, Jessica N. and Barisano, Giuseppe and Hutton, Alexandre and Simon, Julia P. and Juliano, Julia M. and Suri, Anisha and Wang, Zhizhuo and Abdullah, Aisha and Kim, Jun and Ard, Tyler and Banaj, Nerisa and Borich, Michael R. and Boyd, Lara A. and Brodtmann, Amy and Buetefisch, Cathrin M. and Cao, Lei and Cassidy, Jessica M. and Ciullo, Valentina and Conforto, Adriana B. and Cramer, Steven C. and {Dacosta-Aguayo}, Rosalia and De La Rosa, Ezequiel and Domin, Martin and Dula, Adrienne N. and Feng, Wuwei and Franco, Alexandre R. and Geranmayeh, Fatemeh and Gramfort, Alexandre and Gregory, Chris M. and Hanlon, Colleen A. and Hordacre, Brenton G. and Kautz, Steven A. and Khlif, Mohamed Salah and Kim, Hosung and Kirschke, Jan S. and Liu, Jingchun and Lotze, Martin and MacIntosh, Bradley J. and Matar{\'o}, Maria and Mohamed, Feroze B. and Nordvik, Jan E. and Park, Gilsoon and Pienta, Amy and Piras, Fabrizio and Redman, Shane M. and Revill, Kate P. and Reyes, Mauricio and Robertson, Andrew D. and Seo, Na Jin and Soekadar, Surjo R. and Spalletta, Gianfranco and Sweet, Alison and Telenczuk, Maria and Thielman, Gregory and Westlye, Lars T. and Winstein, Carolee J. and Wittenberg, George F. and Wong, Kristin A. and Yu, Chunshui},
  year = 2022,
  month = jun,
  journal = {Scientific Data},
  volume = {9},
  number = {1},
  pages = {320},
  issn = {2052-4463},
  doi = {10.1038/s41597-022-01401-7},
  urldate = {2026-06-08},
  langid = {english}
}

@inproceedings{liuReBrainBrainMRI2026,
  title = {{{ReBrain}}: {{Brain MRI Reconstruction}} from {{Sparse CT Slice}} via {{Retrieval-Augmented Diffusion}}},
  shorttitle = {{{ReBrain}}},
  booktitle = {{{WACV}}},
  author = {Liu, Junming and Sun, Yifei and Cheng, Weihua and Kang, Yujin and Chen, Yirong and Wang, Ding and Zeng, Guosun},
  year = 2026,
  pages = {4004--4014},
  urldate = {2026-04-16},
  langid = {english}
}

@inproceedings{liuRevisiting2DFoundation2026a,
  title = {Revisiting {{2D Foundation Models}} for {{Scalable 3D Medical Image Classification}}},
  booktitle = {{{CVPR}}},
  author = {Liu, Han and Georgescu, Bogdan and Zhang, Yanbo and Yoo, Youngjin and Baumgartner, Michael and Gao, Riqiang and Wang, Jianing and Zhao, Gengyan and Gibson, Eli and Comaniciu, Dorin and Grbic, Sasa},
  year = 2026,
  pages = {30021--30031},
  urldate = {2026-06-04},
  langid = {english}
}

@article{loweDistinctiveImageFeatures2004,
  title = {Distinctive {{Image Features}} from {{Scale-Invariant Keypoints}}},
  author = {Lowe, David G.},
  year = 2004,
  month = nov,
  journal = {International Journal of Computer Vision},
  volume = {60},
  number = {2},
  pages = {91--110},
  issn = {1573-1405},
  doi = {10.1023/B:VISI.0000029664.99615.94},
  urldate = {2026-06-05},
  langid = {english}
}

@article{mahbodEvaluatingPretrainedConvolutional2025,
  title = {Evaluating Pre-Trained Convolutional Neural Networks and Foundation Models as Feature Extractors for Content-Based Medical Image Retrieval},
  author = {Mahbod, Amirreza and Saeidi, Nematollah and Hatamikia, Sepideh and Woitek, Ramona},
  year = 2025,
  month = jun,
  journal = {Engineering Applications of Artificial Intelligence},
  volume = {150},
  pages = {110571},
  issn = {0952-1976},
  doi = {10.1016/j.engappai.2025.110571},
  urldate = {2026-03-23}
}

@article{malekiAnalysisMICCAIBrain2025,
  title = {Analysis of the {{MICCAI Brain Tumor Segmentation}} -- {{Metastases}} ({{BraTS-METS}}) 2025 {{Lighthouse Challenge}}: {{Brain Metastasis Segmentation}} on {{Pre}}- and {{Post}}-Treatment {{MRI}}},
  shorttitle = {Analysis of the {{MICCAI Brain Tumor Segmentation}} -- {{Metastases}} ({{BraTS-METS}}) 2025 {{Lighthouse Challenge}}},
  author = {Maleki, Nazanin and Amiruddin, Raisa and Moawad, Ahmed W. and Yordanov, Nikolay and Gkampenis, Athanasios and Fehringer, Pascal and Umeh, Fabian and Chukwurah, Crystal and Memon, Fatima and Petrovic, Bojan and Cramer, Justin and Krycia, Mark and Shrickel, Elizabeth B. and Ikuta, Ichiro and Thompson, Gerard and Vidal, Lorenna and Kosovic, Vilma and {Goldman-Yassen}, Adam E. and Hill, Virginia and So, Tiffany and Mhana, Sedra and Alotaibi, Albara and Page, Nathan and Bhatia, Prisha and Guelen, Melisa S. and Sharifi, Yasaman and Jakovljevic, Marko and Abosabie, Salma and Abosabie, Sara and Ghonim, Mohanad and Ghonim, Mohamed and Manteghinejad, Amirreza and Janas, Anastasia and Krantchev, Kiril and Adewole, Maruf and Albrecht, Jake and Anazodo, Udunna and Aneja, Sanjay and Anwar, Syed Muhammad and Bergquist, Timothy and Chiang, Veronica and Chung, Verena and Conte, Gian Marco and Dako, Farouk and Eddy, James and Ezhov, Ivan and Khalili, Nastaran and Farahani, Keyvan and Iglesias, Juan Eugenio and Jiang, Zhifan and Johanson, Elaine and Kazerooni, Anahita Fathi and Kofler, Florian and LaBella, Dominic and Leemput, Koen Van and Li, Hongwei Bran and Linguraru, Marius George and Liu, Xinyang and Meier, Zeke and Menze, Bjoern H. and Moy, Harrison and Osenberg, Klara and Piraud, Marie and Reitman, Zachary and Shinohara, Russell Takeshi and Wang, Chunhao and Wiestler, Benedikt and Wiggins, Walter and Shafique, Umber and Willms, Klara and Avesta, Arman and Bousabarah, Khaled and Chakrabarty, Satrajit and Gennaro, Nicolo and Holler, Wolfgang and Kaur, Manpreet and LaMontagne, Pamela and Lin, MingDe and Lost, Jan and Marcus, Daniel S. and Maresca, Ryan and Merkaj, Sarah and Pedersen, Gabriel Cassinelli and von Reppert, Marc and Sotiras, Aristeidis and Teytelboym, Oleg and Tillmans, Niklas and Westerhoff, Malte and Youssef, Ayda and Godfrey, Devon and Floyd, Scott and Rauschecker, Andreas and {Villanueva-Meyer}, Javier and Pfl{\"u}ger, Irada and Cho, Jaeyoung and Bendszus, Martin and Brugnara, Gianluca and {Perez-Carillo}, Gloria J. Guzman and Johnson, Derek R. and Kam, Anthony and Kwan, Benjamin Yin Ming and Lai, Lillian and Lall, Neil U. and Patro, Satya Narayana and Wu, Lei and Bansal, Anu and Barkhof, Frederik and Besada, Cristina and Chu, Sammy and Druzgal, Jason and Dusoi, Alexandru and Farage, Luciano and Feltrin, Fabricio and Fong, Amy and Fung, Steve H. and Gray, R. Ian and Iv, Michael and Postma, Alida A. and Mahajan, Amit and Joyner, David and Krumpelman, Chase and {Letourneau-Guillon}, Laurent and Lincoln, Christie M. and Maros, Mate E. and Miller, Elka and Mor{\'o}n, Fanny and Nimchinsky, Esther A. and Ozsarlak, Ozkan and Patel, Uresh and Rohatgi, Saurabh and Saha, Atin and Sayah, Anousheh and Schwartz, Eric D. and Shih, Robert and Shiroishi, Mark S. and Small, Juan E. and Tanwar, Manoj and Valerie, Jewels and Weinberg, Brent D. and White, Matthew L. and Young, Robert and Zohrabian, Vahe M. and Azizova, Aynur and Br{\"u}{\ss}eler, Melanie Maria Theresa and Okar, Abdullah and Pasquini, Luca and Sharifi, Yasaman and Singh, Gagandeep and Sollmann, Nico and Soumala, Theodora and Taherzadeh, Mahsa and Vollmuth, Philipp and {Foltyn-Dumitru}, Martha and Malhotra, Ajay and Dellepiane, Francesco and {P{\'e}rez-Garc{\'i}a}, V{\'i}ctor M. and Elhalawani, Hesham and de Verdier, Maria Correia and Rubaiey, Sanaria Al and Armindo, Rui Duarte and Ashraf, Kholod and Asla, Moamen M. and Badawy, Mohamed and Bisschop, Jeroen and Lomer, Nima Broomand and Bukatz, Jan and Chen, Jim and Cimflova, Petra and Corr, Felix and Crawley, Alexis and Deptula, Lisa and Elakhdar, Tasneem and Shawali, Islam H. and Faghani, Shahriar and Frick, Alexandra and Gulati, Vaibhav and Haider, Muhammad Ammar and Hierro, F{\'a}tima and Dahl, Rasmus Holmboe and Jacobs, Sarah Maria and Hsieh, Kuang-chun Jim and Kandemirli, Sedat G. and Kersting, Katharina and Kida, Laura and Kollia, Sofia and Koukoulithras, Ioannis and Li, Xiao and Abouelatta, Ahmed and Mansour, Aya and {Maria-Zamfirescu}, Ruxandra-Catrinel and Marsiglia, Marcela and {Mateo-Camacho}, Yohana Sarahi and McArthur, Mark and McDonnel, Olivia and McHugh, Maire and Moassefi, Mana and Morsi, Samah Mostafa and Munteanu, Alexander and Nandolia, Khanak K. and Naqvi, Syed Raza and Nikanpour, Yalda and Alnoury, Mostafa and Nouh, Abdullah Mohamed Aly and Pappafava, Francesca and Patel, Markand D. and Petrucci, Samantha and Rawie, Eric and Raymond, Scott and Roohani, Borna and Sabouhi, Sadeq and Garcia, Laura M. Sanchez and Shaked, Zoe and Suthar, Pokhraj P. and Altes, Talissa and Isufi, Edvin and Dhemesh, Yaseen and Gass, Jaime and Thacker, Jonathan and Tarabishy, Abdul Rahman and Turner, Benjamin and Vacca, Sebastiano and Vilanilam, George K. and Warren, Daniel and Weiss, David and Worede, Fikadu and Yousry, Sara and Lerebo, Wondwossen and Aristizabal, Alejandro and Karargyris, Alexandros and Kassem, Hasan and Pati, Sarthak and Sheller, Micah and Link, Katherine E. and Calabrese, Evan and Tahon, Nourel Hoda and Nada, Ayman and Rudie, Jeffrey D. and Reid, Janet and Darge, Kassa and Abayazeed, Aly H. and Lohmann, Philipp and Velichko, Yuri S. and Bakas, Spyridon and Aboian, Mariam},
  year = 2025,
  month = jul,
  journal = {arXiv preprint arXiv:2504.12527},
  eprint = {2504.12527},
  primaryclass = {q-bio.OT},
  publisher = {arXiv},
  doi = {10.48550/arXiv.2504.12527},
  urldate = {2026-06-08},
  archiveprefix = {arXiv}
}

@article{nanRevisitingMedicalImage2025,
  title = {Revisiting Medical Image Retrieval via Knowledge Consolidation},
  author = {Nan, Yang and Zhou, Huichi and Xing, Xiaodan and Papanastasiou, Giorgos and Zhu, Lei and Gao, Zhifan and Frangi, Alejandro F. and Yang, Guang},
  year = 2025,
  month = may,
  journal = {Medical Image Analysis},
  volume = {102},
  pages = {103553},
  issn = {1361-8415},
  doi = {10.1016/j.media.2025.103553},
  urldate = {2026-03-25}
}

@article{nehaRadiomicsMedicalImaging2026,
  title = {Radiomics in {{Medical Imaging}}: {{Methods}}, {{Applications}}, and {{Challenges}}},
  shorttitle = {Radiomics in {{Medical Imaging}}},
  author = {Neha, Fnu and Shukla, Deepak Kumar},
  year = 2026,
  month = may,
  journal = {Journal of Imaging},
  volume = {12},
  number = {6},
  pages = {220},
  issn = {2313-433X},
  doi = {10.3390/jimaging12060220},
  urldate = {2026-08-24},
  pmcid = {PMC13301692},
  pmid = {42346883}
}

@article{oquabDINOv2LearningRobust2023,
  title = {{{DINOv2}}: {{Learning Robust Visual Features}} without {{Supervision}}},
  shorttitle = {{{DINOv2}}},
  author = {Oquab, Maxime and Darcet, Timoth{\'e}e and Moutakanni, Th{\'e}o and Vo, Huy and Szafraniec, Marc and Khalidov, Vasil and Fernandez, Pierre and Haziza, Daniel and Massa, Francisco and {El-Nouby}, Alaaeldin and Assran, Mahmoud and Ballas, Nicolas and Galuba, Wojciech and Howes, Russell and Huang, Po-Yao and Li, Shang-Wen and Misra, Ishan and Rabbat, Michael and Sharma, Vasu and Synnaeve, Gabriel and Xu, Hu and Jegou, Herv{\'e} and Mairal, Julien and Labatut, Patrick and Joulin, Armand and Bojanowski, Piotr},
  year = 2023,
  journal = {arXiv preprint arXiv:2304.07193},
  eprint = {2304.07193},
  publisher = {arXiv},
  doi = {10.48550/ARXIV.2304.07193},
  urldate = {2026-10-30},
  archiveprefix = {arXiv},
  copyright = {arXiv.org perpetual, non-exclusive license}
}

@article{ozturkContentbasedMedicalImage2023,
  title = {Content-Based Medical Image Retrieval with Opponent Class Adaptive Margin Loss},
  author = {{\"O}zt{\"u}rk, {\c S}aban and {\c C}elik, Emin and {\c C}ukur, Tolga},
  year = 2023,
  month = aug,
  journal = {Information Sciences},
  volume = {637},
  pages = {118938},
  issn = {00200255},
  doi = {10.1016/j.ins.2023.118938},
  urldate = {2026-06-24},
  langid = {english}
}

@inproceedings{panLightweightAutomatedMedical2026,
  title = {Lightweight {{Automated Medical Report Generation Integrating Visual Retrieval Priors}}},
  booktitle = {{{ISBDAS}}},
  author = {Pan, Yucheng},
  year = 2026,
  month = mar,
  pages = {597--602},
  doi = {10.1109/ISBDAS69350.2026.11484167},
  urldate = {2026-05-26}
}

@inproceedings{puglisiDeepBrainPrintNovelContrastive2024,
  title = {{{DeepBrainPrint}}: {{A Novel Contrastive Framework}} for {{Brain MRI Re-Identification}}},
  shorttitle = {{{DeepBrainPrint}}},
  booktitle = {{{MIDL}}},
  author = {Puglisi, Lemuel and Eshaghi, Arman and Parker, Geoff and Barkhof, Frederik and Alexander, Daniel C. and Ravi, Daniele},
  year = 2024,
  month = jan,
  pages = {716--729},
  publisher = {PMLR},
  issn = {2640-3498},
  urldate = {2026-08-12},
  langid = {english}
}

@article{salmeConceptEnhancedMultimodalRAG2026,
  title = {Concept-{{Enhanced Multimodal RAG}}: {{Towards Interpretable}} and {{Accurate Radiology Report Generation}}},
  shorttitle = {Concept-{{Enhanced Multimodal RAG}}},
  author = {Salm{\`e}, Marco and Siciliano, Federico and Silvestri, Fabrizio and Soda, Paolo and Sicilia, Rosa and Guarrasi, Valerio},
  year = 2026,
  month = may,
  journal = {Information Systems Frontiers},
  issn = {1572-9419},
  doi = {10.1007/s10796-026-10741-3},
  urldate = {2026-05-26},
  langid = {english}
}

@article{schaeferLocalGlobalParcellationHuman2018,
  title = {Local-{{Global Parcellation}} of the {{Human Cerebral Cortex}} from {{Intrinsic Functional Connectivity MRI}}},
  author = {Schaefer, Alexander and Kong, Ru and Gordon, Evan M and Laumann, Timothy O and Zuo, Xi-Nian and Holmes, Avram J and Eickhoff, Simon B and Yeo, B T Thomas},
  year = 2018,
  month = sep,
  journal = {Cerebral Cortex},
  volume = {28},
  number = {9},
  pages = {3095--3114},
  issn = {1047-3211},
  doi = {10.1093/cercor/bhx179},
  urldate = {2026-06-26}
}

@article{sellergrenMedGemmaTechnicalReport2025a,
  title = {{{MedGemma Technical Report}}},
  author = {Sellergren, Andrew and Kazemzadeh, Sahar and Jaroensri, Tiam and Kiraly, Atilla and Traverse, Madeleine and Kohlberger, Timo and Xu, Shawn and Jamil, Fayaz and Hughes, C{\'i}an and Lau, Charles and Chen, Justin and Mahvar, Fereshteh and Yatziv, Liron and Chen, Tiffany and Sterling, Bram and Baby, Stefanie Anna and Baby, Susanna Maria and Lai, Jeremy and Schmidgall, Samuel and Yang, Lu and Chen, Kejia and Bjornsson, Per and Reddy, Shashir and Brush, Ryan and Philbrick, Kenneth and Asiedu, Mercy and Mezerreg, Ines and Hu, Howard and Yang, Howard and Tiwari, Richa and Jansen, Sunny and Singh, Preeti and Liu, Yun and Azizi, Shekoofeh and Kamath, Aishwarya and Ferret, Johan and Pathak, Shreya and Vieillard, Nino and Merhej, Ramona and Perrin, Sarah and Matejovicova, Tatiana and Ram{\'e}, Alexandre and Riviere, Morgane and Rouillard, Louis and Mesnard, Thomas and Cideron, Geoffrey and Grill, Jean-bastien and Ramos, Sabela and Yvinec, Edouard and Casbon, Michelle and Buchatskaya, Elena and Alayrac, Jean-Baptiste and Lepikhin, Dmitry and Feinberg, Vlad and Borgeaud, Sebastian and Andreev, Alek and Hardin, Cassidy and Dadashi, Robert and Hussenot, L{\'e}onard and Joulin, Armand and Bachem, Olivier and Matias, Yossi and Chou, Katherine and Hassidim, Avinatan and Goel, Kavi and Farabet, Clement and Barral, Joelle and Warkentin, Tris and Shlens, Jonathon and Fleet, David and Cotruta, Victor and Sanseviero, Omar and Martins, Gus and Kirk, Phoebe and Rao, Anand and Shetty, Shravya and Steiner, David F. and Kirmizibayrak, Can and Pilgrim, Rory and Golden, Daniel and Yang, Lin},
  year = 2025,
  publisher = {arXiv},
  doi = {10.48550/ARXIV.2507.05201},
  urldate = {2026-06-05},
  copyright = {Creative Commons Attribution 4.0 International},
  journal = {arXiv preprint arXiv:2507.05201}
}

@article{shiGeneralistVisionFoundation2023,
  title = {Generalist {{Vision Foundation Models}} for {{Medical Imaging}}: {{A Case Study}} of {{Segment Anything Model}} on {{Zero-Shot Medical Segmentation}}},
  shorttitle = {Generalist {{Vision Foundation Models}} for {{Medical Imaging}}},
  author = {Shi, Peilun and Qiu, Jianing and Abaxi, Sai Mu Dalike and Wei, Hao and Lo, Frank P.-W. and Yuan, Wu},
  year = 2023,
  month = jan,
  journal = {Diagnostics},
  volume = {13},
  number = {11},
  pages = {1947},
  publisher = {Multidisciplinary Digital Publishing Institute},
  issn = {2075-4418},
  doi = {10.3390/diagnostics13111947},
  urldate = {2026-06-24},
  copyright = {http://creativecommons.org/licenses/by/3.0/},
  langid = {english}
}

@article{simeoniDINOv32025,
  title = {{{DINOv3}}},
  author = {Sim{\'e}oni, Oriane and Vo, Huy V. and Seitzer, Maximilian and Baldassarre, Federico and Oquab, Maxime and Jose, Cijo and Khalidov, Vasil and Szafraniec, Marc and Yi, Seungeun and Ramamonjisoa, Micha{\"e}l and Massa, Francisco and Haziza, Daniel and Wehrstedt, Luca and Wang, Jianyuan and Darcet, Timoth{\'e}e and Moutakanni, Th{\'e}o and Sentana, Leonel and Roberts, Claire and Vedaldi, Andrea and Tolan, Jamie and Brandt, John and Couprie, Camille and Mairal, Julien and J{\'e}gou, Herv{\'e} and Labatut, Patrick and Bojanowski, Piotr},
  year = 2025,
  journal = {arXiv preprint arXiv:2508.10104},
  eprint = {2508.10104},
  publisher = {arXiv},
  doi = {10.48550/ARXIV.2508.10104},
  urldate = {2026-06-03},
  archiveprefix = {arXiv},
  copyright = {arXiv.org perpetual, non-exclusive license}
}

@article{swatiContentBasedBrainTumor2019,
  title = {Content-{{Based Brain Tumor Retrieval}} for {{MR Images Using Transfer Learning}}},
  author = {Swati, Zar Nawab Khan and Zhao, Qinghua and Kabir, Muhammad and Ali, Farman and Ali, Zakir and Ahmed, Saeed and Lu, Jianfeng},
  year = 2019,
  journal = {IEEE Access},
  volume = {7},
  pages = {17809--17822},
  issn = {2169-3536},
  doi = {10.1109/ACCESS.2019.2892455},
  urldate = {2026-03-24}
}

@article{takGeneralizableFoundationModel2026,
  title = {A Generalizable Foundation Model for Analysis of Human Brain {{MRI}}},
  author = {Tak, Divyanshu and Garomsa, Biniam A. and Zapaishchykova, Anna and Chaunzwa, Tafadzwa L. and Climent Pardo, Juan Carlos and Ye, Zezhong and Zielke, John and Ravipati, Yashwanth and Pai, Suraj and Vajapeyam, Sri and Mahootiha, Maryam and Parker, Mitchell and Pike, Luke R. G. and Smith, Ceilidh and Familiar, Ariana M. and Liu, Kevin X. and Prabhu, Sanjay and Arnaout, Omar and Bandopadhayay, Pratiti and Nabavizadeh, Ali and Mueller, Sabine and Aerts, Hugo JWL and Huang, Raymond Y. and Poussaint, Tina Y. and Kann, Benjamin H.},
  year = 2026,
  month = apr,
  journal = {Nature Neuroscience},
  volume = {29},
  number = {4},
  pages = {945--956},
  publisher = {Nature Publishing Group},
  issn = {1546-1726},
  doi = {10.1038/s41593-026-02202-6},
  urldate = {2026-05-21},
  copyright = {2026 The Author(s)},
  langid = {english}
}

@article{vandervoortErasmusGliomaDatabase2021,
  title = {The {{Erasmus Glioma Database}} ({{EGD}}): {{Structural MRI}} Scans, {{WHO}} 2016 Subtypes, and Segmentations of 774 Patients with Glioma},
  shorttitle = {The {{Erasmus Glioma Database}} ({{EGD}})},
  author = {{van der Voort}, Sebastian R. and Incekara, Fatih and Wijnenga, Maarten M.J. and Kapsas, Georgios and Gahrmann, Renske and Schouten, Joost W. and Dubbink, Hendrikus J. and Vincent, Arnaud J.P.E. and {van den Bent}, Martin J. and French, Pim J. and Klein, Stefan and Smits, Marion},
  year = 2021,
  month = jun,
  journal = {Data in Brief},
  volume = {37},
  pages = {107191},
  issn = {2352-3409},
  doi = {10.1016/j.dib.2021.107191},
  urldate = {2026-02-25},
  pmcid = {PMC8203723},
  pmid = {34159239}
}

@inproceedings{wanDeepLearningContentBased2014,
  title = {Deep {{Learning}} for {{Content-Based Image Retrieval}}: {{A Comprehensive Study}}},
  shorttitle = {Deep {{Learning}} for {{Content-Based Image Retrieval}}},
  booktitle = {{{ACM MM}}},
  author = {Wan, Ji and Wang, Dayong and Hoi, Steven Chu Hong and Wu, Pengcheng and Zhu, Jianke and Zhang, Yongdong and Li, Jintao},
  year = 2014,
  month = nov,
  series = {{{MM}} '14},
  pages = {157--166},
  publisher = {Association for Computing Machinery},
  address = {New York, NY, USA},
  doi = {10.1145/2647868.2654948},
  urldate = {2026-06-05},
  isbn = {978-1-4503-3063-3}
}

@inproceedings{weiSemanticallyAwareRelevanceMeasure2026,
  title = {A {{Semantically-Aware Relevance Measure}} for {{Content-Based Medical Image Retrieval Evaluation}}},
  booktitle = {{{ICIAP}}},
  author = {Wei, Xiaoyang and Kurtz, Camille and Cloppet, Florence},
  editor = {Rodol{\`a}, Emanuele and Galasso, Fabio and Masi, Iacopo},
  year = 2026,
  pages = {351--363},
  publisher = {Springer Nature Switzerland},
  address = {Cham},
  doi = {10.1007/978-3-032-10192-1_29},
  isbn = {978-3-032-10192-1},
  langid = {english}
}

@article{xuGeneralizable3DFramework2025,
  title = {A Generalizable {{3D}} Framework and Model for Self-Supervised Learning in Medical Imaging},
  author = {Xu, Tony and Hosseini, Sepehr and Anderson, Chris and Rinaldi, Anthony and Krishnan, Rahul G. and Martel, Anne L. and Goubran, Maged},
  year = 2025,
  month = nov,
  journal = {npj Digital Medicine},
  volume = {8},
  number = {1},
  pages = {639},
  publisher = {Nature Publishing Group},
  issn = {2398-6352},
  doi = {10.1038/s41746-025-02035-w},
  urldate = {2026-06-03},
  copyright = {2025 The Author(s)},
  langid = {english}
}

@article{zanelloAutomatedNeurosurgicalStereotactic2021,
  title = {Automated Neurosurgical Stereotactic Planning for Intraoperative Use: A Comprehensive Review of the Literature and Perspectives},
  shorttitle = {Automated Neurosurgical Stereotactic Planning for Intraoperative Use},
  author = {Zanello, Marc and Carron, Romain and Peeters, Sophie and Gori, Pietro and Roux, Alexandre and Bloch, Isabelle and Oppenheim, Catherine and Pallud, Johan},
  year = 2021,
  month = apr,
  journal = {Neurosurgical Review},
  volume = {44},
  number = {2},
  pages = {867--888},
  issn = {0344-5607, 1437-2320},
  doi = {10.1007/s10143-020-01315-1},
  urldate = {2026-10-30},
  langid = {english}
}

@inproceedings{zengMissingMaskingArbitrary2024,
  title = {Missing as {{Masking}}: {{Arbitrary Cross-Modal Feature Reconstruction}} for {{Incomplete Multimodal Brain Tumor Segmentation}}},
  shorttitle = {Missing as {{Masking}}},
  booktitle = {{{MICCAI}}},
  author = {Zeng, Zhilin and Peng, Zelin and Yang, Xiaokang and Shen, Wei},
  editor = {Linguraru, Marius George and Dou, Qi and Feragen, Aasa and Giannarou, Stamatia and Glocker, Ben and Lekadir, Karim and Schnabel, Julia A.},
  year = 2024,
  volume = {15008},
  pages = {424--433},
  publisher = {Springer Nature Switzerland},
  address = {Cham},
  doi = {10.1007/978-3-031-72111-3_40},
  urldate = {2026-07-13},
  isbn = {978-3-031-72110-6 978-3-031-72111-3},
  langid = {english}
}

@article{zhangBiomedCLIPMultimodalBiomedical2023,
  title = {{{BiomedCLIP}}: A Multimodal Biomedical Foundation Model Pretrained from Fifteen Million Scientific Image-Text Pairs},
  shorttitle = {{{BiomedCLIP}}},
  author = {Zhang, Sheng and Xu, Yanbo and Usuyama, Naoto and Xu, Hanwen and Bagga, Jaspreet and Tinn, Robert and Preston, Sam and Rao, Rajesh and Wei, Mu and Valluri, Naveen and Wong, Cliff and Tupini, Andrea and Wang, Yu and Mazzola, Matt and Shukla, Swadheen and Liden, Lars and Gao, Jianfeng and Crabtree, Angela and Piening, Brian and Bifulco, Carlo and Lungren, Matthew P. and Naumann, Tristan and Wang, Sheng and Poon, Hoifung},
  year = 2023,
  journal = {arXiv preprint arXiv:2303.00915},
  eprint = {2303.00915},
  publisher = {arXiv},
  doi = {10.48550/ARXIV.2303.00915},
  urldate = {2026-06-03},
  archiveprefix = {arXiv},
  copyright = {arXiv.org perpetual, non-exclusive license}
}

@inproceedings{zhangRadIRScalableFramework2026,
  title = {{{RadIR}}: {{A Scalable Framework}} for~{{Multi}}-Grained {{Medical Image Retrieval}} via~{{Radiology Report Mining}}},
  shorttitle = {{{RadIR}}},
  booktitle = {{{MICCAI}}},
  author = {Zhang, Tengfei and Zhao, Ziheng and Wu, Chaoyi and Zhou, Xiao and Zhang, Ya and Wang, Yanfeng and Xie, Weidi},
  editor = {Gee, James C. and Alexander, Daniel C. and Hong, Jaesung and Iglesias, Juan Eugenio and Sudre, Carole H. and Venkataraman, Archana and Golland, Polina and Kim, Jong Hyo and Park, Jinah},
  year = 2026,
  pages = {508--518},
  publisher = {Springer Nature Switzerland},
  address = {Cham},
  doi = {10.1007/978-3-032-04971-1_48},
  isbn = {978-3-032-04971-1},
  langid = {english}
}

@inproceedings{zhangWhatMakesGood2023,
  title = {What {{Makes Good Examples}} for {{Visual In-Context Learning}}?},
  booktitle = {{{NeurIPS}}},
  author = {Zhang, Yuanhan and Zhou, Kaiyang and Liu, Ziwei},
  year = 2023,
  month = dec,
  volume = {36},
  pages = {17773--17794},
  urldate = {2026-04-24},
  langid = {english}
}

@misc{zotero-item-548,
  title = {{{IXI}} Dataset},
  author = {{Brain Development}},
  year = 2019,
  journal = {Brain Development},
  publisher = {Brain-Development},
  howpublished = {https://brain-development.org/ixi-dataset/}
}
}

\newpage 
\twocolumn[
  \begin{center}
    {\Large\bfseries Adapting Foundation Models for Lesion-Aware Retrieval
    in 3D Neuroimaging\par}
    \vspace{1ex}
    {\Large\normalfont Supplementary Material\par}
  \end{center}
  \vspace{2ex}
]


\appendix
\setcounter{section}{0}
\setcounter{figure}{0}
\setcounter{table}{0}

\renewcommand{\floatpagefraction}{0.99}
\renewcommand{\textfraction}{0.0}
\renewcommand{\topfraction}{0.99}

\renewcommand{\thesection}{\Alph{section}}
\renewcommand{\thefigure}{S\arabic{figure}}
\renewcommand{\thetable}{S\arabic{table}}

    

\section{Implementation details}
\label{sec:supp_implementation_details}
\vspace{0.5em} \noindent \textbf{Dataset pre-processing}
To reduce the domain shift between the fine-tuning and the retrieval datasets, we employ the same data pre-processing for all cited datasets. This pipeline consists of skull-stripping using HD-BET \cite{isenseeAutomatedBrainExtraction2019} algorithm, and rigid registration to SRI24 template using ANTsPy library.

\vspace{0.5em} \noindent \textbf{2D backbone adaptation and optimization}
Data augmentation for all 2D foundation models is implemented via the MONAI library. The augmentation pipeline consists of random affine transformations (incorporating rotation, scaling, and translation), random gamma contrast, Gaussian noise and Gaussian blur, with each transform applied independently with a probability of $p = 0.5$. Before forwarding images to the model, we apply the base model specific pre-processing to avoid further domain shifting.

Parameter-efficient fine-tuning (PEFT) is executed using Low-Rank Adaptation (LoRA) via the HuggingFace \texttt{peft} library, alongside a custom implementation of deep Visual Prompt Tuning (VPT). 

For the LoRA configuration, low-rank adapter modules are integrated into the query, key, and value projection matrices ($W_q, W_k, W_v$) of every self-attention layer. We perform a systematic grid search over the adapter rank $r \in \{ 2^i, i=3...7 \}$ using a fixed learning rate of $1 \times 10^{-4}$, keeping the top-performing configuration determined on the classification test set for downstream CBIR evaluation. We optimize these configurations using AdamW optimizer with default beta parameters (0.9, 0.999).

Due to the inherent optimization instability of deep VPT, we perform hyperparameter sweep, spanning a learning rate interval from $3 \times 10^{-5}$ to $3 \times 10^{-2}$ alongside a prompt token length grid of $N_{\text{prompt}} \in \{ 2^i, i=0...5 \}$. We use the SGD optimizer to learn parameters with a momentum of $m=0.9$.

All 2D architectures are optimized with a cosine annealing learning rate scheduler. The training is conducted for a maximum of 100 epochs with an invariant effective batch size of 256, regulated by an early stopping criterion monitored on the validation loss. The proxy classification framework utilizes a two-layer Multi-Layer Perceptron (MLP) head with a hidden dimension of 512. To mitigate class distribution imbalances during proxy task optimization, a weighted random sampler is employed to enforce equal selection probabilities across distinct lesion classes, while explicitly scaling the relative sampling weight of healthy control frames by a factor of 2.

\vspace{0.5em} \noindent \textbf{3D backbone configurations}
For the native 3D baselines, the NeuroVFM backbone leverages its off-the-shelf pre-trained multi-pathology diagnostic heads. Specifically, the pre-existing glioma diagnostic head is repurposed directly as the attention module without parameter updates on our target evaluation dataset. 

Conversely, the 3Dino baseline is adapted using the same Classify-then-Aggregate (CTA) framework as NeuroVFM, but directly trained on our dataset. 
The backbone (e.g., 3D ViT) takes as input the whole volume partitioned into a bag of non-overlapping 3D patches (with patch dimensions determined by the backbone architecture), extracts patch tokens, and classifies them via the token-wise classification head (Fig.~2) to predict class logits for each instance. Logits are pooled by attention weights to obtain volume-level classification logits. Optimization is driven by a multi-class cross-entropy loss function computed on Softmax-normalized logits:
\begin{equation}
    L_{CE} = -\sum_{c=1}^C y_c \log(\hat{y}_c),
    \label{eq_CEloss}
\end{equation}
where $y_c$ and $\hat{y}_c$ indicate the label and the predicted probability of class $c$, respectively.

We employ data augmentations (random affine transformations and Gaussian noise) to improve robustness, and keep the base foundation model pre-processing to match the pre-training setup.

For this configuration, we evaluated candidate learning rates ranging from $1 \times 10^{-2}$ to $3 \times 10^{-4}$, selecting the best-performing one on the validation set. Optimization was conducted using the AdamW optimizer with default momentum terms (0.9, 0.999). We employed a cosine annealing schedule that decayed the learning rate to a minimum of $10\%$ of its initial value. Training is conducted for a maximum of 70 epochs with an invariant effective batch size of 256. We did not use any balancing strategy to handle class imbalance due to the near-perfect score achieved by the model ($\approx 97\%$ balanced accuracy).

\vspace{0.5em} \noindent \textbf{Hardware and computing environment}
All models are trained and evaluated using several GPUs, including NVIDIA V100 (32GB), A100 (40GB), and A100 (80GB) GPUs. We adapt the batch size according to the GPU VRAM, while employing gradient accumulation to maintain an invariant effective batch size of 256 across all experiments. All experiments were conducted using PyTorch library.

\vspace{0.5em} \noindent \textbf{Vector search implementation}
We leverage FAISS library~\cite{douzeFaissLibrary2026} to perform efficient vector search. Due to the limited size of retrieval set, we use the Flat Index approach, with the cosine similarity metric, that directly computes distances between all vectors in the database.

\section{Dataset Governance and Reproducibility}
\label{sec:supp_governance}

Table~\ref{tab:dataset_governance} details the licensing models and access protocols for all cohorts integrated into this benchmark. To comply with the Data Use Agreements (DUAs) of controlled-access repositories (e.g., EGD and BraTS releases) while maintaining reproducibility, we do not directly re-host raw patient volumes, but instead, upon acceptance, we will publicly release our full training, fine-tuning, and evaluation codebases, automated preprocessing and mask-extraction pipelines, and the exact 5-fold cross-validation subject split index files.

\begin{table}[t!]
    \centering
    \resizebox{\linewidth}{!}{%
    \begin{tabular}{l l l}
        \toprule
        \textbf{Dataset} & \textbf{Access Requirements} & \textbf{License / Usage Terms} \\
        \midrule
        \textbf{ATLAS 2.0} 
        & Registration required (Grand Challenge) 
        & ATLAS Terms of Use (redistribution restricted) \\

        \textbf{IXI} 
        & Open access (direct download) 
        & CC BY-SA 3.0 \\

        \textbf{BraTS} 
        & Synapse registration \& DUA 
        & BraTS-specific terms/DUA (redistribution restricted) \\

        \textbf{EGD} 
        & Access request \& signed DUA 
        & Health-RI DUA (redistribution restricted) \\

        \textbf{ISLES '22} 
        & Registration required 
        & CC BY-SA 4.0 \\

        \bottomrule
    \end{tabular}
}%
    \caption{Dataset access requirements and formal licensing models across evaluated cohorts.}
    \label{tab:dataset_governance}
\end{table}

\section{Robustness to Segmentation Noise}
\label{sec:supp_segmentation_noise}

To assess the sensitivity of our evaluation metrics to boundary noise and segmentation inaccuracies, we conducted a perturbation experiment on the EGD cohort. Reference segmentation masks were algorithmically perturbed via morphological dilation and erosion, contour noise, small random 3D rotations and translations, to generate noisy candidate masks with an average Dice coefficient of $83.1\% \pm 14.8\%$ relative to the ground truth, reflecting typical automated segmentation error margins. We then evaluate the same methods on the same benchmark with corrupted measures in Figure~\ref{fig:perturbed_masks_egd}.

\begin{figure}[htbp]
    \centering
    \includegraphics[width=\linewidth]{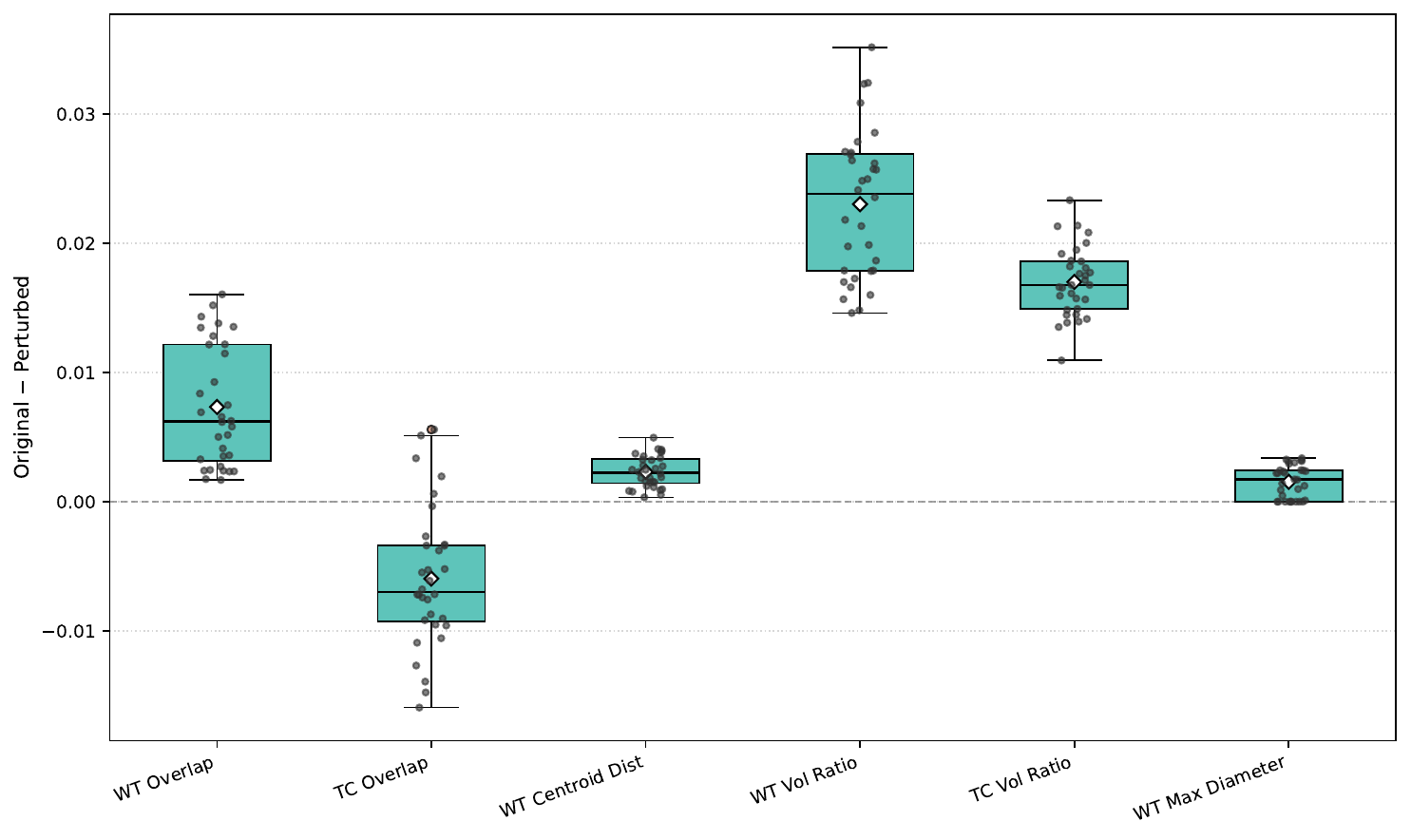}
    \caption{Distribution of metric score differences ($\text{Original} - \text{Perturbed}$) across all evaluated models on EGD under simulated segmentation noise.}
    \label{fig:boxplot_metric_delta}
\end{figure}

\begin{figure*}[htbp]
    \centering
    \includegraphics[width=0.90\textwidth]{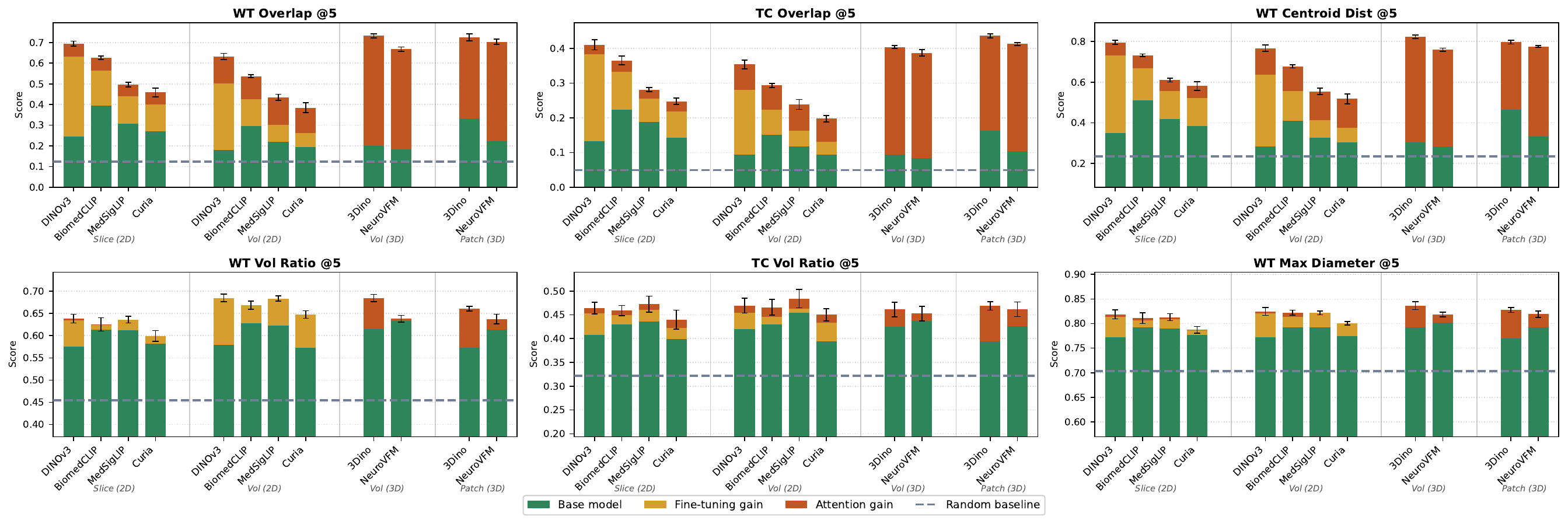}
    \caption{Benchmark performance on EGD dataset under simulated segmentation noise. Relative rankings and gains remain stable despite perturbation of the segmentation masks.}
    \label{fig:perturbed_masks_egd}
\end{figure*}

As shown in Figure~\ref{fig:boxplot_metric_delta} and \ref{fig:perturbed_masks_egd}, while absolute metric values experience slight degradation under perturbed conditions, up to $2.3\%$ average error for WT Volume ratio metric, the relative ranking across model backbones (2D slice, 2D volume, 3D volume, and 3D patch) and aggregation strategies remains strictly preserved. Crucially, the attention mechanism consistently yields substantial gains over base and fine-tuned baselines on all metrics. This empirical stability confirms that our rank-based retrieval benchmark reliably evaluates anatomical and pathological alignment despite real-world segmentation noise.

\section{Extended baseline comparison}
\label{sec:supp_baselines}

\subsection{Retrieval method}
\label{sec:supp_baselines_retrieval_methods}

We benchmark our attention-driven aggregation method against multiple established literature baselines in Table~\ref{tab:xp_baselines_full} for both slice- and volume-based retrieval paradigms. Within the slice-based framework, we contrast our attention weighting approach against the Gaussian weighting scheme proposed in~\cite{jushMedicalImageRetrieval2024}, which prioritizes central slices under the spatial heuristic that they are most likely to intersect the primary pathology. We further compare our methods against the pure rank-weighting mechanism \revision{(\textit{sim-score})} introduced in~\cite{abachaBenchmarksMethods3D2026}, which optimizes aggregation strictly via similarity ranking while completely omitting positional constraints. For volume-based configurations with 2D encoders, we evaluate our performance against standard non-parametric average and median pooling operators from~\cite{abachaBenchmarksMethods3D2026}.

\revision{To benchmark against established late-interaction retrieval mechanisms, we also implemented C-MIR~\cite{khunjushContentBased3DImage2026}, which adapts the ColBERT late-interaction paradigm~\cite{khattabColBERTEfficientEffective2020} to volumetric imaging. Analogous to treating words as tokens within a document, C-MIR treats 2D slices as visual tokens and the whole volume as a document. We further generalize this formulation to 3D architectures by treating 3D sub-volume patches as tokens. Under this framework, the volume-to-volume similarity is computed via a MaxSim operator, aggregating the maximal cosine similarity of each query instance across all candidate instances into an overall volume-level score.}

For both slice- and volume-based configurations, our attention module consistently outperforms established retrieval baselines on position-related metrics (e.g., \textit{overlap} and \textit{distance between centroids}) and Tumor Core (TC)-related metrics. This confirms that learned lesion-focused instance weights provide a significantly more robust mechanism than static positional heuristics \revision{or unweighted spatial averaging}. By acting as a dynamic spatial selector, our attention mechanism successfully isolates localized pathological features before they can be diluted during aggregation. 

\revision{Furthermore, our adapted slice- and volume-based retrieval pipelines consistently outperform C-MIR on most metrics and backbones, with our slice-based configuration winning on 5 to 6 of the 7 criteria across 2D models. While C-MIR achieves position-related retrieval comparable to our attention-pooled volume representations in 2D configurations, it trails significantly on scale-sensitive metrics. Crucially, when extended to 3D architectures, C-MIR comprehensively underperforms our attention-based retrieval methods on all evaluated categories. This indicates that while unweighted late interaction adequately captures coarse 2D co-localization, it translates poorly to volumetric sub-regions, demonstrating that attention-guided weighting is indispensable for preserving the true scale and morphological extent of focal lesions.}

Conversely, the performance across retrieval baselines and our adapted paradigms remains highly similar on the \textit{WT volume ratio} and \textit{grade P} and \textit{WT maximum diameter} metrics, despite our filtering mechanism. This trend highlights a foundational representational bottleneck, reflecting an inherent limitation of these vision backbones to extract such clinical information from slices.

\subsection{Hand-crafted features}
We also implemented a classical 3D SIFT-Rank baseline following the keypoint-based framework established in prior neuroimaging retrieval literature~\cite{chauvinNeuroimageSignatureSalient2020, puglisiDeepBrainPrintNovelContrastive2024}. Keypoints are extracted using multiscale 3D Difference-of-Gaussian (DoG) detectors at scales $\sigma \in \{1.0, 1.6, 2.56, 4.1\}$, retaining up to 2,000 points per modality. For each keypoint, a scale-normalized 3D gradient-orientation histogram descriptor is extracted across 8 orientation bins over a $16 \times 16 \times 16$ support neighborhood, yielding 64-dimensional descriptors subjected to a rank transform for intensity robustness. Descriptors from selected modalities are pooled into an unordered keypoint set per subject. Retrieval is performed using cosine-similarity FAISS nearest-neighbor indexing, with subject-level rankings determined by aggregating keypoint matches via distance- and DoG-response-weighted voting.

\begin{figure}[H]
    \centering
    \includegraphics[width=\linewidth]{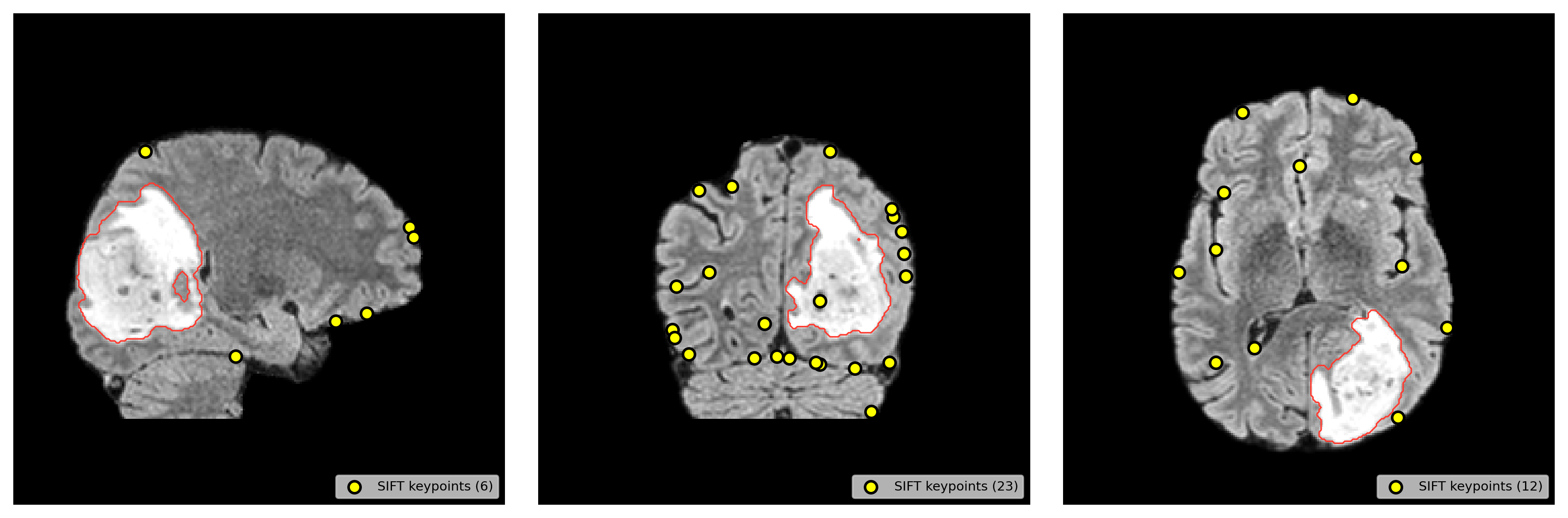}
    \caption{Visualisation of keypoints extracted using 3D SIFT-Rank method on a single patient. The figure shows sagittal, coronal and axial views of FLAIR modality.}
    \label{fig:sift3D_keypoints}
\end{figure}

\revision{As seen in Table \ref{tab:xp_baselines_full}}, in all evaluation regimes, foundation-model-based approaches globally and substantially outperform non-learned handcrafted features (3D SIFT-Rank) on every retrieval metric. 
This can be explained by the fact that 3D SIFT extracts keypoints based on local gradient extrema that naturally concentrate on anatomical structures (e.g. ventricles) rather than on the tumor region, as shown in \revision{Figure} \ref{fig:sift3D_keypoints}. Because normal anatomy keypoints vastly outnumbers tumor tissue keypoints, these non-pathological keypoints dominate the match score, obscuring core tumor features.
This substantial performance gap demonstrates that rich, deep visual representations are essential for capturing subtle pathological structures that local gradient-based keypoint descriptors fail to represent.

\begin{table*}[t]
    \centering
    \resizebox{0.96\linewidth}{!}{%
\begin{tabular}{lccccccccc}
\hline
Retrieval method & Model & Params & WT\_overlap@5 & WT\_vol\_ratio@5 & WT\_centroids\_dist@5 & WT\_max\_diam@5 & TC\_overlap@5 & TC\_vol\_ratio@5 & grade\_P@5 \\
\hline
Random & - & - & \cellcolor[HTML]{f87878}$12.4 \pm 0.9$ & \cellcolor[HTML]{f87878}$45.9 \pm 1.6$ & \cellcolor[HTML]{f87878}$23.4 \pm 1.4$ & \cellcolor[HTML]{f87878}$70.4 \pm 0.7$ & \cellcolor[HTML]{f87878}$4.5 \pm 0.9$ & \cellcolor[HTML]{f87878}$32.6 \pm 1.0$ & \cellcolor[HTML]{f87878}$53.3 \pm 2.1$ \\
\hline
Keypoint & 3D Sift-Rank  & - & \cellcolor[HTML]{f9a384}$21.9 \pm 1.2$ & \cellcolor[HTML]{fad290}$54.6 \pm 0.9$ & \cellcolor[HTML]{f9a985}$33.8 \pm 0.8$ & \cellcolor[HTML]{fadf94}$75.2 \pm 0.5$ & \cellcolor[HTML]{f99981}$9.1 \pm 0.9$ & \cellcolor[HTML]{fabd8b}$37.3 \pm 1.4$ & \cellcolor[HTML]{fac98e}$56.4 \pm 2.5$ \\
\hline
\multirow{12}{*}{Slice-based} & \multirow{3}{*}{BiomedCLIP} & gaussian weighting & \cellcolor[HTML]{91ed79}$57.2 \pm 0.6$ & \cellcolor[HTML]{97ee7b}$65.5 \pm 1.1$ & \cellcolor[HTML]{8eed78}$67.1 \pm 0.7$ & \cellcolor[HTML]{6be86c}$81.1 \pm 0.9$ & \cellcolor[HTML]{8bed76}$33.2 \pm 1.4$ & \cellcolor[HTML]{8bed76}$46.8 \pm 1.3$ & \cellcolor[HTML]{77ea70}$61.7 \pm 2.9$ \\
 &  & sim-score & \cellcolor[HTML]{8eed78}$57.6 \pm 0.8$ & \cellcolor[HTML]{9cef7c}$65.1 \pm 0.9$ & \cellcolor[HTML]{8eed78}$67.2 \pm 0.7$ & \cellcolor[HTML]{6ce86c}$81.0 \pm 0.8$ & \cellcolor[HTML]{8eed78}$32.9 \pm 1.4$ & \cellcolor[HTML]{93ee79}$46.4 \pm 1.4$ & \cellcolor[HTML]{71e96e}$61.8 \pm 3.3$ \\
 &  & sim-score + attn weighting & \cellcolor[HTML]{63e769}$64.1 \pm 1.0$ & \cellcolor[HTML]{9cef7c}$65.1 \pm 1.1$ & \cellcolor[HTML]{61e668}$73.7 \pm 0.5$ & \cellcolor[HTML]{5ee667}$81.4 \pm 1.0$ & \cellcolor[HTML]{67e76b}$36.5 \pm 1.2$ & \cellcolor[HTML]{7feb72}$47.4 \pm 1.5$ & \cellcolor[HTML]{7dea72}$61.5 \pm 2.7$ \\
\cline{2-10}
& \multirow{3}{*}{Curia} & gaussian weighting & \cellcolor[HTML]{fbf99b}$40.8 \pm 1.3$ & \cellcolor[HTML]{d1f78e}$61.7 \pm 1.1$ & \cellcolor[HTML]{f7fc9b}$52.3 \pm 1.1$ & \cellcolor[HTML]{adf282}$79.0 \pm 0.5$ & \cellcolor[HTML]{fbf299}$21.3 \pm 0.8$ & \cellcolor[HTML]{bcf487}$44.5 \pm 2.3$ & \cellcolor[HTML]{6be86c}$62.0 \pm 2.9$ \\
 &  & sim-score & \cellcolor[HTML]{fbf89b}$40.5 \pm 1.2$ & \cellcolor[HTML]{d5f78f}$61.4 \pm 0.7$ & \cellcolor[HTML]{f6fc9a}$52.3 \pm 1.0$ & \cellcolor[HTML]{b2f283}$78.8 \pm 0.4$ & \cellcolor[HTML]{fbef98}$20.9 \pm 1.0$ & \cellcolor[HTML]{c9f68b}$44.0 \pm 2.1$ & \cellcolor[HTML]{67e76b}$62.1 \pm 2.4$ \\
 &  & sim-score + attn weighting & \cellcolor[HTML]{daf891}$46.5 \pm 2.0$ & \cellcolor[HTML]{dbf891}$61.0 \pm 1.1$ & \cellcolor[HTML]{ccf68c}$58.3 \pm 1.9$ & \cellcolor[HTML]{b0f283}$78.9 \pm 0.6$ & \cellcolor[HTML]{ecfb97}$24.3 \pm 0.8$ & \cellcolor[HTML]{9eef7d}$46.0 \pm 2.3$ & \cellcolor[HTML]{3fe15d}$63.1 \pm 3.5$ \\
\cline{2-10}
& \multirow{3}{*}{DINOv3} & gaussian weighting & \cellcolor[HTML]{64e76a}$63.9 \pm 0.9$ & \cellcolor[HTML]{86ec75}$66.6 \pm 1.0$ & \cellcolor[HTML]{66e76a}$72.9 \pm 0.6$ & \cellcolor[HTML]{50e463}$81.8 \pm 0.8$ & \cellcolor[HTML]{56e565}$38.1 \pm 1.0$ & \cellcolor[HTML]{7feb72}$47.4 \pm 1.4$ & \cellcolor[HTML]{3fe15d}$63.1 \pm 1.9$ \\
 &  & sim-score & \cellcolor[HTML]{60e668}$64.4 \pm 1.4$ & \cellcolor[HTML]{8ded77}$66.1 \pm 1.1$ & \cellcolor[HTML]{61e668}$73.5 \pm 0.8$ & \cellcolor[HTML]{56e565}$81.7 \pm 0.9$ & \cellcolor[HTML]{56e565}$38.0 \pm 1.5$ & \cellcolor[HTML]{88ec75}$46.9 \pm 1.5$ & \cellcolor[HTML]{42e25e}$63.0 \pm 2.1$ \\
 &  & sim-score + attn weighting & \cellcolor[HTML]{36e05a}$70.8 \pm 1.5$ & \cellcolor[HTML]{88ec75}$66.5 \pm 0.7$ & \cellcolor[HTML]{36e05a}$79.9 \pm 0.9$ & \cellcolor[HTML]{44e25f}$82.2 \pm 0.8$ & \cellcolor[HTML]{36e05a}$41.1 \pm 1.7$ & \cellcolor[HTML]{72e96e}$47.9 \pm 1.4$ & \cellcolor[HTML]{5ae566}$62.4 \pm 2.1$ \\
\cline{2-10}
& \multirow{3}{*}{MedSigLIP} & gaussian weighting & \cellcolor[HTML]{e5fa94}$44.9 \pm 1.6$ & \cellcolor[HTML]{86ec75}$66.5 \pm 1.0$ & \cellcolor[HTML]{e0f993}$55.5 \pm 1.0$ & \cellcolor[HTML]{60e668}$81.4 \pm 0.6$ & \cellcolor[HTML]{e5fa94}$24.9 \pm 0.7$ & \cellcolor[HTML]{6fe86d}$48.1 \pm 2.3$ & \cellcolor[HTML]{63e769}$62.2 \pm 1.4$ \\
 &  & sim-score & \cellcolor[HTML]{e5fa94}$44.8 \pm 1.8$ & \cellcolor[HTML]{8eed78}$66.0 \pm 0.7$ & \cellcolor[HTML]{def992}$55.7 \pm 1.1$ & \cellcolor[HTML]{66e76a}$81.2 \pm 0.3$ & \cellcolor[HTML]{e5fa94}$24.9 \pm 1.0$ & \cellcolor[HTML]{75e96f}$47.8 \pm 2.2$ & \cellcolor[HTML]{4ce361}$62.8 \pm 1.6$ \\
 &  & sim-score + attn weighting & \cellcolor[HTML]{c0f488}$50.4 \pm 1.3$ & \cellcolor[HTML]{97ee7b}$65.4 \pm 0.9$ & \cellcolor[HTML]{b8f385}$61.3 \pm 0.8$ & \cellcolor[HTML]{5be566}$81.5 \pm 0.7$ & \cellcolor[HTML]{c4f58a}$27.9 \pm 0.6$ & \cellcolor[HTML]{5ae566}$49.0 \pm 2.1$ & \cellcolor[HTML]{58e565}$62.5 \pm 0.9$ \\
\hline
 \multirow{12}{*}{Volume-based} & \multirow{3}{*}{BiomedCLIP} & avg. pooling & \cellcolor[HTML]{effb98}$43.4 \pm 0.9$ & \cellcolor[HTML]{50e463}$70.1 \pm 1.2$ & \cellcolor[HTML]{ddf992}$55.9 \pm 1.0$ & \cellcolor[HTML]{56e565}$81.6 \pm 0.6$ & \cellcolor[HTML]{fbf79a}$22.0 \pm 1.2$ & \cellcolor[HTML]{8ded77}$46.7 \pm 2.2$ & \cellcolor[HTML]{96ee7a}$60.9 \pm 1.5$ \\
 &  & median pooling & \cellcolor[HTML]{e8fa96}$44.5 \pm 0.8$ & \cellcolor[HTML]{50e463}$70.1 \pm 0.8$ & \cellcolor[HTML]{d7f890}$56.9 \pm 0.8$ & \cellcolor[HTML]{56e565}$81.6 \pm 0.4$ & \cellcolor[HTML]{f9fd9b}$23.1 \pm 1.1$ & \cellcolor[HTML]{94ee7a}$46.4 \pm 2.0$ & \cellcolor[HTML]{93ee79}$61.0 \pm 1.6$ \\
 &  & attn pooling & \cellcolor[HTML]{a1f07e}$54.9 \pm 0.5$ & \cellcolor[HTML]{53e464}$69.9 \pm 0.8$ & \cellcolor[HTML]{88ec75}$68.1 \pm 0.7$ & \cellcolor[HTML]{3be15c}$82.5 \pm 0.5$ & \cellcolor[HTML]{bbf487}$28.8 \pm 0.7$ & \cellcolor[HTML]{64e76a}$48.6 \pm 2.1$ & \cellcolor[HTML]{71e96e}$61.8 \pm 1.9$ \\
\cline{2-10}
& \multirow{3}{*}{Curia} & avg. pooling & \cellcolor[HTML]{f9b889}$26.4 \pm 0.6$ & \cellcolor[HTML]{7cea71}$67.3 \pm 0.9$ & \cellcolor[HTML]{fabb8a}$37.7 \pm 0.6$ & \cellcolor[HTML]{85ec74}$80.2 \pm 0.3$ & \cellcolor[HTML]{f9ae87}$12.1 \pm 0.2$ & \cellcolor[HTML]{aff282}$45.2 \pm 1.0$ & \cellcolor[HTML]{a2f07e}$60.6 \pm 2.6$ \\
 &  & median pooling & \cellcolor[HTML]{f9b789}$26.1 \pm 1.5$ & \cellcolor[HTML]{96ee7a}$65.6 \pm 0.5$ & \cellcolor[HTML]{f9ba8a}$37.4 \pm 1.2$ & \cellcolor[HTML]{99ef7b}$79.6 \pm 0.3$ & \cellcolor[HTML]{f9ac86}$11.8 \pm 1.0$ & \cellcolor[HTML]{e0f993}$42.9 \pm 1.6$ & \cellcolor[HTML]{a2f07e}$60.6 \pm 2.1$ \\
 &  & attn pooling & \cellcolor[HTML]{fbf199}$39.0 \pm 2.6$ & \cellcolor[HTML]{bef488}$62.9 \pm 1.1$ & \cellcolor[HTML]{f9fd9b}$51.9 \pm 2.5$ & \cellcolor[HTML]{9aef7c}$79.5 \pm 0.7$ & \cellcolor[HTML]{fae094}$18.9 \pm 0.8$ & \cellcolor[HTML]{85ec74}$47.1 \pm 1.5$ & \cellcolor[HTML]{7feb72}$61.5 \pm 2.5$ \\
\cline{2-10}
& \multirow{3}{*}{DINOv3} & avg. pooling & \cellcolor[HTML]{bbf487}$51.1 \pm 0.8$ & \cellcolor[HTML]{3be15c}$71.6 \pm 1.2$ & \cellcolor[HTML]{a5f07f}$63.8 \pm 0.5$ & \cellcolor[HTML]{44e25f}$82.2 \pm 0.6$ & \cellcolor[HTML]{caf68c}$27.3 \pm 1.3$ & \cellcolor[HTML]{83eb74}$47.2 \pm 1.9$ & \cellcolor[HTML]{47e360}$62.9 \pm 1.8$ \\
 &  & median pooling & \cellcolor[HTML]{b8f385}$51.6 \pm 0.6$ & \cellcolor[HTML]{38e05b}$71.7 \pm 0.5$ & \cellcolor[HTML]{a2f07e}$64.3 \pm 0.8$ & \cellcolor[HTML]{44e25f}$82.2 \pm 0.5$ & \cellcolor[HTML]{c6f58a}$27.8 \pm 1.5$ & \cellcolor[HTML]{96ee7a}$46.3 \pm 1.9$ & \cellcolor[HTML]{36e05a}$63.3 \pm 2.2$ \\
 &  & attn pooling & \cellcolor[HTML]{60e668}$64.6 \pm 1.8$ & \cellcolor[HTML]{5de667}$69.3 \pm 0.8$ & \cellcolor[HTML]{4ae361}$77.0 \pm 1.4$ & \cellcolor[HTML]{36e05a}$82.7 \pm 0.8$ & \cellcolor[HTML]{77ea70}$35.1 \pm 1.0$ & \cellcolor[HTML]{63e769}$48.6 \pm 1.8$ & \cellcolor[HTML]{39e05b}$63.2 \pm 1.1$ \\
\cline{2-10}
& \multirow{3}{*}{MedSigLIP} & avg. pooling & \cellcolor[HTML]{faca8e}$30.5 \pm 1.1$ & \cellcolor[HTML]{36e05a}$71.9 \pm 0.8$ & \cellcolor[HTML]{facb8f}$41.3 \pm 1.2$ & \cellcolor[HTML]{3fe15d}$82.4 \pm 0.3$ & \cellcolor[HTML]{fac38c}$14.9 \pm 0.8$ & \cellcolor[HTML]{67e76b}$48.4 \pm 1.9$ & \cellcolor[HTML]{a7f180}$60.4 \pm 2.1$ \\
 &  & median pooling & \cellcolor[HTML]{facf8f}$31.5 \pm 1.2$ & \cellcolor[HTML]{3be15c}$71.5 \pm 0.6$ & \cellcolor[HTML]{fad290}$42.5 \pm 1.4$ & \cellcolor[HTML]{3fe15d}$82.4 \pm 0.3$ & \cellcolor[HTML]{fac78d}$15.5 \pm 0.5$ & \cellcolor[HTML]{88ec75}$46.9 \pm 2.5$ & \cellcolor[HTML]{8eed78}$61.1 \pm 2.7$ \\
 &  & attn pooling & \cellcolor[HTML]{e9fa96}$44.1 \pm 1.7$ & \cellcolor[HTML]{67e76b}$68.6 \pm 1.0$ & \cellcolor[HTML]{def992}$55.6 \pm 1.6$ & \cellcolor[HTML]{3ee15d}$82.4 \pm 0.4$ & \cellcolor[HTML]{fbf99b}$22.3 \pm 0.7$ & \cellcolor[HTML]{36e05a}$50.7 \pm 2.0$ & \cellcolor[HTML]{53e464}$62.6 \pm 1.7$ \\
\hline
\multirow{6}{*}{C-MIR} & BiomedCLIP & - & \cellcolor[HTML]{99ef7b}$56.1 \pm 1.0$ & \cellcolor[HTML]{77ea70}$67.5 \pm 0.8$ & \cellcolor[HTML]{83eb74}$68.7 \pm 1.0$ & \cellcolor[HTML]{5ae566}$81.6 \pm 0.6$ & \cellcolor[HTML]{abf181}$30.3 \pm 1.8$ & \cellcolor[HTML]{a2f07e}$45.7 \pm 1.5$ & \cellcolor[HTML]{a2f07e}$60.6 \pm 1.9$ \\
 & Curia & - & \cellcolor[HTML]{fbf098}$38.7 \pm 1.5$ & \cellcolor[HTML]{b9f386}$63.2 \pm 1.0$ & \cellcolor[HTML]{fbfa9b}$51.0 \pm 1.1$ & \cellcolor[HTML]{99ef7b}$79.6 \pm 0.5$ & \cellcolor[HTML]{fae495}$19.5 \pm 1.1$ & \cellcolor[HTML]{c4f58a}$44.2 \pm 2.3$ & \cellcolor[HTML]{e3f994}$58.9 \pm 2.4$ \\
 & DINOv3 & - & \cellcolor[HTML]{5ee667}$64.7 \pm 1.7$ & \cellcolor[HTML]{7cea71}$67.2 \pm 0.9$ & \cellcolor[HTML]{47e360}$77.3 \pm 1.2$ & \cellcolor[HTML]{52e463}$81.8 \pm 0.7$ & \cellcolor[HTML]{69e86b}$36.3 \pm 1.7$ & \cellcolor[HTML]{a7f180}$45.5 \pm 1.5$ & \cellcolor[HTML]{93ee79}$61.0 \pm 1.8$ \\
 & MedSigLIP & - & \cellcolor[HTML]{fbeb97}$37.7 \pm 2.6$ & \cellcolor[HTML]{74e96f}$67.7 \pm 0.4$ & \cellcolor[HTML]{fbf399}$49.6 \pm 1.9$ & \cellcolor[HTML]{52e463}$81.8 \pm 0.3$ & \cellcolor[HTML]{fae796}$19.7 \pm 1.6$ & \cellcolor[HTML]{8ded77}$46.8 \pm 1.7$ & \cellcolor[HTML]{99ef7b}$60.8 \pm 2.8$ \\
 \cline{2-10}
 & 3Dino & - & \cellcolor[HTML]{fbf59a}$39.9 \pm 1.3$ & \cellcolor[HTML]{e2f993}$60.6 \pm 0.6$ & \cellcolor[HTML]{f3fc99}$52.9 \pm 1.2$ & \cellcolor[HTML]{c7f58b}$78.1 \pm 0.3$ & \cellcolor[HTML]{fae395}$19.3 \pm 1.2$ & \cellcolor[HTML]{fbfa9b}$41.5 \pm 0.8$ & \cellcolor[HTML]{fbf99b}$58.2 \pm 2.3$ \\
 & NeuroVFM & - & \cellcolor[HTML]{fae094}$35.2 \pm 0.9$ & \cellcolor[HTML]{b2f283}$63.7 \pm 0.6$ & \cellcolor[HTML]{fae796}$46.8 \pm 0.8$ & \cellcolor[HTML]{a7f180}$79.1 \pm 0.5$ & \cellcolor[HTML]{fad892}$17.8 \pm 1.0$ & \cellcolor[HTML]{c7f58b}$44.0 \pm 1.5$ & \cellcolor[HTML]{6fe86d}$61.9 \pm 2.6$ \\
\hline
\end{tabular}
} 
    \caption{Quantitative retrieval performance benchmarking of established literature retrieval baselines against our attention module on fine-tuned foundation models. The exact numerical values are reported as $\text{mean} \pm \text{standard deviation}$ across a 5-fold cross-validation. All experiments leverage the same multi-modal fusion of T1w, T2w, and T2-FLAIR sequences. Cell colors indicate column-normalized performance, ranging from red (worst) to green (best).}
    \label{tab:xp_baselines_full}
\end{table*}

\section{Retrieval methods efficiency}

\begin{table}[t!]
    \centering
    \resizebox{\linewidth}{!}{%
\begin{tabular}{llrrr}
\toprule
Model & \shortstack{Retrieval \\ method}
      & \shortstack{GPU latency\\(ms/query)}
      & \shortstack{CPU latency\\(ms/query)}
      & \shortstack{Memory\\footprint (MiB)} \\
\midrule
\multirow{3}{*}{BiomedCLIP}
 & Volume         & $0.20 \pm 0.03$   & $0.22 \pm 0.02$   & 2.26 \\
 & Slice & $7.03 \pm 0.76$   & $370.63 \pm 6.07$ & 350.57 \\
 & C-MIR          & $4.93 \pm 0.03$   & $46.35 \pm 1.27$  & 350.57 \\
\midrule
\multirow{3}{*}{DINOv3}
 & Volume         & $0.21 \pm 0.06$   & $0.26 \pm 0.02$   & 3.02 \\
 & Slice & $8.09 \pm 0.82$   & $251.12 \pm 2.26$ & 467.42 \\
 & C-MIR          & $6.29 \pm 0.01$   & $55.05 \pm 0.65$  & 467.42 \\
\midrule
\multirow{3}{*}{3DINO}
 & Volume         & $0.20 \pm 0.03$   & $0.26 \pm 0.02$   & 3.02 \\
 & Patch & $12.75 \pm 0.81$  & $459.16 \pm 6.84$ & 651.38 \\
 & C-MIR          & $6.44 \pm 0.05$   & $87.77 \pm 0.93$  & 651.38 \\
\midrule
\multirow{3}{*}{NeuroVFM}
 & Volume         & $0.20 \pm 0.03$   & $0.23 \pm 0.02$   & 2.26 \\
 & Patch & $363.12 \pm 2.37$ & -                  & 4579.98 \\
 & C-MIR          & $303.91 \pm 2.59$ & -                  & 4579.98 \\
\bottomrule
\end{tabular}
}

    \caption{\revision{Retrieval efficiency against 772 database patients. Latency (mean $\pm$ standard deviation on 50 queries, 10 repetitions each) includes search and patient-level ranking or voting, and excludes embedding extraction. Memory footprint denotes FP32 database embedding storage.}}
    \label{tab:efficiency}
\end{table}

\revision{We evaluate the computational efficiency of our implementation of retrieval methods in Table~\ref{tab:efficiency}, reporting and comparing query latency on an NVIDIA A100 GPU and an Intel Xeon Gold 6330 CPU with 16 computational threads on a database of 772 patients. BiomedCLIP and NeuroVFM produce 768-dimensional embeddings, whereas DINOv3 and 3DINO produce 1024-dimensional embeddings. Storage and computational requirements also depend on the number of embeddings per volume: the 2D models extract 155 slice embeddings, compared with 216 patch embeddings for 3DINO and 2,025 for NeuroVFM. NeuroVFM substantially larger token representation therefore increases both storage requirements and retrieval latency. Timings include only search, result transfer, and patient-level ranking or voting.}

\revision{The instance-based retrieval and C-MIR perform the same number of token-pair similarity comparisons but differ in how these similarities are aggregated. C-MIR (Sec. \ref{sec:supp_baselines_retrieval_methods}) directly computes patient-level scores through the MaxSim operator, whereas instance-based retrieval selects the nearest database tokens and aggregates patient-level votes using the configured weighting scheme. In our implementation, C-MIR achieves lower query latency across all evaluated models than instance-based approaches, for both CPU and GPU setups.}

\revision{The volume-based retrieval is orders of magnitude more computationally efficient than token-level retrieval, requiring less than $1$ ms per query on this database in both CPU and GPU setups, because it stores and compares only one embedding per volume rather than exhaustively comparing token pairs. Its much smaller database representation and lower query latency make it attractive for resource-constrained deployment, including hospital environments without dedicated GPUs, provided that its retrieval accuracy is sufficient. These properties motivate its use for larger databases.}

\section{Fine-tuning experiments}

\subsection{Fine-tuning method comparison} 
Domain-specific fine-tuning consistently enhances the downstream performance of evaluated 2D vision foundation models~\cite{simeoniDINOv32025, dancetteCuriaMultiModalFoundation2025, sellergrenMedGemmaTechnicalReport2025a, zhangBiomedCLIPMultimodalBiomedical2023} on all evaluated retrieval metrics. Notably, the most pronounced performance gains are observed in localization-aware criteria, such as \textit{overlap} and \textit{centroids distance} metrics. We can however notice a marginal gain on tumor grade retrieval (\textit{Grade P@5}), which is likely caused by the proxy classification objective that relies on lesion types labels, providing an insufficient supervision signal for the model to partition its latent space into a tumor grade-discriminative feature representation.

To optimize these architectures efficiently, we benchmark two alternative parameter-efficient fine-tuning paradigms: Low-Rank Adaptation (LoRA) \cite{huLoRALowRankAdaptation2021} and deep Visual Prompt Tuning (VPT) \cite{jiaVisualPromptTuning2022}, for each 2D foundation backbone in Table~\ref{tab:xp_ft}. The empirical results demonstrate that the optimal choice of PEFT strategy is highly model-dependent. Specifically, domain-specific medical foundation models exhibit superior downstream retrieval fidelity when adapted via LoRA, while the general-purpose DINOv3 reaches its optimal performance when optimized using deep VPT.

\begin{table*}[t!]
    \centering
    \resizebox{0.96\linewidth}{!}{%
\begin{tabular}{cccccccccc}
\hline
Retrieval method & Model & Fine-tuning & WT\_overlap@5 & WT\_vol\_ratio@5 & WT\_centroids\_dist@5 & WT\_max\_diam@5 & TC\_overlap@5 & TC\_vol\_ratio@5 & grade\_P@5 \\
\hline
random & - & - & \cellcolor[HTML]{f87878}$12.4 \pm 0.9$ & \cellcolor[HTML]{f87878}$45.9 \pm 1.6$ & \cellcolor[HTML]{f87878}$23.4 \pm 1.4$ & \cellcolor[HTML]{f87878}$70.4 \pm 0.7$ & \cellcolor[HTML]{f87878}$4.5 \pm 0.9$ & \cellcolor[HTML]{f87878}$32.6 \pm 1.0$ & \cellcolor[HTML]{f87878}$53.3 \pm 2.1$ \\
\hline
\multirow{12}{*}{Slice-based} & \multirow{3}{*}{BiomedCLIP} & - & \cellcolor[HTML]{fbf69a}$40.0 \pm 1.1$ & \cellcolor[HTML]{a2f07e}$63.3 \pm 1.6$ & \cellcolor[HTML]{fbfb9c}$51.3 \pm 1.2$ & \cellcolor[HTML]{9fef7d}$79.4 \pm 0.5$ & \cellcolor[HTML]{fbf49a}$21.7 \pm 0.6$ & \cellcolor[HTML]{c6f58a}$44.1 \pm 1.6$ & \cellcolor[HTML]{a4f07f}$60.4 \pm 2.5$ \\
 & & LoRA & \cellcolor[HTML]{63e769}$64.1 \pm 1.0$ & \cellcolor[HTML]{85ec74}$65.1 \pm 1.1$ & \cellcolor[HTML]{61e668}$73.7 \pm 0.5$ & \cellcolor[HTML]{5ee667}$81.4 \pm 1.0$ & \cellcolor[HTML]{67e76b}$36.5 \pm 1.2$ & \cellcolor[HTML]{7feb72}$47.4 \pm 1.5$ & \cellcolor[HTML]{78ea70}$61.5 \pm 2.7$ \\
 & & VPT & \cellcolor[HTML]{a8f180}$53.8 \pm 1.4$ & \cellcolor[HTML]{82eb73}$65.3 \pm 0.8$ & \cellcolor[HTML]{a4f07f}$64.0 \pm 1.4$ & \cellcolor[HTML]{6fe86d}$80.9 \pm 0.9$ & \cellcolor[HTML]{abf181}$30.2 \pm 1.8$ & \cellcolor[HTML]{8eed78}$46.6 \pm 1.7$ & \cellcolor[HTML]{7cea71}$61.5 \pm 2.5$ \\
\cline{2-10}
 & \multirow{3}{*}{Curia} & - & \cellcolor[HTML]{fabc8a}$27.3 \pm 1.4$ & \cellcolor[HTML]{daf891}$60.0 \pm 0.9$ & \cellcolor[HTML]{fabe8b}$38.3 \pm 1.3$ & \cellcolor[HTML]{d7f890}$77.7 \pm 0.5$ & \cellcolor[HTML]{f9b889}$13.4 \pm 1.3$ & \cellcolor[HTML]{fbfa9b}$41.5 \pm 1.4$ & \cellcolor[HTML]{5de667}$62.2 \pm 2.5$ \\
 & & LoRA & \cellcolor[HTML]{daf891}$46.5 \pm 2.0$ & \cellcolor[HTML]{c7f58b}$61.0 \pm 1.1$ & \cellcolor[HTML]{ccf68c}$58.3 \pm 1.9$ & \cellcolor[HTML]{b0f283}$78.9 \pm 0.6$ & \cellcolor[HTML]{ecfb97}$24.3 \pm 0.8$ & \cellcolor[HTML]{9eef7d}$46.0 \pm 2.3$ & \cellcolor[HTML]{3be15c}$63.1 \pm 3.5$ \\
 & & VPT & \cellcolor[HTML]{fbf99b}$40.8 \pm 1.5$ & \cellcolor[HTML]{aaf181}$62.8 \pm 0.7$ & \cellcolor[HTML]{f7fc9b}$52.2 \pm 1.2$ & \cellcolor[HTML]{94ee7a}$79.7 \pm 0.5$ & \cellcolor[HTML]{fbf399}$21.5 \pm 1.4$ & \cellcolor[HTML]{b0f283}$45.1 \pm 1.4$ & \cellcolor[HTML]{52e463}$62.5 \pm 3.0$ \\
 \cline{2-10}
 & \multirow{3}{*}{DINOv3} & - & \cellcolor[HTML]{f9b087}$24.7 \pm 0.7$ & \cellcolor[HTML]{e6fa95}$59.2 \pm 0.9$ & \cellcolor[HTML]{f9af87}$35.1 \pm 0.9$ & \cellcolor[HTML]{e3f994}$77.3 \pm 0.7$ & \cellcolor[HTML]{f9b087}$12.3 \pm 0.4$ & \cellcolor[HTML]{f1fc99}$42.1 \pm 0.6$ & \cellcolor[HTML]{5ee667}$62.2 \pm 3.7$ \\
 & & LoRA & \cellcolor[HTML]{6be86c}$63.0 \pm 1.7$ & \cellcolor[HTML]{86ec75}$65.0 \pm 1.1$ & \cellcolor[HTML]{64e76a}$73.3 \pm 1.2$ & \cellcolor[HTML]{61e668}$81.3 \pm 0.8$ & \cellcolor[HTML]{5be566}$37.6 \pm 1.5$ & \cellcolor[HTML]{74e96f}$47.9 \pm 1.3$ & \cellcolor[HTML]{4ae361}$62.7 \pm 1.6$ \\
 & & VPT & \cellcolor[HTML]{36e05a}$70.8 \pm 1.5$ & \cellcolor[HTML]{6ee86d}$66.5 \pm 0.7$ & \cellcolor[HTML]{36e05a}$79.9 \pm 0.9$ & \cellcolor[HTML]{44e25f}$82.2 \pm 0.8$ & \cellcolor[HTML]{36e05a}$41.1 \pm 1.7$ & \cellcolor[HTML]{72e96e}$47.9 \pm 1.4$ & \cellcolor[HTML]{55e564}$62.4 \pm 2.1$ \\
 \cline{2-10}
 & \multirow{3}{*}{MedSigLIP} & - & \cellcolor[HTML]{facf8f}$31.4 \pm 1.6$ & \cellcolor[HTML]{a1f07e}$63.4 \pm 0.5$ & \cellcolor[HTML]{fad090}$42.1 \pm 1.5$ & \cellcolor[HTML]{a4f07f}$79.2 \pm 0.4$ & \cellcolor[HTML]{fad691}$17.5 \pm 1.1$ & \cellcolor[HTML]{b3f284}$45.0 \pm 1.5$ & \cellcolor[HTML]{b9f386}$59.9 \pm 2.8$ \\
 & & LoRA & \cellcolor[HTML]{c0f488}$50.4 \pm 1.3$ & \cellcolor[HTML]{7feb72}$65.4 \pm 0.9$ & \cellcolor[HTML]{b8f385}$61.3 \pm 0.8$ & \cellcolor[HTML]{5be566}$81.5 \pm 0.7$ & \cellcolor[HTML]{c4f58a}$27.9 \pm 0.6$ & \cellcolor[HTML]{5ae566}$49.0 \pm 2.1$ & \cellcolor[HTML]{53e464}$62.5 \pm 0.9$ \\
 & & VPT & \cellcolor[HTML]{caf68c}$48.7 \pm 1.7$ & \cellcolor[HTML]{7feb72}$65.5 \pm 0.7$ & \cellcolor[HTML]{c3f589}$59.6 \pm 1.4$ & \cellcolor[HTML]{5be566}$81.5 \pm 0.7$ & \cellcolor[HTML]{cff78d}$26.9 \pm 1.1$ & \cellcolor[HTML]{6ee86d}$48.2 \pm 1.1$ & \cellcolor[HTML]{66e76a}$62.0 \pm 1.2$ \\
 \hline
\multirow{12}{*}{Volume-based} & \multirow{3}{*}{BiomedCLIP} & - & \cellcolor[HTML]{fac88e}$30.0 \pm 1.1$ & \cellcolor[HTML]{8eed78}$64.6 \pm 0.4$ & \cellcolor[HTML]{facb8f}$41.2 \pm 0.9$ & \cellcolor[HTML]{a5f07f}$79.2 \pm 0.3$ & \cellcolor[HTML]{fabf8b}$14.3 \pm 0.8$ & \cellcolor[HTML]{bef488}$44.5 \pm 1.8$ & \cellcolor[HTML]{bef488}$59.8 \pm 1.5$ \\
 & & LoRA & \cellcolor[HTML]{a1f07e}$54.9 \pm 0.5$ & \cellcolor[HTML]{36e05a}$69.9 \pm 0.8$ & \cellcolor[HTML]{88ec75}$68.1 \pm 0.7$ & \cellcolor[HTML]{3be15c}$82.5 \pm 0.5$ & \cellcolor[HTML]{bbf487}$28.8 \pm 0.7$ & \cellcolor[HTML]{64e76a}$48.6 \pm 2.1$ & \cellcolor[HTML]{6ee86d}$61.8 \pm 1.9$ \\
 & & VPT & \cellcolor[HTML]{eefb98}$43.4 \pm 1.3$ & \cellcolor[HTML]{41e25e}$69.2 \pm 1.1$ & \cellcolor[HTML]{def992}$55.8 \pm 1.6$ & \cellcolor[HTML]{53e464}$81.8 \pm 0.6$ & \cellcolor[HTML]{fbf99b}$22.3 \pm 1.0$ & \cellcolor[HTML]{75e96f}$47.8 \pm 2.0$ & \cellcolor[HTML]{a2f07e}$60.5 \pm 2.2$ \\
 \cline{2-10}
 & \multirow{3}{*}{Curia} & - & \cellcolor[HTML]{f99881}$19.6 \pm 1.3$ & \cellcolor[HTML]{e9fa96}$59.0 \pm 0.5$ & \cellcolor[HTML]{f99981}$30.5 \pm 1.3$ & \cellcolor[HTML]{def992}$77.4 \pm 0.4$ & \cellcolor[HTML]{f99480}$8.5 \pm 1.0$ & \cellcolor[HTML]{fbf59a}$41.1 \pm 1.6$ & \cellcolor[HTML]{75e96f}$61.6 \pm 1.6$ \\
 & & LoRA & \cellcolor[HTML]{fbf199}$39.0 \pm 2.6$ & \cellcolor[HTML]{a8f180}$62.9 \pm 1.1$ & \cellcolor[HTML]{f9fd9b}$51.9 \pm 2.5$ & \cellcolor[HTML]{9aef7c}$79.5 \pm 0.7$ & \cellcolor[HTML]{fae094}$18.9 \pm 0.8$ & \cellcolor[HTML]{85ec74}$47.1 \pm 1.5$ & \cellcolor[HTML]{7aea71}$61.5 \pm 2.5$ \\
 & & VPT & \cellcolor[HTML]{fad892}$33.6 \pm 2.3$ & \cellcolor[HTML]{8ded77}$64.6 \pm 0.6$ & \cellcolor[HTML]{fae195}$45.8 \pm 1.9$ & \cellcolor[HTML]{7dea72}$80.5 \pm 0.4$ & \cellcolor[HTML]{fac88e}$15.7 \pm 1.8$ & \cellcolor[HTML]{9eef7d}$46.0 \pm 1.4$ & \cellcolor[HTML]{86ec75}$61.2 \pm 2.5$ \\
 \cline{2-10}
 & \multirow{3}{*}{DINOv3} & - & \cellcolor[HTML]{f9937f}$18.4 \pm 0.5$ & \cellcolor[HTML]{daf891}$60.0 \pm 1.2$ & \cellcolor[HTML]{f9907e}$28.5 \pm 0.7$ & \cellcolor[HTML]{ddf992}$77.5 \pm 0.7$ & \cellcolor[HTML]{f9937f}$8.4 \pm 0.6$ & \cellcolor[HTML]{d7f890}$43.3 \pm 1.7$ & \cellcolor[HTML]{78ea70}$61.5 \pm 2.0$ \\
 & & LoRA & \cellcolor[HTML]{96ee7a}$56.5 \pm 1.9$ & \cellcolor[HTML]{4de362}$68.5 \pm 0.6$ & \cellcolor[HTML]{80eb73}$69.2 \pm 1.7$ & \cellcolor[HTML]{44e25f}$82.2 \pm 0.4$ & \cellcolor[HTML]{9fef7d}$31.4 \pm 1.5$ & \cellcolor[HTML]{60e668}$48.8 \pm 0.8$ & \cellcolor[HTML]{55e564}$62.4 \pm 2.4$ \\
 & & VPT & \cellcolor[HTML]{60e668}$64.6 \pm 1.8$ & \cellcolor[HTML]{3fe15d}$69.3 \pm 0.8$ & \cellcolor[HTML]{4ae361}$77.0 \pm 1.4$ & \cellcolor[HTML]{36e05a}$82.7 \pm 0.8$ & \cellcolor[HTML]{77ea70}$35.1 \pm 1.0$ & \cellcolor[HTML]{63e769}$48.6 \pm 1.8$ & \cellcolor[HTML]{36e05a}$63.2 \pm 1.1$ \\
 \cline{2-10}
 & \multirow{3}{*}{MedSigLIP} & - & \cellcolor[HTML]{f9a584}$22.3 \pm 1.1$ & \cellcolor[HTML]{90ed78}$64.4 \pm 0.7$ & \cellcolor[HTML]{f9a484}$32.9 \pm 1.2$ & \cellcolor[HTML]{9eef7d}$79.5 \pm 0.4$ & \cellcolor[HTML]{f9a384}$10.5 \pm 0.7$ & \cellcolor[HTML]{82eb73}$47.2 \pm 2.9$ & \cellcolor[HTML]{8ded77}$61.0 \pm 2.7$ \\
 & & LoRA & \cellcolor[HTML]{e9fa96}$44.1 \pm 1.7$ & \cellcolor[HTML]{4ae361}$68.6 \pm 1.0$ & \cellcolor[HTML]{def992}$55.6 \pm 1.6$ & \cellcolor[HTML]{3ee15d}$82.4 \pm 0.4$ & \cellcolor[HTML]{fbf99b}$22.3 \pm 0.7$ & \cellcolor[HTML]{36e05a}$50.7 \pm 2.0$ & \cellcolor[HTML]{4fe462}$62.6 \pm 1.7$ \\
 & & VPT & \cellcolor[HTML]{fbf399}$39.4 \pm 1.3$ & \cellcolor[HTML]{56e565}$67.9 \pm 1.1$ & \cellcolor[HTML]{f7fc9b}$52.2 \pm 1.0$ & \cellcolor[HTML]{5be566}$81.5 \pm 1.0$ & \cellcolor[HTML]{fae696}$19.6 \pm 0.8$ & \cellcolor[HTML]{4ce361}$49.7 \pm 1.3$ & \cellcolor[HTML]{5de667}$62.2 \pm 2.1$ \\
\hline
\end{tabular}
}
 
    \caption{Downstream retrieval performance comparison across 2D foundation models under alternative parameter-efficient fine-tuning (PEFT) paradigms. The unadapted base architectures are compared against backbones adapted via LoRA and deep Visual Prompt Tuning (VPT), with both fine-tuned variants integrated with our proposed lesion-aware attention module.}
    \label{tab:xp_ft}
\end{table*}

\subsection{Fine-tuning paradigm variability} 
We investigate the empirical optimization stability of PEFT strategies by tracking downstream retrieval performance distributions over multiple independent initialization trials using our top-performing 2D foundation backbone, DINOv3. Low-Rank Adaptation (LoRA) exhibits an exceptional training stability, with the accuracies of all 20 runs falling between 81\% and 83\%. By contrast, deep Visual Prompt Tuning (VPT) demonstrates a substantial optimization volatility, occasionally trapped in sub-optimal local minima that yield classification accuracies below 70\%. To ensure that downstream evaluations are conducted on successfully converged representations rather than optimization anomalies, we enforce a strict convergence threshold ($>75\%$ proxy accuracy), filtering the top 20 convergent trials out of 35 total launched VPT runs for the final benchmarking.

The downstream retrieval variability is visualized via the boxplots in Figure~\ref{fig:xp_var_boxplot}. For the majority of evaluation criteria, the successfully optimized VPT configurations achieve superior median retrieval scores compared to LoRA, still with a notable exception of the \textit{TC volume ratio} metric, where VPT falls slightly behind. A pronounced performance dispersion is observable in position-related metrics, such as \textit{overlap} and \textit{distance between centroids}, where the standard deviation reaches approximately 0.2 for both tuning paradigms. 

Interestingly, LoRA yields a drastically more stable and higher-performing representation space for the \textit{TC volume ratio} metric specifically, demonstrating a much lower standard deviation compared to VPT. This divergence underscores a critical architectural insight: distinct PEFT mechanisms do not scale downstream performance uniformly on all tasks.

\begin{figure*}[t!]
    \centering
    \includegraphics[width=0.9\textwidth]{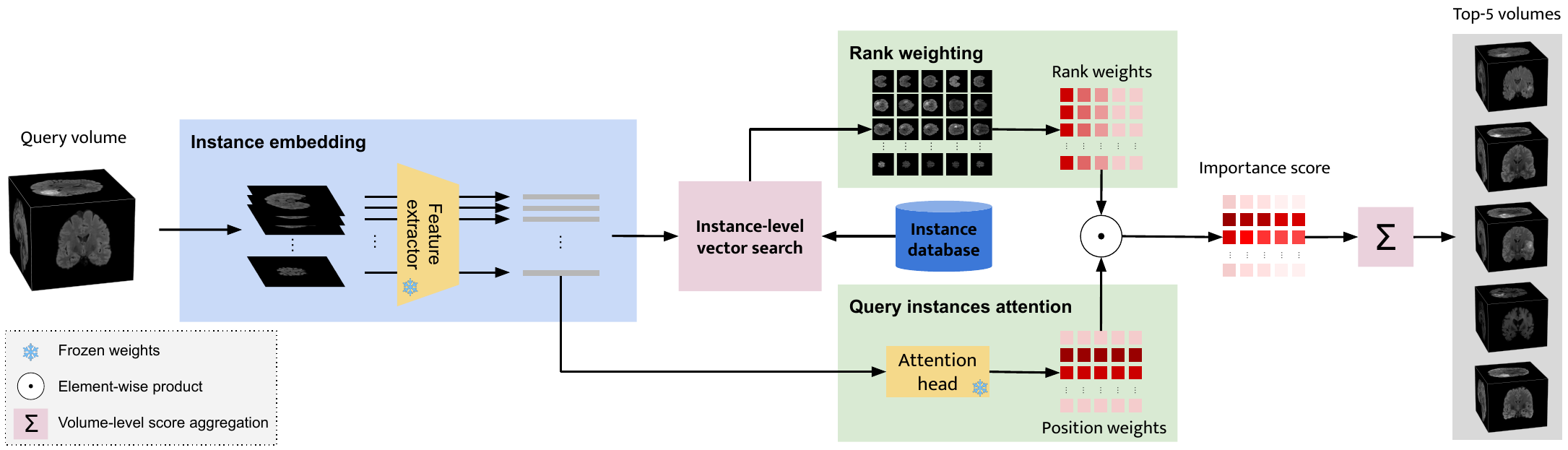}
    \caption{Overview of the slice-based image retrieval framework integrated with our attention module. Volumes are decomposed into a sequence of slices, all of which are fed through a 2D encoder network. A vector similarity search is then performed at the slice level to identify the most similar candidate instances within the database. Query slice-specific attention weights are derived directly from the feature embeddings via the attention module, which are then combined with vector search's rank weights into importance scores. These fine-grained scores are then aggregated across corresponding slices' volumes to compute final volume-level similarity rankings.}    
    \label{fig:slice_based_retrieval}
\end{figure*}

\subsection{Attention quality evaluation}

To quantify how effectively the learned attention mechanisms isolate pathological regions, we evaluate the extracted attention maps against the ground-truth segmentation masks. Attention weights are computed using the T2-FLAIR sequence, as it provides an optimal signal contrast for hyperintense tumor tissue.

For slice-based architectures, the attention weight $\alpha_i$ for slice $x_i$ corresponds to the predicted lesion probability, computed as $\alpha_i = 1 - P(\text{healthy} \mid x_i)$ from the proxy classification head.

For volumetric patch-based models, attention weights $\alpha_i$ are derived by applying a softmax normalization over the patch-level class logits generated by the AB-MIL module for the glioma class.

\begin{table}[H]
    \centering
    \resizebox{\linewidth}{!}{%
    \begin{tabular}{clcc}
        \toprule
        \textbf{Dimension} & \textbf{Method} & \textbf{AMR} & \textbf{Top-K Precision} \\
        \midrule
        \multirow{5}{*}{2D} & Uniform & 0.447 & - \\ 
        & DINOv3 attn & 0.802 & 0.927 \\
        & BiomedCLIP attn & 0.735 & 0.895 \\
        & Curia attn & 0.869 & 0.934 \\
        & MedSigLIP attn & 0.831 & 0.915 \\
        \midrule
        \multirow{4}{*}{3D}& 3Dino uniform & 0.068 & - \\ 
        & NeuroVFM uniform & 0.031 & - \\
        & 3Dino attn & 0.754 & 0.737 \\
        & NeuroVFM attn & 0.681 & 0.506 \\
        \bottomrule
    \end{tabular}%
}
    \caption{Attention metrics of evaluated foundation models computed on EGD dataset versus a uniform attention baseline.}
    \label{tab:xp_attn}
\end{table}

To measure the spatial alignment between attention weights $\{\alpha_i\}_{i=1}^N$ and anatomical ground truth, we define binary instance labels $\{y_{i, \tau}^{\text{attn}}\}_{i=1}^N$ from the segmentation masks. An instance (slice or 3D patch) of index $i$ is assigned a positive label ($y_{i, \tau}^{\text{attn}} = 1$) if its internal tumor volume exceeds a predefined threshold $\tau$, and $0$ otherwise. This threshold is set as $50mm^2$ for slices and $0.05\times \text{vol}_{patch}$ for patches.

We assess attention alignment using two complementary metrics:

\vspace{0.5em} \noindent \textbf{Attention Mass Ratio (AMR):} Quantifies the fraction of total attention budget concentrated within pathological regions:
\begin{equation}
    \text{AMR} = \frac{\sum_{i=1}^N \alpha_i y_{i, \tau}^{\text{attn}}}{\sum_{i=1}^N \alpha_i}
    \label{eq_amr}
\end{equation}

\vspace{0.5em} \noindent \textbf{Top-K Precision:} 
Let $K = \sum_{i=1}^N y_{i, \tau}^{\text{attn}}$ denote the total number of ground-truth positive instances. Sorting all $N$ instances in descending order of attention weights $\alpha_i$, Top-K Precision evaluates the proportion of true positive instances falling within the top-$K$ highest attention ranks:
\begin{equation}
    \text{Top-K Precision} = \frac{\sum_{i \in \Omega_K} y_{i, \tau}^{\text{attn}}}{K}
    \label{eq_attn_precision}
\end{equation}
where $\Omega_K$ represents the set of indices corresponding to the top-$K$ highest attention values.

As reported in Table~\ref{tab:xp_attn}, our lesion-aware attention module consistently outperforms uniform attention baselines ($\alpha_i = 1, \forall i\in[1, N]$) on all evaluated foundation models, demonstrating a clear ability to concentrate attention weights on true pathological regions. Please note that 2D slice-based and 3D patch-based models are not directly comparable due to fundamental differences in instance decomposition granularity (slices versus patches). Furthermore, baseline scores for 3D backbones vary depending on architecture-specific patch sizes and volumetric preprocessing (e.g., foreground cropping and resizing). Nevertheless, across both 2D and 3D paradigms, our framework yields substantial improvements in both AMR and Top-$K$ Precision over uniform weighting, confirming that the learned attention mechanism effectively prioritizes lesion regions.

\begin{table*}[t]
    \centering
    \resizebox{1.0\linewidth}{!}{%
\begin{tabular}{ccccccccc}
\hline
Retrieval method & Modalities & WT\_overlap@5 & WT\_vol\_ratio@5 & WT\_centroids\_dist@5 & WT\_max\_diam@5 & TC\_overlap@5 & TC\_vol\_ratio@5 & grade\_P@5 \\
\hline
random & - & \cellcolor[HTML]{f87878}$12.4 \pm 0.9$ & \cellcolor[HTML]{f87878}$45.9 \pm 1.6$ & \cellcolor[HTML]{f87878}$23.4 \pm 1.4$ & \cellcolor[HTML]{f87878}$70.4 \pm 0.7$ & \cellcolor[HTML]{f87878}$4.5 \pm 0.9$ & \cellcolor[HTML]{f87878}$32.6 \pm 1.0$ & \cellcolor[HTML]{f87878}$53.3 \pm 2.1$ \\
\hline
\multirow{11}{*}{\begin{tabular}{c} Slice-based \\ DINOv3 (FT + attn) \end{tabular}} & T1w & \cellcolor[HTML]{aff282}$57.8 \pm 1.9$ & \cellcolor[HTML]{c1f489}$62.7 \pm 1.0$ & \cellcolor[HTML]{9cef7c}$67.5 \pm 1.6$ & \cellcolor[HTML]{b6f385}$79.7 \pm 0.6$ & \cellcolor[HTML]{b8f385}$33.7 \pm 1.3$ & \cellcolor[HTML]{80eb73}$46.9 \pm 2.2$ & \cellcolor[HTML]{fbf79a}$61.1 \pm 2.7$ \\
 & T1c & \cellcolor[HTML]{c9f68b}$53.3 \pm 0.9$ & \cellcolor[HTML]{d5f78f}$61.4 \pm 0.9$ & \cellcolor[HTML]{aff282}$64.8 \pm 1.1$ & \cellcolor[HTML]{cff78d}$78.8 \pm 0.7$ & \cellcolor[HTML]{c0f488}$32.8 \pm 1.5$ & \cellcolor[HTML]{78ea70}$47.3 \pm 1.9$ & \cellcolor[HTML]{7aea71}$66.9 \pm 1.1$ \\
 & T2w & \cellcolor[HTML]{7dea72}$65.8 \pm 0.8$ & \cellcolor[HTML]{a7f180}$64.5 \pm 0.7$ & \cellcolor[HTML]{64e76a}$76.1 \pm 0.7$ & \cellcolor[HTML]{90ed78}$81.0 \pm 0.7$ & \cellcolor[HTML]{99ef7b}$37.1 \pm 1.2$ & \cellcolor[HTML]{94ee7a}$46.0 \pm 1.5$ & \cellcolor[HTML]{f3fc99}$61.8 \pm 1.2$ \\
 & T2f & \cellcolor[HTML]{80eb73}$65.4 \pm 1.6$ & \cellcolor[HTML]{a2f07e}$64.8 \pm 1.1$ & \cellcolor[HTML]{66e76a}$75.9 \pm 1.6$ & \cellcolor[HTML]{86ec75}$81.4 \pm 1.0$ & \cellcolor[HTML]{adf282}$35.0 \pm 0.5$ & \cellcolor[HTML]{99ef7b}$45.8 \pm 1.6$ & \cellcolor[HTML]{ebfb97}$62.2 \pm 2.0$ \\
 & T1w + T2w & \cellcolor[HTML]{7cea71}$66.2 \pm 0.8$ & \cellcolor[HTML]{a1f07e}$64.8 \pm 0.9$ & \cellcolor[HTML]{66e76a}$75.8 \pm 1.0$ & \cellcolor[HTML]{8eed78}$81.1 \pm 0.6$ & \cellcolor[HTML]{88ec75}$38.9 \pm 1.8$ & \cellcolor[HTML]{74e96f}$47.4 \pm 2.2$ & \cellcolor[HTML]{e3f994}$62.5 \pm 1.7$ \\
 & T1c + T2f & \cellcolor[HTML]{80eb73}$65.3 \pm 1.1$ & \cellcolor[HTML]{a2f07e}$64.8 \pm 1.3$ & \cellcolor[HTML]{66e76a}$75.9 \pm 0.9$ & \cellcolor[HTML]{89ec76}$81.2 \pm 0.8$ & \cellcolor[HTML]{86ec75}$39.1 \pm 0.7$ & \cellcolor[HTML]{5ee667}$48.4 \pm 1.5$ & \cellcolor[HTML]{7aea71}$66.9 \pm 0.8$ \\
 & T1c + T2w & \cellcolor[HTML]{85ec74}$64.6 \pm 0.9$ & \cellcolor[HTML]{a1f07e}$64.9 \pm 0.8$ & \cellcolor[HTML]{6ce86c}$74.9 \pm 0.4$ & \cellcolor[HTML]{94ee7a}$80.9 \pm 0.7$ & \cellcolor[HTML]{82eb73}$39.6 \pm 1.2$ & \cellcolor[HTML]{63e769}$48.2 \pm 1.6$ & \cellcolor[HTML]{94ee7a}$65.8 \pm 1.2$ \\
 & T2w + T2f & \cellcolor[HTML]{66e76a}$69.8 \pm 1.2$ & \cellcolor[HTML]{93ee79}$65.8 \pm 1.3$ & \cellcolor[HTML]{50e463}$79.2 \pm 1.0$ & \cellcolor[HTML]{72e96e}$82.1 \pm 1.1$ & \cellcolor[HTML]{85ec74}$39.4 \pm 1.7$ & \cellcolor[HTML]{80eb73}$46.9 \pm 1.6$ & \cellcolor[HTML]{ddf992}$62.7 \pm 1.5$ \\
 & T1w + T2w + T2f & \cellcolor[HTML]{60e668}$70.8 \pm 1.5$ & \cellcolor[HTML]{88ec75}$66.5 \pm 0.7$ & \cellcolor[HTML]{4ce361}$79.9 \pm 0.9$ & \cellcolor[HTML]{6ee86d}$82.2 \pm 0.8$ & \cellcolor[HTML]{74e96f}$41.1 \pm 1.7$ & \cellcolor[HTML]{69e86b}$47.9 \pm 1.4$ & \cellcolor[HTML]{e5fa94}$62.4 \pm 2.1$ \\
 & T1c + T2w + T2f & \cellcolor[HTML]{67e76b}$69.6 \pm 1.2$ & \cellcolor[HTML]{93ee79}$65.7 \pm 0.8$ & \cellcolor[HTML]{4fe462}$79.4 \pm 0.8$ & \cellcolor[HTML]{7dea72}$81.7 \pm 0.8$ & \cellcolor[HTML]{6ce86c}$42.0 \pm 0.8$ & \cellcolor[HTML]{5ee667}$48.4 \pm 1.6$ & \cellcolor[HTML]{aff282}$64.7 \pm 1.3$ \\
 & T1w + T1c + T2w + T2f & \cellcolor[HTML]{64e76a}$69.9 \pm 1.2$ & \cellcolor[HTML]{8bed76}$66.2 \pm 0.9$ & \cellcolor[HTML]{4fe462}$79.2 \pm 0.9$ & \cellcolor[HTML]{78ea70}$81.8 \pm 0.9$ & \cellcolor[HTML]{67e76b}$42.5 \pm 1.1$ & \cellcolor[HTML]{58e565}$48.7 \pm 1.5$ & \cellcolor[HTML]{b3f284}$64.5 \pm 1.5$ \\
\hline
\multirow{11}{*}{\begin{tabular}{c} Volume-based (2D) \\ DINOv3 (FT + attn) \end{tabular}} & T1w & \cellcolor[HTML]{c9f68b}$53.3 \pm 1.0$ & \cellcolor[HTML]{9fef7d}$65.0 \pm 1.1$ & \cellcolor[HTML]{a2f07e}$66.8 \pm 1.4$ & \cellcolor[HTML]{abf181}$80.1 \pm 0.7$ & \cellcolor[HTML]{e8fa96}$28.4 \pm 0.8$ & \cellcolor[HTML]{6ee86d}$47.7 \pm 1.8$ & \cellcolor[HTML]{f3fc99}$61.8 \pm 1.8$ \\
 & T1c & \cellcolor[HTML]{e6fa95}$48.5 \pm 1.9$ & \cellcolor[HTML]{b8f385}$63.4 \pm 0.8$ & \cellcolor[HTML]{bcf487}$62.7 \pm 1.6$ & \cellcolor[HTML]{c6f58a}$79.2 \pm 0.6$ & \cellcolor[HTML]{fafd9c}$26.5 \pm 1.8$ & \cellcolor[HTML]{5be566}$48.6 \pm 1.3$ & \cellcolor[HTML]{78ea70}$66.9 \pm 1.8$ \\
 & T2w & \cellcolor[HTML]{a2f07e}$59.7 \pm 1.5$ & \cellcolor[HTML]{83eb74}$66.8 \pm 0.8$ & \cellcolor[HTML]{78ea70}$73.1 \pm 1.1$ & \cellcolor[HTML]{7aea71}$81.8 \pm 0.5$ & \cellcolor[HTML]{cdf68d}$31.4 \pm 1.3$ & \cellcolor[HTML]{80eb73}$46.9 \pm 0.7$ & \cellcolor[HTML]{e5fa94}$62.4 \pm 0.9$ \\
 & T2f & \cellcolor[HTML]{9aef7c}$61.0 \pm 2.2$ & \cellcolor[HTML]{7cea71}$67.3 \pm 1.0$ & \cellcolor[HTML]{72e96e}$73.9 \pm 1.6$ & \cellcolor[HTML]{72e96e}$82.1 \pm 0.9$ & \cellcolor[HTML]{cff78d}$31.2 \pm 1.4$ & \cellcolor[HTML]{99ef7b}$45.8 \pm 2.2$ & \cellcolor[HTML]{e2f993}$62.6 \pm 1.4$ \\
 & T1w + T2w & \cellcolor[HTML]{9eef7d}$60.4 \pm 1.1$ & \cellcolor[HTML]{74e96f}$67.8 \pm 0.9$ & \cellcolor[HTML]{75e96f}$73.5 \pm 1.4$ & \cellcolor[HTML]{77ea70}$81.9 \pm 0.5$ & \cellcolor[HTML]{c3f589}$32.5 \pm 1.2$ & \cellcolor[HTML]{5ee667}$48.4 \pm 1.8$ & \cellcolor[HTML]{fbf49a}$60.9 \pm 1.1$ \\
 & T1c + T2f & \cellcolor[HTML]{9fef7d}$60.4 \pm 0.7$ & \cellcolor[HTML]{7aea71}$67.4 \pm 0.5$ & \cellcolor[HTML]{74e96f}$73.6 \pm 1.1$ & \cellcolor[HTML]{86ec75}$81.4 \pm 0.6$ & \cellcolor[HTML]{bef488}$33.1 \pm 1.1$ & \cellcolor[HTML]{5de667}$48.5 \pm 1.4$ & \cellcolor[HTML]{aaf181}$64.9 \pm 1.1$ \\
 & T1c + T2w & \cellcolor[HTML]{aff282}$57.8 \pm 1.7$ & \cellcolor[HTML]{7feb72}$67.1 \pm 0.8$ & \cellcolor[HTML]{82eb73}$71.6 \pm 1.7$ & \cellcolor[HTML]{8ded77}$81.2 \pm 0.5$ & \cellcolor[HTML]{c9f68b}$31.8 \pm 2.1$ & \cellcolor[HTML]{53e464}$48.9 \pm 1.3$ & \cellcolor[HTML]{bef488}$64.1 \pm 0.7$ \\
 & T2w + T2f & \cellcolor[HTML]{8eed78}$63.0 \pm 2.0$ & \cellcolor[HTML]{6fe86d}$68.1 \pm 0.5$ & \cellcolor[HTML]{63e769}$76.3 \pm 1.5$ & \cellcolor[HTML]{63e769}$82.6 \pm 0.5$ & \cellcolor[HTML]{bef488}$33.1 \pm 1.5$ & \cellcolor[HTML]{82eb73}$46.8 \pm 1.6$ & \cellcolor[HTML]{d1f78e}$63.3 \pm 1.8$ \\
 & T1w + T2w + T2f & \cellcolor[HTML]{85ec74}$64.6 \pm 1.8$ & \cellcolor[HTML]{5de667}$69.3 \pm 0.8$ & \cellcolor[HTML]{5ee667}$77.0 \pm 1.4$ & \cellcolor[HTML]{61e668}$82.7 \pm 0.8$ & \cellcolor[HTML]{abf181}$35.1 \pm 1.0$ & \cellcolor[HTML]{5ae566}$48.6 \pm 1.8$ & \cellcolor[HTML]{d2f78e}$63.2 \pm 1.1$ \\
 & T1c + T2w + T2f & \cellcolor[HTML]{89ec76}$63.8 \pm 0.8$ & \cellcolor[HTML]{71e96e}$68.0 \pm 0.8$ & \cellcolor[HTML]{60e668}$76.7 \pm 0.9$ & \cellcolor[HTML]{75e96f}$82.0 \pm 0.6$ & \cellcolor[HTML]{adf282}$34.9 \pm 1.2$ & \cellcolor[HTML]{56e565}$48.7 \pm 1.4$ & \cellcolor[HTML]{b2f283}$64.5 \pm 1.4$ \\
 & T1w + T1c + T2w + T2f & \cellcolor[HTML]{86ec75}$64.2 \pm 1.4$ & \cellcolor[HTML]{64e76a}$68.8 \pm 0.6$ & \cellcolor[HTML]{60e668}$76.8 \pm 1.4$ & \cellcolor[HTML]{6fe86d}$82.2 \pm 0.7$ & \cellcolor[HTML]{a5f07f}$35.7 \pm 0.9$ & \cellcolor[HTML]{42e25e}$49.6 \pm 1.9$ & \cellcolor[HTML]{c7f58b}$63.7 \pm 1.5$ \\
\hline
\multirow{11}{*}{\begin{tabular}{c} Volume-based (3D) \\ 3Dino (attn) \end{tabular}} & T1w & \cellcolor[HTML]{89ec76}$63.7 \pm 1.1$ & \cellcolor[HTML]{77ea70}$67.6 \pm 0.3$ & \cellcolor[HTML]{66e76a}$75.9 \pm 1.4$ & \cellcolor[HTML]{88ec75}$81.3 \pm 0.8$ & \cellcolor[HTML]{b9f386}$33.6 \pm 1.9$ & \cellcolor[HTML]{72e96e}$47.5 \pm 2.1$ & \cellcolor[HTML]{e6fa95}$62.3 \pm 2.2$ \\
 & T1c & \cellcolor[HTML]{9cef7c}$60.8 \pm 0.6$ & \cellcolor[HTML]{86ec75}$66.6 \pm 0.8$ & \cellcolor[HTML]{75e96f}$73.6 \pm 1.1$ & \cellcolor[HTML]{8bed76}$81.2 \pm 0.7$ & \cellcolor[HTML]{b8f385}$33.7 \pm 1.1$ & \cellcolor[HTML]{3ee15d}$49.9 \pm 2.0$ & \cellcolor[HTML]{36e05a}$69.7 \pm 1.8$ \\
 & T2w & \cellcolor[HTML]{5de667}$71.2 \pm 0.8$ & \cellcolor[HTML]{39e05b}$71.6 \pm 0.4$ & \cellcolor[HTML]{4ae361}$80.1 \pm 1.1$ & \cellcolor[HTML]{39e05b}$84.1 \pm 0.4$ & \cellcolor[HTML]{91ed79}$37.9 \pm 1.2$ & \cellcolor[HTML]{72e96e}$47.5 \pm 1.3$ & \cellcolor[HTML]{bbf487}$64.1 \pm 2.3$ \\
 & T2f & \cellcolor[HTML]{67e76b}$69.5 \pm 1.1$ & \cellcolor[HTML]{4de362}$70.3 \pm 0.5$ & \cellcolor[HTML]{53e464}$78.6 \pm 0.6$ & \cellcolor[HTML]{47e360}$83.6 \pm 0.7$ & \cellcolor[HTML]{9eef7d}$36.7 \pm 1.0$ & \cellcolor[HTML]{77ea70}$47.3 \pm 1.7$ & \cellcolor[HTML]{b3f284}$64.5 \pm 2.6$ \\
 & T1w + T2w & \cellcolor[HTML]{5ae566}$71.8 \pm 1.4$ & \cellcolor[HTML]{4ae361}$70.5 \pm 0.6$ & \cellcolor[HTML]{41e25e}$81.5 \pm 1.0$ & \cellcolor[HTML]{55e564}$83.1 \pm 0.8$ & \cellcolor[HTML]{8ded77}$38.4 \pm 0.8$ & \cellcolor[HTML]{66e76a}$48.1 \pm 2.1$ & \cellcolor[HTML]{e3f994}$62.5 \pm 2.2$ \\
 & T1c + T2f & \cellcolor[HTML]{5be566}$71.5 \pm 0.8$ & \cellcolor[HTML]{5de667}$69.4 \pm 0.8$ & \cellcolor[HTML]{45e25f}$80.8 \pm 0.5$ & \cellcolor[HTML]{5be566}$82.9 \pm 0.6$ & \cellcolor[HTML]{7dea72}$40.1 \pm 0.7$ & \cellcolor[HTML]{3be15c}$50.0 \pm 2.1$ & \cellcolor[HTML]{49e360}$68.9 \pm 1.9$ \\
 & T1c + T2w & \cellcolor[HTML]{5be566}$71.5 \pm 0.6$ & \cellcolor[HTML]{56e565}$69.8 \pm 0.5$ & \cellcolor[HTML]{44e25f}$81.0 \pm 0.8$ & \cellcolor[HTML]{5be566}$82.9 \pm 0.5$ & \cellcolor[HTML]{75e96f}$41.0 \pm 1.4$ & \cellcolor[HTML]{38e05b}$50.1 \pm 2.1$ & \cellcolor[HTML]{5ae566}$68.2 \pm 1.8$ \\
 & T2w + T2f & \cellcolor[HTML]{4ae361}$74.3 \pm 1.2$ & \cellcolor[HTML]{36e05a}$71.9 \pm 0.5$ & \cellcolor[HTML]{3be15c}$82.3 \pm 1.1$ & \cellcolor[HTML]{36e05a}$84.2 \pm 0.6$ & \cellcolor[HTML]{7cea71}$40.4 \pm 0.6$ & \cellcolor[HTML]{7aea71}$47.2 \pm 1.7$ & \cellcolor[HTML]{d4f78f}$63.1 \pm 2.5$ \\
 & T1w + T2w + T2f & \cellcolor[HTML]{47e360}$74.7 \pm 0.9$ & \cellcolor[HTML]{3fe15d}$71.3 \pm 0.9$ & \cellcolor[HTML]{38e05b}$82.8 \pm 0.9$ & \cellcolor[HTML]{45e25f}$83.6 \pm 0.8$ & \cellcolor[HTML]{78ea70}$40.6 \pm 0.8$ & \cellcolor[HTML]{6be86c}$47.9 \pm 2.1$ & \cellcolor[HTML]{cdf68d}$63.4 \pm 3.1$ \\
 & T1c + T2w + T2f & \cellcolor[HTML]{47e360}$74.8 \pm 0.6$ & \cellcolor[HTML]{45e25f}$70.8 \pm 0.6$ & \cellcolor[HTML]{38e05b}$82.9 \pm 0.8$ & \cellcolor[HTML]{4ae361}$83.5 \pm 0.7$ & \cellcolor[HTML]{66e76a}$42.7 \pm 1.4$ & \cellcolor[HTML]{42e25e}$49.7 \pm 2.1$ & \cellcolor[HTML]{7feb72}$66.6 \pm 1.5$ \\
 & T1w + T1c + T2w + T2f & \cellcolor[HTML]{47e360}$74.7 \pm 0.4$ & \cellcolor[HTML]{45e25f}$70.8 \pm 0.8$ & \cellcolor[HTML]{36e05a}$83.2 \pm 0.6$ & \cellcolor[HTML]{4fe462}$83.3 \pm 0.6$ & \cellcolor[HTML]{6be86c}$42.2 \pm 1.2$ & \cellcolor[HTML]{44e25f}$49.6 \pm 1.9$ & \cellcolor[HTML]{a2f07e}$65.2 \pm 2.0$ \\
\hline
\multirow{11}{*}{\begin{tabular}{c} Patch-based (2D) \\ + 3Dino (attn) \end{tabular}} & T1w & \cellcolor[HTML]{cdf68d}$52.6 \pm 0.7$ & \cellcolor[HTML]{a2f07e}$64.7 \pm 0.6$ & \cellcolor[HTML]{c4f58a}$61.7 \pm 0.3$ & \cellcolor[HTML]{adf282}$80.0 \pm 0.6$ & \cellcolor[HTML]{bef488}$33.1 \pm 1.3$ & \cellcolor[HTML]{77ea70}$47.3 \pm 1.9$ & \cellcolor[HTML]{fbeb97}$60.4 \pm 2.5$ \\
 & T1c & \cellcolor[HTML]{e6fa95}$48.6 \pm 1.2$ & \cellcolor[HTML]{b5f384}$63.6 \pm 1.3$ & \cellcolor[HTML]{dbf891}$58.2 \pm 0.9$ & \cellcolor[HTML]{b3f284}$79.8 \pm 0.5$ & \cellcolor[HTML]{b8f385}$33.8 \pm 1.1$ & \cellcolor[HTML]{44e25f}$49.6 \pm 1.7$ & \cellcolor[HTML]{67e76b}$67.6 \pm 2.6$ \\
 & T2w & \cellcolor[HTML]{53e464}$72.8 \pm 2.0$ & \cellcolor[HTML]{64e76a}$68.9 \pm 0.8$ & \cellcolor[HTML]{52e463}$78.9 \pm 1.2$ & \cellcolor[HTML]{52e463}$83.2 \pm 0.4$ & \cellcolor[HTML]{69e86b}$42.4 \pm 1.4$ & \cellcolor[HTML]{77ea70}$47.3 \pm 0.8$ & \cellcolor[HTML]{f3fc99}$61.9 \pm 1.7$ \\
 & T2f & \cellcolor[HTML]{4ce361}$74.1 \pm 1.3$ & \cellcolor[HTML]{72e96e}$67.9 \pm 0.6$ & \cellcolor[HTML]{45e25f}$80.7 \pm 0.7$ & \cellcolor[HTML]{5ee667}$82.8 \pm 0.6$ & \cellcolor[HTML]{71e96e}$41.6 \pm 0.8$ & \cellcolor[HTML]{7aea71}$47.2 \pm 1.7$ & \cellcolor[HTML]{a7f180}$65.0 \pm 2.0$ \\
 & T1w + T2w & \cellcolor[HTML]{75e96f}$67.1 \pm 1.3$ & \cellcolor[HTML]{78ea70}$67.5 \pm 0.6$ & \cellcolor[HTML]{6ee86d}$74.8 \pm 0.6$ & \cellcolor[HTML]{77ea70}$81.9 \pm 0.4$ & \cellcolor[HTML]{7dea72}$40.2 \pm 1.8$ & \cellcolor[HTML]{6be86c}$47.9 \pm 1.4$ & \cellcolor[HTML]{fafd9c}$61.5 \pm 2.1$ \\
 & T1c + T2f & \cellcolor[HTML]{69e86b}$69.1 \pm 2.2$ & \cellcolor[HTML]{7dea72}$67.2 \pm 1.1$ & \cellcolor[HTML]{5de667}$77.1 \pm 1.4$ & \cellcolor[HTML]{7feb72}$81.7 \pm 0.4$ & \cellcolor[HTML]{55e564}$44.6 \pm 1.7$ & \cellcolor[HTML]{3ee15d}$49.9 \pm 1.5$ & \cellcolor[HTML]{5ae566}$68.2 \pm 2.5$ \\
 & T1c + T2w & \cellcolor[HTML]{78ea70}$66.6 \pm 2.2$ & \cellcolor[HTML]{82eb73}$66.9 \pm 0.8$ & \cellcolor[HTML]{6fe86d}$74.5 \pm 1.3$ & \cellcolor[HTML]{80eb73}$81.6 \pm 0.3$ & \cellcolor[HTML]{55e564}$44.6 \pm 1.5$ & \cellcolor[HTML]{36e05a}$50.2 \pm 1.3$ & \cellcolor[HTML]{7cea71}$66.8 \pm 2.0$ \\
 & T2w + T2f & \cellcolor[HTML]{36e05a}$77.8 \pm 1.9$ & \cellcolor[HTML]{5de667}$69.4 \pm 0.8$ & \cellcolor[HTML]{38e05b}$82.8 \pm 0.9$ & \cellcolor[HTML]{47e360}$83.6 \pm 0.7$ & \cellcolor[HTML]{4fe462}$45.3 \pm 1.3$ & \cellcolor[HTML]{6be86c}$47.9 \pm 1.7$ & \cellcolor[HTML]{cdf68d}$63.4 \pm 2.6$ \\
 & T1w + T2w + T2f & \cellcolor[HTML]{4ce361}$74.1 \pm 1.7$ & \cellcolor[HTML]{64e76a}$68.8 \pm 0.2$ & \cellcolor[HTML]{4ae361}$80.1 \pm 1.0$ & \cellcolor[HTML]{60e668}$82.7 \pm 0.5$ & \cellcolor[HTML]{5ae566}$44.2 \pm 1.3$ & \cellcolor[HTML]{56e565}$48.8 \pm 1.4$ & \cellcolor[HTML]{cff78d}$63.3 \pm 2.8$ \\
 & T1c + T2w + T2f & \cellcolor[HTML]{44e25f}$75.3 \pm 1.7$ & \cellcolor[HTML]{67e76b}$68.7 \pm 0.9$ & \cellcolor[HTML]{42e25e}$81.3 \pm 0.7$ & \cellcolor[HTML]{61e668}$82.7 \pm 0.2$ & \cellcolor[HTML]{36e05a}$48.1 \pm 1.9$ & \cellcolor[HTML]{39e05b}$50.1 \pm 1.5$ & \cellcolor[HTML]{a2f07e}$65.2 \pm 2.2$ \\
 & T1w + T1c + T2w + T2f & \cellcolor[HTML]{5ee667}$71.0 \pm 2.3$ & \cellcolor[HTML]{72e96e}$67.9 \pm 0.6$ & \cellcolor[HTML]{56e565}$78.2 \pm 1.2$ & \cellcolor[HTML]{74e96f}$82.0 \pm 0.4$ & \cellcolor[HTML]{4ae361}$45.8 \pm 2.2$ & \cellcolor[HTML]{3fe15d}$49.8 \pm 1.5$ & \cellcolor[HTML]{c3f589}$63.8 \pm 2.0$ \\
\hline
\end{tabular}
} 
    \caption{Ablation study of multi-modal MRI sequence combinations across the top-performing backbone models with our attention module for each retrieval paradigm. Features from distinct scanning sequences are integrated using our proposed multi-modal fusion framework.}
    \label{tab:xp_mm}
\end{table*}

\begin{table*}[t!]
    \centering
    \resizebox{1.0\linewidth}{!}{%
\begin{tabular}{lccccccccc}
\hline
Retrieval method & Backbone & Params & WT\_overlap@5 & WT\_vol\_ratio@5 & WT\_centroids\_dist@5 & WT\_max\_diam@5 & TC\_overlap@5 & TC\_vol\_ratio@5 & grade\_P@5 \\
\hline
random & - & - & \cellcolor[HTML]{f87878}$12.4 \pm 0.9$ & \cellcolor[HTML]{f87878}$45.9 \pm 1.6$ & \cellcolor[HTML]{f87878}$23.4 \pm 1.4$ & \cellcolor[HTML]{f87878}$70.4 \pm 0.7$ & \cellcolor[HTML]{f87878}$4.5 \pm 0.9$ & \cellcolor[HTML]{f87878}$32.6 \pm 1.0$ & \cellcolor[HTML]{f87878}$53.3 \pm 2.1$ \\
\hline
\multirow{12}{*}{Slice-based} & \multirow{3}{*}{BiomedCLIP} & Base - no attn & \cellcolor[HTML]{fbee98}$40.0 \pm 1.1$ & \cellcolor[HTML]{b8f385}$63.3 \pm 1.6$ & \cellcolor[HTML]{fbf59a}$51.3 \pm 1.2$ & \cellcolor[HTML]{b3f284}$79.4 \pm 0.5$ & \cellcolor[HTML]{fbeb97}$21.7 \pm 0.6$ & \cellcolor[HTML]{c6f58a}$44.1 \pm 1.6$ & \cellcolor[HTML]{bcf487}$60.4 \pm 2.5$ \\
 &  & FT - no attn & \cellcolor[HTML]{a2f07e}$57.6 \pm 0.8$ & \cellcolor[HTML]{9cef7c}$65.1 \pm 0.9$ & \cellcolor[HTML]{9eef7d}$67.2 \pm 0.7$ & \cellcolor[HTML]{85ec74}$81.0 \pm 0.8$ & \cellcolor[HTML]{a5f07f}$32.9 \pm 1.4$ & \cellcolor[HTML]{93ee79}$46.4 \pm 1.4$ & \cellcolor[HTML]{8bed76}$61.8 \pm 3.3$ \\
 &  & FT - attn & \cellcolor[HTML]{78ea70}$64.1 \pm 1.0$ & \cellcolor[HTML]{9cef7c}$65.1 \pm 1.1$ & \cellcolor[HTML]{72e96e}$73.7 \pm 0.5$ & \cellcolor[HTML]{77ea70}$81.4 \pm 1.0$ & \cellcolor[HTML]{82eb73}$36.5 \pm 1.2$ & \cellcolor[HTML]{7feb72}$47.4 \pm 1.5$ & \cellcolor[HTML]{97ee7b}$61.5 \pm 2.7$ \\
\cline{2-10}
& \multirow{3}{*}{Curia} & Base - no attn & \cellcolor[HTML]{f9b889}$27.3 \pm 1.4$ & \cellcolor[HTML]{ebfb97}$60.0 \pm 0.9$ & \cellcolor[HTML]{fabb8a}$38.3 \pm 1.3$ & \cellcolor[HTML]{e8fa96}$77.7 \pm 0.5$ & \cellcolor[HTML]{f9b388}$13.4 \pm 1.3$ & \cellcolor[HTML]{fbfa9b}$41.5 \pm 1.4$ & \cellcolor[HTML]{7cea71}$62.2 \pm 2.5$ \\
 &  & FT - no attn & \cellcolor[HTML]{fbf098}$40.5 \pm 1.2$ & \cellcolor[HTML]{d5f78f}$61.4 \pm 0.7$ & \cellcolor[HTML]{fbf99b}$52.3 \pm 1.0$ & \cellcolor[HTML]{c4f58a}$78.8 \pm 0.4$ & \cellcolor[HTML]{fae696}$20.9 \pm 1.0$ & \cellcolor[HTML]{c9f68b}$44.0 \pm 2.1$ & \cellcolor[HTML]{82eb73}$62.1 \pm 2.4$ \\
 &  & FT - attn & \cellcolor[HTML]{e8fa96}$46.5 \pm 2.0$ & \cellcolor[HTML]{dbf891}$61.0 \pm 1.1$ & \cellcolor[HTML]{d8f890}$58.3 \pm 1.9$ & \cellcolor[HTML]{c3f589}$78.9 \pm 0.6$ & \cellcolor[HTML]{fbfc9c}$24.3 \pm 0.8$ & \cellcolor[HTML]{9eef7d}$46.0 \pm 2.3$ & \cellcolor[HTML]{5ee667}$63.1 \pm 3.5$ \\
\cline{2-10}
& \multirow{3}{*}{DINOv3} & Base - no attn & \cellcolor[HTML]{f9ac86}$24.7 \pm 0.7$ & \cellcolor[HTML]{f7fc9b}$59.2 \pm 0.9$ & \cellcolor[HTML]{f9ac86}$35.1 \pm 0.9$ & \cellcolor[HTML]{f3fc99}$77.3 \pm 0.7$ & \cellcolor[HTML]{f9ac86}$12.3 \pm 0.4$ & \cellcolor[HTML]{f1fc99}$42.1 \pm 0.6$ & \cellcolor[HTML]{7feb72}$62.2 \pm 3.7$ \\
 &  & FT - no attn & \cellcolor[HTML]{77ea70}$64.4 \pm 1.4$ & \cellcolor[HTML]{8ded77}$66.1 \pm 1.1$ & \cellcolor[HTML]{74e96f}$73.5 \pm 0.8$ & \cellcolor[HTML]{71e96e}$81.7 \pm 0.9$ & \cellcolor[HTML]{72e96e}$38.0 \pm 1.5$ & \cellcolor[HTML]{88ec75}$46.9 \pm 1.5$ & \cellcolor[HTML]{61e668}$63.0 \pm 2.1$ \\
 &  & FT - attn & \cellcolor[HTML]{4fe462}$70.8 \pm 1.5$ & \cellcolor[HTML]{88ec75}$66.5 \pm 0.7$ & \cellcolor[HTML]{49e360}$79.9 \pm 0.9$ & \cellcolor[HTML]{60e668}$82.2 \pm 0.8$ & \cellcolor[HTML]{53e464}$41.1 \pm 1.7$ & \cellcolor[HTML]{72e96e}$47.9 \pm 1.4$ & \cellcolor[HTML]{77ea70}$62.4 \pm 2.1$ \\
\cline{2-10}
& \multirow{3}{*}{MedSigLIP} & Base - no attn & \cellcolor[HTML]{fac88e}$31.4 \pm 1.6$ & \cellcolor[HTML]{b6f385}$63.4 \pm 0.5$ & \cellcolor[HTML]{facb8f}$42.1 \pm 1.5$ & \cellcolor[HTML]{b8f385}$79.2 \pm 0.4$ & \cellcolor[HTML]{facf8f}$17.5 \pm 1.1$ & \cellcolor[HTML]{b3f284}$45.0 \pm 1.5$ & \cellcolor[HTML]{d2f78e}$59.9 \pm 2.8$ \\
 &  & FT - no attn & \cellcolor[HTML]{f3fc99}$44.8 \pm 1.8$ & \cellcolor[HTML]{8eed78}$66.0 \pm 0.7$ & \cellcolor[HTML]{e9fa96}$55.7 \pm 1.1$ & \cellcolor[HTML]{7feb72}$81.2 \pm 0.3$ & \cellcolor[HTML]{f6fc9a}$24.9 \pm 1.0$ & \cellcolor[HTML]{75e96f}$47.8 \pm 2.2$ & \cellcolor[HTML]{69e86b}$62.8 \pm 1.6$ \\
 &  & FT - attn & \cellcolor[HTML]{cff78d}$50.4 \pm 1.3$ & \cellcolor[HTML]{97ee7b}$65.4 \pm 0.9$ & \cellcolor[HTML]{c4f58a}$61.3 \pm 0.8$ & \cellcolor[HTML]{74e96f}$81.5 \pm 0.7$ & \cellcolor[HTML]{d8f890}$27.9 \pm 0.6$ & \cellcolor[HTML]{5ae566}$49.0 \pm 2.1$ & \cellcolor[HTML]{74e96f}$62.5 \pm 0.9$ \\
\hline
 \multirow{12}{*}{Volume-based (2D)} & \multirow{3}{*}{BiomedCLIP} & Base - mean pooling & \cellcolor[HTML]{fac38c}$30.0 \pm 1.1$ & \cellcolor[HTML]{a5f07f}$64.6 \pm 0.4$ & \cellcolor[HTML]{fac78d}$41.2 \pm 0.9$ & \cellcolor[HTML]{b9f386}$79.2 \pm 0.3$ & \cellcolor[HTML]{f9b98a}$14.3 \pm 0.8$ & \cellcolor[HTML]{bef488}$44.5 \pm 1.8$ & \cellcolor[HTML]{d5f78f}$59.8 \pm 1.5$ \\
 &  & FT - mean pooling & \cellcolor[HTML]{fbfc9c}$43.4 \pm 0.9$ & \cellcolor[HTML]{50e463}$70.1 \pm 1.2$ & \cellcolor[HTML]{e9fa96}$55.9 \pm 1.0$ & \cellcolor[HTML]{71e96e}$81.6 \pm 0.6$ & \cellcolor[HTML]{fbed98}$22.0 \pm 1.2$ & \cellcolor[HTML]{8ded77}$46.7 \pm 2.2$ & \cellcolor[HTML]{adf282}$60.9 \pm 1.5$ \\
 &  & FT - attn pooling & \cellcolor[HTML]{b3f284}$54.9 \pm 0.5$ & \cellcolor[HTML]{53e464}$69.9 \pm 0.8$ & \cellcolor[HTML]{97ee7b}$68.1 \pm 0.7$ & \cellcolor[HTML]{56e565}$82.5 \pm 0.5$ & \cellcolor[HTML]{cff78d}$28.8 \pm 0.7$ & \cellcolor[HTML]{64e76a}$48.6 \pm 2.1$ & \cellcolor[HTML]{8bed76}$61.8 \pm 1.9$ \\
\cline{2-10}
 & \multirow{3}{*}{Curia} & Base - mean pooling & \cellcolor[HTML]{f99680}$19.6 \pm 1.3$ & \cellcolor[HTML]{f9fd9b}$59.0 \pm 0.5$ & \cellcolor[HTML]{f99780}$30.5 \pm 1.3$ & \cellcolor[HTML]{effb98}$77.4 \pm 0.4$ & \cellcolor[HTML]{f9927f}$8.5 \pm 1.0$ & \cellcolor[HTML]{fbf59a}$41.1 \pm 1.6$ & \cellcolor[HTML]{94ee7a}$61.6 \pm 1.6$ \\
 &  & FT - mean pooling & \cellcolor[HTML]{f9b388}$26.4 \pm 0.6$ & \cellcolor[HTML]{7cea71}$67.3 \pm 0.9$ & \cellcolor[HTML]{f9b889}$37.7 \pm 0.6$ & \cellcolor[HTML]{9aef7c}$80.2 \pm 0.3$ & \cellcolor[HTML]{f9aa86}$12.1 \pm 0.2$ & \cellcolor[HTML]{aff282}$45.2 \pm 1.0$ & \cellcolor[HTML]{b9f386}$60.6 \pm 2.6$ \\
 &  & FT - attn pooling & \cellcolor[HTML]{fbea97}$39.0 \pm 2.6$ & \cellcolor[HTML]{bef488}$62.9 \pm 1.1$ & \cellcolor[HTML]{fbf79a}$51.9 \pm 2.5$ & \cellcolor[HTML]{aff282}$79.5 \pm 0.7$ & \cellcolor[HTML]{fad892}$18.9 \pm 0.8$ & \cellcolor[HTML]{85ec74}$47.1 \pm 1.5$ & \cellcolor[HTML]{97ee7b}$61.5 \pm 2.5$ \\
\cline{2-10}
 & \multirow{3}{*}{DINOv3} & Base - mean pooling & \cellcolor[HTML]{f9917f}$18.4 \pm 0.5$ & \cellcolor[HTML]{ebfb97}$60.0 \pm 1.2$ & \cellcolor[HTML]{f88e7e}$28.5 \pm 0.7$ & \cellcolor[HTML]{ecfb97}$77.5 \pm 0.7$ & \cellcolor[HTML]{f9917f}$8.4 \pm 0.6$ & \cellcolor[HTML]{d7f890}$43.3 \pm 1.7$ & \cellcolor[HTML]{96ee7a}$61.5 \pm 2.0$ \\
 &  & FT - mean pooling & \cellcolor[HTML]{caf68c}$51.1 \pm 0.8$ & \cellcolor[HTML]{3be15c}$71.6 \pm 1.2$ & \cellcolor[HTML]{b3f284}$63.8 \pm 0.5$ & \cellcolor[HTML]{60e668}$82.2 \pm 0.6$ & \cellcolor[HTML]{ddf992}$27.3 \pm 1.3$ & \cellcolor[HTML]{83eb74}$47.2 \pm 1.9$ & \cellcolor[HTML]{64e76a}$62.9 \pm 1.8$ \\
 &  & FT - attn pooling & \cellcolor[HTML]{75e96f}$64.6 \pm 1.8$ & \cellcolor[HTML]{5de667}$69.3 \pm 0.8$ & \cellcolor[HTML]{5de667}$77.0 \pm 1.4$ & \cellcolor[HTML]{52e463}$82.7 \pm 0.8$ & \cellcolor[HTML]{90ed78}$35.1 \pm 1.0$ & \cellcolor[HTML]{63e769}$48.6 \pm 1.8$ & \cellcolor[HTML]{58e565}$63.2 \pm 1.1$ \\
\cline{2-10}
 & \multirow{3}{*}{MedSigLIP} & Base - mean pooling & \cellcolor[HTML]{f9a283}$22.3 \pm 1.1$ & \cellcolor[HTML]{a7f180}$64.4 \pm 0.7$ & \cellcolor[HTML]{f9a283}$32.9 \pm 1.2$ & \cellcolor[HTML]{b2f283}$79.5 \pm 0.4$ & \cellcolor[HTML]{f9a083}$10.5 \pm 0.7$ & \cellcolor[HTML]{82eb73}$47.2 \pm 2.9$ & \cellcolor[HTML]{a8f180}$61.0 \pm 2.7$ \\
 &  & FT - mean pooling & \cellcolor[HTML]{fac58d}$30.5 \pm 1.1$ & \cellcolor[HTML]{36e05a}$71.9 \pm 0.8$ & \cellcolor[HTML]{fac78d}$41.3 \pm 1.2$ & \cellcolor[HTML]{5be566}$82.4 \pm 0.3$ & \cellcolor[HTML]{fabd8b}$14.9 \pm 0.8$ & \cellcolor[HTML]{67e76b}$48.4 \pm 1.9$ & \cellcolor[HTML]{bcf487}$60.4 \pm 2.1$ \\
 &  & FT - attn pooling & \cellcolor[HTML]{f7fc9b}$44.1 \pm 1.7$ & \cellcolor[HTML]{67e76b}$68.6 \pm 1.0$ & \cellcolor[HTML]{ebfb97}$55.6 \pm 1.6$ & \cellcolor[HTML]{58e565}$82.4 \pm 0.4$ & \cellcolor[HTML]{fbef98}$22.3 \pm 0.7$ & \cellcolor[HTML]{36e05a}$50.7 \pm 2.0$ & \cellcolor[HTML]{71e96e}$62.6 \pm 1.7$ \\
\hline
 \multirow{4}{*}{Volume-based (3D)} & \multirow{2}{*}{3Dino} & mean pooling & \cellcolor[HTML]{f99881}$20.2 \pm 1.5$ & \cellcolor[HTML]{b9f386}$63.2 \pm 0.8$ & \cellcolor[HTML]{f99680}$30.3 \pm 1.3$ & \cellcolor[HTML]{b8f385}$79.3 \pm 0.4$ & \cellcolor[HTML]{f99480}$8.8 \pm 1.1$ & \cellcolor[HTML]{c6f58a}$44.1 \pm 0.9$ & \cellcolor[HTML]{e3f994}$59.4 \pm 3.1$ \\
 &  & attn pooling & \cellcolor[HTML]{36e05a}$74.7 \pm 0.9$ & \cellcolor[HTML]{3fe15d}$71.3 \pm 0.9$ & \cellcolor[HTML]{36e05a}$82.8 \pm 0.9$ & \cellcolor[HTML]{36e05a}$83.6 \pm 0.8$ & \cellcolor[HTML]{58e565}$40.6 \pm 0.8$ & \cellcolor[HTML]{74e96f}$47.9 \pm 2.1$ & \cellcolor[HTML]{53e464}$63.4 \pm 3.1$ \\
\cline{2-10}
 & \multirow{2}{*}{NeuroVFM} & mean pooling & \cellcolor[HTML]{f9927f}$18.5 \pm 1.0$ & \cellcolor[HTML]{9cef7c}$65.1 \pm 0.7$ & \cellcolor[HTML]{f88e7e}$28.3 \pm 1.0$ & \cellcolor[HTML]{9eef7d}$80.1 \pm 0.4$ & \cellcolor[HTML]{f88d7e}$7.7 \pm 0.6$ & \cellcolor[HTML]{aff282}$45.2 \pm 2.1$ & \cellcolor[HTML]{66e76a}$62.9 \pm 2.9$ \\
 &  & attn pooling & \cellcolor[HTML]{60e668}$68.1 \pm 0.9$ & \cellcolor[HTML]{89ec76}$66.3 \pm 0.5$ & \cellcolor[HTML]{60e668}$76.4 \pm 0.7$ & \cellcolor[HTML]{6be86c}$81.8 \pm 0.5$ & \cellcolor[HTML]{67e76b}$39.1 \pm 1.1$ & \cellcolor[HTML]{85ec74}$47.1 \pm 1.7$ & \cellcolor[HTML]{56e565}$63.3 \pm 1.4$ \\
\hline
 \multirow{4}{*}{Patch-based} & \multirow{2}{*}{3Dino} & no attn & \cellcolor[HTML]{fad391}$33.6 \pm 1.5$ & \cellcolor[HTML]{fbfb9c}$58.7 \pm 0.6$ & \cellcolor[HTML]{fadf94}$46.6 \pm 1.5$ & \cellcolor[HTML]{fbfc9c}$77.0 \pm 0.3$ & \cellcolor[HTML]{fac38c}$15.7 \pm 1.0$ & \cellcolor[HTML]{fbf49a}$41.0 \pm 1.0$ & \cellcolor[HTML]{fad992}$57.3 \pm 2.5$ \\
 &  & attn & \cellcolor[HTML]{39e05b}$74.1 \pm 1.7$ & \cellcolor[HTML]{64e76a}$68.8 \pm 0.2$ & \cellcolor[HTML]{47e360}$80.1 \pm 1.0$ & \cellcolor[HTML]{50e463}$82.7 \pm 0.5$ & \cellcolor[HTML]{36e05a}$44.2 \pm 1.3$ & \cellcolor[HTML]{60e668}$48.8 \pm 1.4$ & \cellcolor[HTML]{55e564}$63.3 \pm 2.8$ \\
\cline{2-10}
 & \multirow{2}{*}{NeuroVFM} & no attn & \cellcolor[HTML]{f9a484}$22.6 \pm 1.3$ & \cellcolor[HTML]{b9f386}$63.2 \pm 0.2$ & \cellcolor[HTML]{f9a484}$33.2 \pm 1.2$ & \cellcolor[HTML]{b9f386}$79.2 \pm 0.3$ & \cellcolor[HTML]{f99981}$9.6 \pm 0.8$ & \cellcolor[HTML]{c7f58b}$44.0 \pm 1.9$ & \cellcolor[HTML]{99ef7b}$61.4 \pm 2.2$ \\
 & & attn & \cellcolor[HTML]{49e360}$71.6 \pm 1.2$ & \cellcolor[HTML]{88ec75}$66.4 \pm 0.8$ & \cellcolor[HTML]{55e564}$78.0 \pm 0.3$ & \cellcolor[HTML]{67e76b}$81.9 \pm 0.6$ & \cellcolor[HTML]{4ce361}$41.9 \pm 0.7$ & \cellcolor[HTML]{75e96f}$47.8 \pm 1.8$ & \cellcolor[HTML]{36e05a}$64.2 \pm 2.5$ \\
\hline
\end{tabular}
}
 
    \caption{Exhaustive quantitative retrieval performance metrics across foundation models, input configurations (2D/3D), and adaptation strategies. This table provides the exact numerical values, reported as $\text{mean} \pm \text{standard deviation}$ of a 5-fold cross-validation, corresponding to the baseline performance and attention gains visualized in Figure 3. 
    All experiments leverage the multi-modal fusion of T1w, T2w, and T2-FLAIR sequences.}
    \label{tab:xp_ablation_full}
\end{table*}


\begin{figure*}[t!]
    \centering
    \includegraphics[width=0.95 \textwidth]{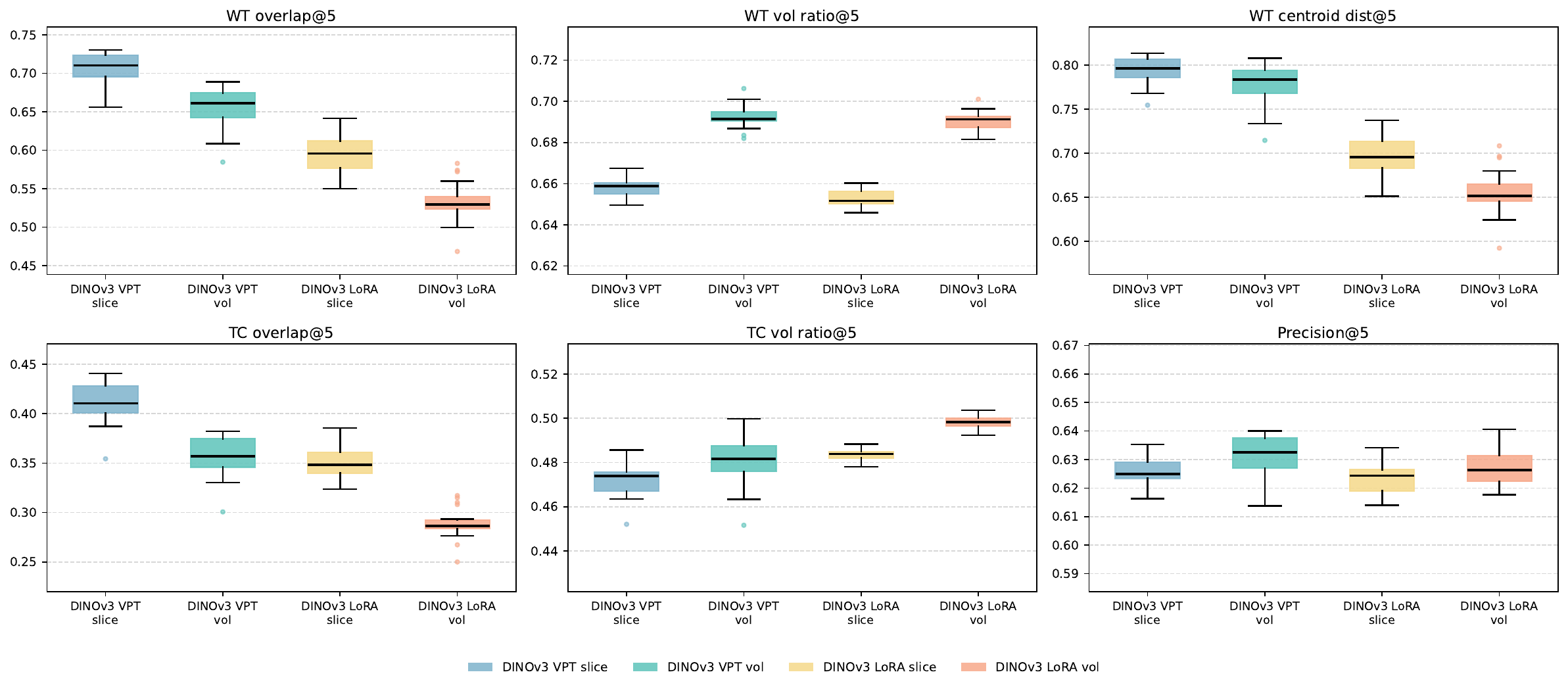}
    \caption{Robustness analysis of downstream retrieval performance on 20 independent fine-tuning trials of the DINOv3 backbone. The variance highlights the stability of LoRA and deep VPT adaptation strategies under randomized seed initializations. All experiments leverage the multi-modal fusion of T1w, T2w, and T2-FLAIR sequences.}    
    \label{fig:xp_var_boxplot}
\end{figure*}

\begin{figure*}[t!]
    \centering
    \includegraphics[width=0.9\textwidth]{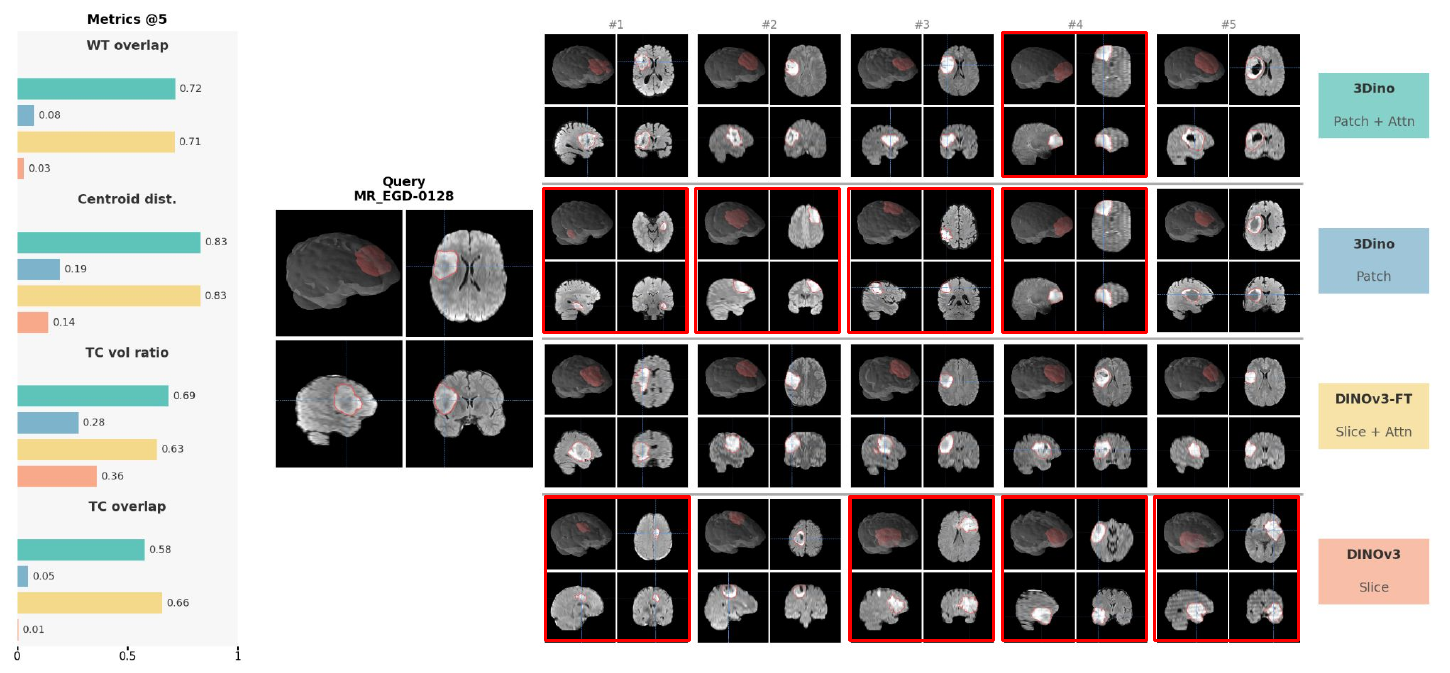} \\
    \vspace{0.em} 
    \includegraphics[width=0.9\textwidth]{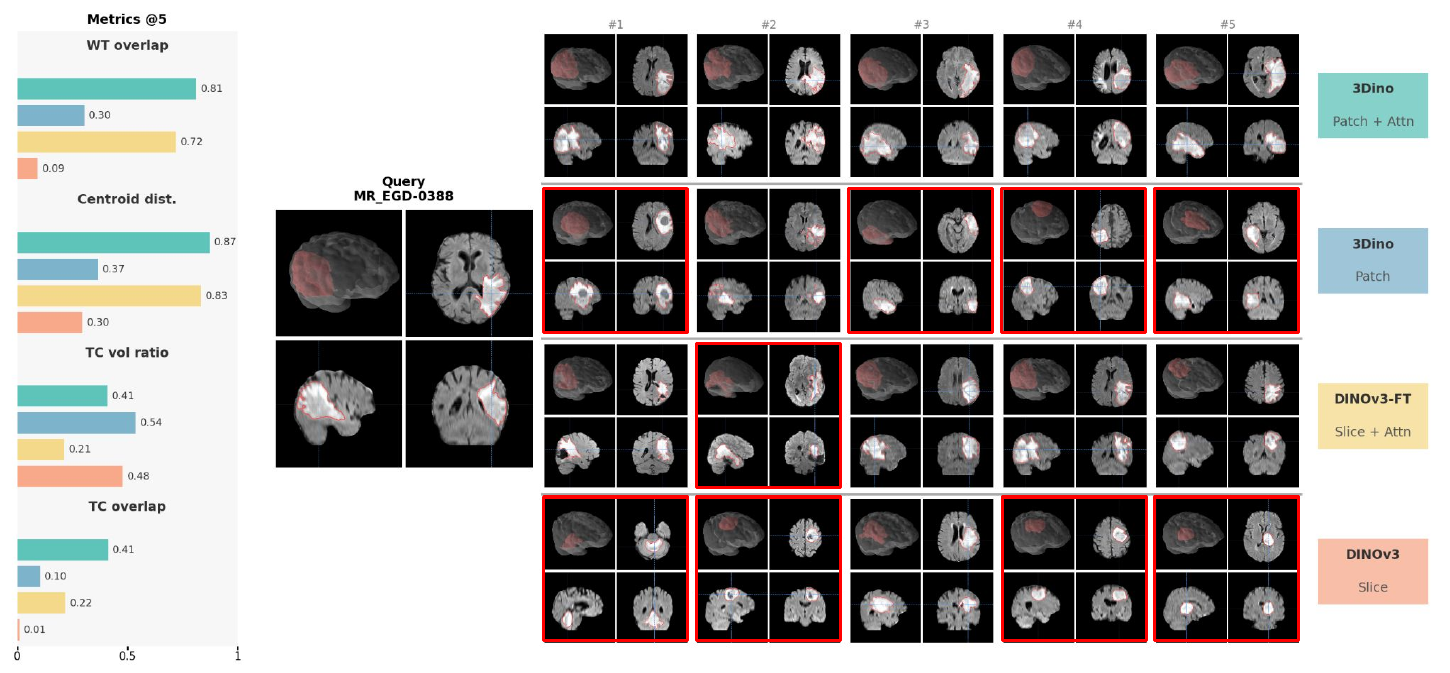} \\
    \vspace{0.em} 
    \includegraphics[width=0.9\textwidth]{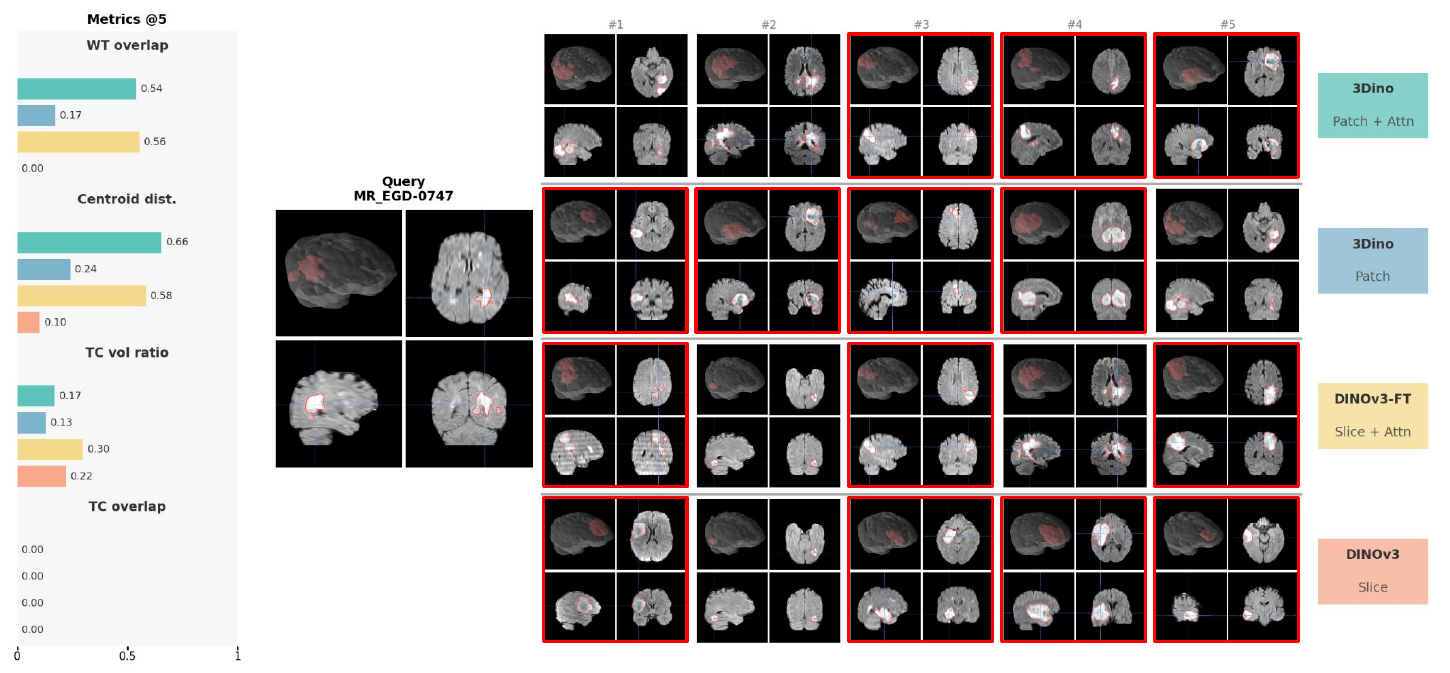}
    \caption{Extended qualitative retrieval examples across diverse patient cases and tumor profiles. As in the main figure, raw methods are compared against our adapted configurations, with visually incorrect retrievals highlighted in red.}    \label{fig:supp_qualitative}
\end{figure*}

\end{document}